\documentclass{article}
\title{Unified Weakly Modular Function Guarantees}

\usepackage{cmap}
\usepackage{microtype}
\usepackage{graphicx}
\usepackage{booktabs}
\usepackage{array}
\usepackage{longtable}
\usepackage{placeins}
\usepackage{xurl}   %
\usepackage{hyperref}

\usepackage[preprint]{icml2026}

\usepackage{amsmath}
\usepackage{amssymb}
\usepackage{mathtools}
\usepackage{amsthm}
\usepackage{tikz}

\graphicspath{{FIG/}}

\theoremstyle{plain}
\newtheorem{theorem}{Theorem}
\newtheorem{corollary}[theorem]{Corollary}
\newtheorem{lemma}{Lemma}
\newtheorem{tightprop}{Proposition}
\newtheorem{queryprop}{Proposition}[section]
\newtheoremstyle{known}{\topsep}{\topsep}{\itshape}{}{\bfseries}{.}{ }%
  {\thmnumber{#2}\thmnote{ {\mdseries(#3)}}}
\theoremstyle{known}
\newtheorem{known}{}

\theoremstyle{definition}
\newtheorem{definition}{Definition}
\newtheorem{example}{Example}
\newtheorem{problem}{Problem}

\newcommand{\Pin}{P^{\mathrm{in}}}
\newcommand{\Pout}{P^{\mathrm{out}}}

\newcommand{\rs}[1]{\tag*{\small[#1]}}

\definecolor{leanink}{HTML}{1F2937}
\definecolor{leanface}{HTML}{F3F4F6}
\definecolor{leanedge}{HTML}{B6BDC7}

\newcommand{\leantoolchain}{v4.35.0-rc4}
\newcommand{\leanmathlibrev}{1f414401f690}

\newcommand{\leanshortdigest}{b0152b1fff0a}
\newcommand{\leanguards}{620}

\def\leancodeurl{https://github.com/Mordecai2001/weakly-modular-guarantees-lean}
\newcommand{\leancodewhere}{is available \ifx\leancodeurl\empty from the authors\else at
  \expandafter\url\expandafter{\leancodeurl}\fi}
\newcommand{\expcodewhere}{are available from the authors}
\newcommand{\expdetails}{The experiment scripts, the stored results and a report with the full
  experimental grids, plots, objective definitions, baseline settings and sensitivity checks
  \expcodewhere.}
\newcommand{\leansources}{The Lean~\leantoolchain{} sources (Mathlib \texttt{\leanmathlibrev},
  SHA-256 prefix \texttt{\leanshortdigest}) are available at
  \expandafter\url\expandafter{\leancodeurl}.}
\newcommand{\insupp}{ available from the authors}
\newcommand{\supptables}{Rational multipliers for every relevant pattern and a matching table
  in each example are available from the authors.}

\makeatletter
\newcounter{leanrow}
\gdef\lean@rows{}\gdef\lean@names{}\gdef\lean@file{}\gdef\lean@entry{}\gdef\lean@entrytext{}
\newcommand{\leanprose}[2]{\hypertarget{entry.#1}{}\gdef\lean@entry{#1}%
  \gdef\lean@entrytext{#2}\leanok}
\def\lean@kind@theorem{Theorem}\def\lean@kind@lemma{Lemma}
\def\lean@kind@corollary{Corollary}\def\lean@kind@definition{Definition}
\def\lean@kind@example{Example}\def\lean@kind@queryprop{Proposition}
\def\lean@kind@known{}\def\lean@kind@tightprop{Proposition}
\newcommand{\lean}[1]{\gdef\lean@names{#1}}
\newcommand{\leanfile}[1]{\gdef\lean@file{#1}}
\newsavebox{\lean@box}
\newdimen\lean@w
\DeclareRobustCommand{\leankey}[2][leanink]{\begingroup
  \sbox\lean@box{\upshape\mdseries\sffamily\fontsize{0.64em}{0.7em}\selectfont\color{leanink!75}#2}%
  \lean@w=\wd\lean@box \ifdim\lean@w>\z@ \advance\lean@w 0.243em \fi
  \begin{tikzpicture}[x=0.54em,y=0.54em,baseline=0pt,line cap=round,line join=round]
    \fill[leanedge,rounded corners=2pt] (-0.5,-0.6) rectangle ([xshift=\lean@w]3.5,1.3);
    \draw[leanedge,line width=0.4pt,fill=leanface,rounded corners=2pt]
      (-0.5,-0.38) rectangle ([xshift=\lean@w]3.5,1.42);
    \begin{scope}[draw=#1,line width=0.056em]
      \draw (0,1) -- (0,0) -- (1.266,0) -- (1.266,1) -- (0.624,1) (0.624,0.5) -- (1.266,0.5);
      \draw (1.266,1) -- (1.734,0) -- (2.193,1) (1.5,0.5) -- (1.963,0.5);
      \draw (2.193,0) -- (2.193,1) -- (3,0) -- (3,1);
    \end{scope}
    \ifdim\lean@w>\z@
      \node[anchor=base west,inner sep=0pt] at (3.45,0.05) {\usebox\lean@box};
    \fi
  \end{tikzpicture}\endgroup}
\newcommand{\leanmark}{\leankey{}}
\newcommand{\leanok}{\lean@record{\leanmark}}
\newcommand{\leanlink}[3]{\expandafter\gdef\csname leanurl@#1\endcsname{#2\#L#3}}
\newcommand{\leanblob}{https://github.com/Mordecai2001/weakly-modular-guarantees-lean/blob/88cc9bef7fd881723856c65f680d9521e647f6f5/}
\leanlink{Blocks.comparisons}{WeaklyModularCurvature/Blocks.lean}{162}
\leanlink{Blocks.limits}{WeaklyModularCurvature/Blocks.lean}{145}
\leanlink{Blocks.sharp}{WeaklyModularCurvature/Blocks.lean}{87}
\leanlink{Clipped.clipped_attained}{WeaklyModularCurvature/Clipped.lean}{593}
\leanlink{Interaction.minimum4}{WeaklyModularCurvature/ExactOrders.lean}{24}
\leanlink{Interaction.minimum5}{WeaklyModularCurvature/ExactOrders.lean}{65}
\leanlink{Interaction.optimum4}{WeaklyModularCurvature/ExactOrders.lean}{9}
\leanlink{Interaction.optimum5}{WeaklyModularCurvature/ExactOrders.lean}{50}
\leanlink{Oracle.deterministic}{WeaklyModularCurvature/Oracle.lean}{166}
\leanlink{Oracle.randomized}{WeaklyModularCurvature/Oracle.lean}{180}
\leanlink{Prefix.fixed_pattern}{WeaklyModularCurvature/Pattern.lean}{21}
\leanlink{Prefix.minimum_iff}{WeaklyModularCurvature/PrefixMinimum.lean}{10}
\leanlink{Prefix.price_at_minimum}{WeaklyModularCurvature/Bounds.lean}{74}
\leanlink{RunExact.attained}{WeaklyModularCurvature/RunExact.lean}{212}
\leanlink{Schedule.G_equal_sizes}{WeaklyModularCurvature/Schedule.lean}{1258}
\leanlink{Schedule.G_front}{WeaklyModularCurvature/Schedule.lean}{1282}
\leanlink{Schedule.best_schedule}{WeaklyModularCurvature/Schedule.lean}{1348}
\leanlink{Schedule.schedule_attained}{WeaklyModularCurvature/Schedule.lean}{1127}
\leanlink{Schedule.schedule_bound}{WeaklyModularCurvature/Schedule.lean}{653}
\leanlink{Triples.geometric_lower}{WeaklyModularCurvature/Value.lean}{67}
\leanlink{Triples.sharp_endpoint}{WeaklyModularCurvature/Endpoint.lean}{33}
\leanlink{Triples.uniform_minimum}{WeaklyModularCurvature/UniformRegion.lean}{52}
\leanlink{first_bound}{WeaklyModularCurvature/First.lean}{578}
\leanlink{first_bound_run}{WeaklyModularCurvature/First.lean}{562}
\leanlink{first_dominates}{WeaklyModularCurvature/First.lean}{618}
\leanlink{jointY_ge_max_Phi}{WeaklyModularCurvature/Joint.lean}{72}
\leanlink{joint_bound_ge_credit}{WeaklyModularCurvature/Joint.lean}{130}
\leanlink{supermod_floor_run}{WeaklyModularCurvature/Credit.lean}{399}
\leanlink{theorem1_credit}{WeaklyModularCurvature/Credit.lean}{361}
\leanlink{theorem1_credit_Phi}{WeaklyModularCurvature/Credit.lean}{379}
\leanlink{theorem1_credit_run}{WeaklyModularCurvature/Credit.lean}{320}
\leanlink{theorem1_credit_run_Phi}{WeaklyModularCurvature/Credit.lean}{341}
\leanlink{theorem2_credit}{WeaklyModularCurvature/Credit.lean}{506}
\leanlink{theorem2_credit_Phi}{WeaklyModularCurvature/Credit.lean}{525}
\leanlink{theorem2_credit_run}{WeaklyModularCurvature/Credit.lean}{464}
\leanlink{theorem2_credit_run_Phi}{WeaklyModularCurvature/Credit.lean}{485}

\def\lean@first#1,#2\@nil{#1}
\newcommand{\lean@go}[1]{\edef\lean@f{\expandafter\lean@first\lean@names,\@nil}%
  \ifcsname leanurl@\lean@f\endcsname
    \href{\leanblob\csname leanurl@\lean@f\endcsname}{#1}%
  \else\hyperlink{\lean@target}{#1}\fi}
\newcommand{\lean@record}[1]{%
  \stepcounter{leanrow}%
  \ifcsname lean@kind@\@currenvir\endcsname
    \expandafter\ifx\csname lean@kind@\@currenvir\endcsname\@empty
      \protected@edef\lean@what{\@currentlabel}%
    \else
      \protected@edef\lean@what{\csname lean@kind@\@currenvir\endcsname~\@currentlabel}%
    \fi
    \edef\lean@back{\@currentHref}%
  \else
    \protected@edef\lean@what{\lean@entrytext}%
    \edef\lean@back{entry.\lean@entry}%
  \fi
  \edef\lean@target{leanrow.\arabic{leanrow}}%
  \protected@xdef\lean@rows{\unexpanded\expandafter{\lean@rows}%
    \noexpand\lean@row{\lean@target}{\lean@back}{\lean@what}%
    {\unexpanded\expandafter{\lean@file}}{\unexpanded\expandafter{\lean@names}}}%
  \lean@go{#1}\ %
  \gdef\lean@names{}\gdef\lean@file{}}
\newcommand{\lean@one}[1]{\edef\lean@n{\detokenize\expandafter{#1}}%
  \ifcsname leanurl@\lean@n\endcsname
    \href{\leanblob\csname leanurl@\lean@n\endcsname}{\texttt{\lean@n}}%
  \else\texttt{\lean@n}\fi}
\newcommand{\lean@list}[2]{%
  \def\lean@sep{}\@for\lean@i:=#2\do{\lean@sep#1{\lean@i}\def\lean@sep{, }}}
\newcommand{\lean@onefile}[1]{\texttt{\detokenize\expandafter{#1}.lean}}
\newcommand{\lean@row}[5]{%
  \raggedright\leavevmode\hypertarget{#1}{}\hyperlink{#2}{#3}
  & \raggedright\lean@list\lean@onefile{#4}
  & \raggedright\lean@list\lean@one{#5}\tabularnewline}
\newcommand{\leanmap}{%
  \begin{longtable}{@{}p{0.2\textwidth}p{0.22\textwidth}p{0.52\textwidth}@{}}
  \caption{The Lean declarations behind each statement marked \leanmark.}
  \label{tab:leanmap}\\
  \toprule
  Statement & Lean file & Lean declarations\tabularnewline
  \midrule
  \endfirsthead
  \toprule
  Statement & Lean file & Lean declarations\tabularnewline
  \midrule
  \endhead
  \lean@rows
  \bottomrule
  \end{longtable}}
\makeatother

\icmltitlerunning{Unified Weakly Modular Function Guarantees}
\hypersetup{pdftitle={Unified Weakly Modular Function Guarantees},
  pdfauthor={Rares-Mihail Neagu, Sriram Pemmaraju, Bijaya Adhikari}}

\begin{document}

\twocolumn[
  \icmltitle{Unified Weakly Modular Function Guarantees}

  \begin{icmlauthorlist}
    \icmlauthor{Rares-Mihail Neagu}{uiowa}
    \icmlauthor{Sriram Pemmaraju}{uiowa}
    \icmlauthor{Bijaya Adhikari}{uiowa}
  \end{icmlauthorlist}

  \icmlaffiliation{uiowa}{Department of Computer Science, University of Iowa, Iowa City, Iowa,
    USA}
  \icmlcorrespondingauthor{Rares-Mihail Neagu}{rneagu@uiowa.edu}

  \icmlkeywords{submodular maximization, batch greedy, curvature, weak submodularity,
    experimental design}

  \vskip 0.3in
]

\printAffiliationsAndNotice{}

Greedy algorithms choose sensors, training examples and experiments, often several per round.
For single items, \citet{bian2017guarantees} showed that curvature, the largest share of its gain
that an item can lose, sharpens the guarantee of greedy beyond submodular functions. For batches
the known guarantees at that generality ignore curvature, and adding it was left to future work. We add it. Our
curvature bound for batch greedy equals the guarantee of Bian et al.\ at batch size one, and for
larger batches it is the exact worst case given the parameters measured along the run. Before a
run, two curvatures alone determine the exact worst case for every schedule of batch sizes.
Splitting a batch never lowers it, while the direct extension of Bian et al.\ to batches can fall
when a round is added. Two further guarantees use inverse curvature and exceed the bound of Bian
et al.\ by up to $1/e$ on a family of coverage functions, although one round guarantees more there.
In batch active learning with high label noise, total curvature guarantees $0.77$ for three
rounds, against $0.74$ for the direct extension and $0.70$ for one round. It is informative only when the
noise variance is at least about twice the number of selections, which four benchmark datasets do
not reach. In that regime one round already attains $0.996$ of the optimum.

\section{Introduction}
\label{sec:intro}

Greedy selection scans all candidates once for every item it picks. When the candidates are a pool
too large for memory, each scan is slow, and picking several items per scan saves most of the time.
The risk is that items picked together carry the same information. Take three candidates, of which
two may be chosen. Candidates $a$ and $b$ carry the same information, worth $1$, and $c$ carries
different information, worth $0.9$. One scan picks $a$ and $b$, which are worth $1$ together. Two
scans pick $a$ and then $c$, worth $1.9$, which is optimal. How much can batches lose, and can we
know it before the run?

For one item at a time, \citet{bian2017guarantees} give the guarantee that we start from. We
maximize a monotone set function $F$ over sets of at most $k$ items. Greedy adds the item of largest
marginal gain at each step, and for submodular functions it attains at least $1-1/e$ of the
optimum~\citep{nemhauser1978analysis}. Beyond submodularity, the \emph{submodularity ratio}
$\gamma$ bounds the sum of individual gains from below by $\gamma$ times the joint
gain~\citep{das2011submodular}. The \emph{generalized curvature} $\alpha$ is the largest fraction
of its gain that an item can lose. With these two numbers \citet{bian2017guarantees} guarantee the
fraction
\[
 B_k=\frac{1-(1-\alpha\gamma/k)^k}{\alpha}
 \ \ge\ \frac{1-e^{-\alpha\gamma}}{\alpha}
\]
of the optimum, with value $\gamma$ at $\alpha=0$. The less an item can lose, the closer the
guarantee comes to $\gamma$. Curvature is what lifts the guarantee above $1-e^{-\gamma}$.

Beyond submodular functions this is known only for single items. \emph{Batch greedy} selects the $q$ items with the largest
individual gains in each of $l=k/q$ rounds. What it loses inside a batch is measured by the
\emph{supermodularity ratio} $\eta$, which bounds the joint gain of a group from below by $\eta$
times the sum of the individual gains~\citep{bogunovic2018robust}. Following
\citet{sakaue2020maximization}, we call $F$ \emph{weakly modular} when $\gamma$ and $\eta$ have
positive lower bounds. Both ratios equal one exactly when $F$ is modular.
\citet[Thm.~1]{sakaue2020maximization} and \citet[Thm.~3.1]{jagalur2021batch} independently
guarantee batch greedy the fraction $1-\prod_{i}(1-q_i\gamma\eta_{q_i}/k)$ for batches of
$q_1,\dots,q_l$ items, where $\eta_q$ is the supermodularity ratio over sets of at most $q$ items.
Curvature does not enter it. \citet[p.~12]{jagalur2021batch} write that adding it should be possible
and defer that to future work.

Two natural ways to add it fall short. Since $1-\eta\le\alpha$, one could hope to replace
$\alpha$ by $1-\eta$ in $B_k$. Proposition~\ref{prop:replacement} rules this out even for coverage
functions. One can also carry the argument of \citet{bian2017guarantees} to batches as it stands.
This direct extension is valid, but it can advise against another round. At $k=50$ and a curvature
of $0.3$ it falls from $0.706$ in one round to $0.669$ in five. The product bound above falls to
$0.546$ in ten rounds when it is given the same curvature through the floor
$\eta_q\ge1-\alpha+\alpha/q$.

Theorem~\ref{thm:batch} brings the curvature of \citet{bian2017guarantees} to batches. It
guarantees the fraction
\[
  \frac{1-(1-a\gamma\eta/l)^l}{a},
  \qquad a=1-\frac{1-\alpha}{\eta},
\]
with value $\gamma\eta$ at $a=0$. It uses $\eta$ only on the chosen batches. For $q=1$ we may
therefore take $\eta=1$ and recover $B_k$ exactly. For $q\ge2$ it is the exact worst case for every
feasible triple of parameters measured along a run (Proposition~\ref{prop:exact}). The new step
credits each item with its gain at the start of its round, and this lets $\eta$ lower the exponent
of curvature from $\alpha$ to $a$. The direct extension has $\alpha$ in place of $a$, but the
curvature constant it needs is a little smaller, so after a run the two are about equal.

Can we also go past $B_k$ for greedy itself? Let eight disjoint sets cover seven points each, let a
ninth set cover one point of each, and let many more sets cover one point of their own. Greedy with
eight choices takes the ninth set first and covers $50$ of the $56$ points that the optimum covers.
The ninth set becomes redundant once we hold the other eight, so $\alpha=1$ and $B_k$ is only
$0.656$. Yet at most one point of each set is counted twice, and $\eta=7/8$ sees this.
Theorem~\ref{thm:two} replaces $\alpha$ by the \emph{inverse curvature} $\beta$, which bounds how far a
gain can rise~\citep{bogunovic2018robust}. On submodular functions it guarantees $\eta^2$, which is
$0.766$ here, and
Theorem~\ref{cor:four} takes the stronger estimate in each round and gives $0.781$. On a family of
such functions both exceed $B_k$ by up to $1/e$. One round of top-$k$ selection guarantees even
more there, $0.877$, so these two bounds show what curvature misses and give no reason to add
rounds (Section~\ref{sec:inverse}).

The parameters of a run are known only after it. Theorem~\ref{thm:schedule} answers the question
before the run. It uses the two curvatures $\alpha$ and $\beta$ alone. From these it gives the
exact worst case of batch greedy for every schedule of batch sizes, and the worst case is attained.
Splitting a batch in two never lowers it (Corollary~\ref{cor:split}), so the guarantee never argues against another round. At
$k=50$ and a curvature of $0.3$ it rises from $0.706$ in one round to $0.740$ in ten and to $0.866$ for greedy,
where it is the bound of \citet{conforti1984submodular}. The gain over the
direct extension is smaller, up to about $0.05$ at $k=50$. For three candidates as above it guarantees
$0.500$ in one scan and $0.750$ in two. For a submodular objective its input is the total
curvature, which costs one scan beyond the first round of the run.

One recursion carries most of the paper. It tracks the gap between the optimum and the current
value, adds back a fraction of each chosen item's round-start gain and unrolls the rounds. Three
numbers specify each guarantee, the starting gap, the credit and the rate
(Table~\ref{tab:all}). Six known guarantees are instances, four of them special cases of a fifth,
and so is Theorem~\ref{thm:batch}. The recursion itself (Lemma~\ref{lem:rec}) is the standard
telescoping argument. Theorems~\ref{cor:four} and~\ref{thm:schedule} need their own inductions, and
runs that choose optimal items need an induction over the missing ones (Lemma~\ref{lem:overlap}).
We formalize Theorems~1 to 3 and~\ref{thm:schedule}, Example~\ref{ex:greedy} and Propositions~2, 3, 5 to 7
and~\ref{prop:oracle} in Lean~4~\citep{lean4,mathlib20}, marked by \leanmark.

In our learning experiments most of the improvement comes from having curvature in the batch bound
at all. On 20 candidates of batch active learning with the highest noise variance, total curvature
guarantees $0.77$ for three rounds before the run, against $0.74$ for the direct extension and
$0.70$ for one round. The guarantee has limits. At $k=50$ it reaches $0.7$ with fewer scans than
greedy in 9 of 32 active learning settings. All nine have a noise variance of at least $100$, where
one round already attains $0.998$ of what greedy attains.
With 50 selections from the full datasets, where the parameters are polynomial-time bounds, the
median gain after the run is $0.020$.

\section{Setting}
\label{sec:setting}

Let $V$ be a finite ground set of items and let $F:2^V\to\mathbb R$ be a monotone set function
with $F(\varnothing)=0$ and $F(O)>0$. The gain of an item $j$ and of a set $T$ at a set $S$ are
\[
 \rho_j(S)=F(S\cup\{j\})-F(S),\quad \rho_T(S)=F(S\cup T)-F(S).
\]
Monotonicity means $\rho_T(S)\ge0$ for all $S$ and $T$, and gains add along a chain. For
$T=\{t_1,\ldots,t_m\}$ and $T_i=\{t_1,\ldots,t_i\}$ with $T_0=\varnothing$,
\begin{equation}
\label{eq:tele}
 \rho_T(S)=\sum_{i=1}^m\rho_{t_i}(S\cup T_{i-1}).
\end{equation}
$F$ is submodular when $\rho_j(U)\le\rho_j(S)$ for all $S\subseteq U$ and $j\notin U$. By
\eqref{eq:tele} this is equivalent to $\rho_T(S)\le\sum_{j\in T}\rho_j(S)$ for all disjoint $S$ and
$T$~\citep{soma2015generalization}.

\subsection{Batch greedy}

Batch greedy (Algorithm~\ref{alg:batch} in the appendix) adds the $q$ items of largest
gain in each of $l=k/q$ rounds, breaking ties arbitrarily, so for $q=1$ it is greedy. Let $O$ be an optimal set, with $|O|=k$ and
$F(O)=\max_{|S|\le k}F(S)$. The round-start gain of an item in round $i$ is its gain at
$A_{i-1}$. The analysis of round $i$ uses three quantities:
\begin{gather*}
 P_i=\sum_{a\in Q_i}\rho_a(A_{i-1}),\qquad R_i=\rho_{Q_i}(A_{i-1}),\\
 D_i=F(O)-F(A_{i-1}).
\end{gather*}
Here $P_i$ is the sum of the round-start gains of the batch, $R_i=F(A_i)-F(A_{i-1})$ is the gain
it achieves and $D_i$ is the gap to the optimum, to which curvature will add a credit.

\subsection{Parameters}

The submodular inequality $\rho_T(S)\le\sum_{j\in T}\rho_j(S)$ is an upper bound on the gain of
a set, and the reverse inequality is a lower bound. Two ratios relax them by constant factors.

\begin{definition}[Submodularity ratio~\citep{das2011submodular}]
\label{def:gamma}
$\gamma\in(0,1]$ satisfies $\gamma\,\rho_T(S)\le\sum_{j\in T}\rho_j(S)$ for all disjoint $S$
and $T$.
\end{definition}

\begin{definition}[Supermodularity ratio~{\citep[Def.~1]{bogunovic2018robust}}]
\label{def:eta}
$\eta\in(0,1]$ satisfies $\eta\sum_{j\in T}\rho_j(S)\le\rho_T(S)$ for all disjoint $S$
and $T$.
\end{definition}

For nonnegative gains $\rho_T(S)$ is at least the largest individual gain, so $\eta\ge1/|V|$ is
available, and every submodular $F$ has $\gamma=1$. The two curvatures instead compare the gain
of one item at two nested sets.

\begin{definition}[Generalized curvature~\citep{bian2017guarantees}]
\label{def:alpha}
$\alpha\in[0,1]$ satisfies $\rho_j(U)\ge(1-\alpha)\rho_j(S)$ for all $S\subseteq U$ and
$j\notin U$.
\end{definition}

\begin{definition}[Inverse generalized curvature~\citep{bogunovic2018robust}]
\label{def:beta}
$\beta\in[0,1]$ satisfies $\rho_j(S)\ge(1-\beta)\rho_j(U)$ for all $S\subseteq U$ and
$j\notin U$.
\end{definition}

The curvature $\alpha$ bounds how far the gain of an item can fall as the set grows and $\beta$
how far it can rise, and $F$ is modular exactly when $\alpha=\beta=0$. The parameters of a
function are the best constants, and the theorems hold for any valid ones. The proofs use
Definition~\ref{def:gamma} only for $|T|\le k$, so the best constant $\gamma_k\ge\gamma$ over
those pairs \citep{das2011submodular} may replace $\gamma$ everywhere, and summing the inequality
of $\beta$ along \eqref{eq:tele} gives $\gamma\ge1-\beta$
\citep[Prop.~1]{bogunovic2018robust}. Without $\gamma$ or $\beta$ greedy can attain an
arbitrarily small fraction of the optimum even at $\eta=1$ and $\alpha=0$
(Appendix~\ref{app:known}).

\begin{problem}
\label{prob:main}
Given a monotone $F$ with $F(\varnothing)=0$ and the parameters $\alpha$, $\beta$, $\gamma$ and
$\eta$, find a lower bound on $F(A_l)/F(O)$ that holds for every run of batch greedy and equals
$1$ when $F$ is modular.
\end{problem}

\section{Known and New Guarantees from One Recursion}
\label{sec:framework}

\begin{table*}[t]
\caption{Guarantees as fractions of $F(O)$. Each row gives the gap
$D_i=\tau F(O)-F(A_{i-1})+\lambda\sum_{j<i}P_j$ and the rate $\theta$ of Lemma~\ref{lem:rec},
which yields the guarantee with $c=1-\lambda/\eta$ ($\eta=1$ in the greedy rows). The last column
simplifies the finite form $\frac1c[1-(1-c\theta)^l]$ that Lemma~\ref{lem:rec} returns, and for
\ref{k:sakaue} that finite form, which the experiments use, is the bound of
\citet[Thm.~1]{sakaue2020maximization} and \citet[Thm.~3.1]{jagalur2021batch}.}
\label{tab:all}
\vskip 0.1in
\centering
\small
\setlength{\tabcolsep}{4pt}
\renewcommand{\arraystretch}{1.3}
\begin{tabular}{@{}lllcccc@{}}
\toprule
Parameters & Algorithm & Source & $\tau$ & $\lambda$ & $\theta$ & Guarantee\\
\midrule
none, $F$ submodular & greedy & \citet{nemhauser1978analysis}, \ref{k:nwf} & $1$ & $0$ & $\frac1k$ & $1-1/e$\\
$\alpha$, $F$ submodular & greedy & \citet{conforti1984submodular}, \ref{k:cc} & $1$ & $1-\alpha$ & $\frac1k$ & $\frac1\alpha(1-e^{-\alpha})$\\
$\gamma$ & greedy & \citet{das2011submodular}, \ref{k:dk} & $1$ & $0$ & $\frac\gamma k$ & $1-e^{-\gamma}$\\
$\alpha,\gamma$ & greedy & \citet{bian2017guarantees}, \ref{k:bian} & $1$ & $1-\alpha$ & $\frac\gamma k$ & $\frac1\alpha(1-e^{-\alpha\gamma})$\\
$\beta$ & greedy & cf.\ \citet{bogunovic2018robust}, \ref{k:bog} & $1$ & $0$ & $\frac{1-\beta}k$ & $1-e^{-(1-\beta)}$\\
\midrule
$\gamma,\eta$ & batch greedy & \citet{sakaue2020maximization}, \ref{k:sakaue} & $1$ & $0$ & $\frac{q\gamma\eta}k$ & $1-e^{-\gamma\eta}$\\
$\alpha,\gamma,\eta$ & batch greedy & ours, Theorem~\ref{thm:batch} & $1$ & $1-\alpha$ & $\frac{q\gamma\eta}k$ & $\frac1a(1-e^{-a\gamma\eta})$, $a=1-\frac{1-\alpha}\eta$\\
$\beta,\gamma,\eta$ & batch greedy & ours, Theorem~\ref{thm:two} & $\gamma\eta$ & $\eta(1-\beta)$ & $\frac{q\gamma\eta}k$ & $\frac{\gamma\eta}\beta(1-e^{-\beta\gamma\eta})$\\
$\alpha,\beta,\gamma,\eta$ & batch greedy & ours, Theorem~\ref{cor:four} & both & both & $\frac{q\gamma\eta}k$ & at least both above\\
\bottomrule
\end{tabular}
\end{table*}

The first eight rows of Table~\ref{tab:all} share a proof, given for the known ones in
Appendix~\ref{app:known}. Each bounds a gap at the start of round $i$ by a multiple of the
round-start gains $P_i$ of the batch, which in turn bound its gain $R_i$. The gain reduces the
gap, a credit of $\lambda P_i$ restores part of it, and the next lemma unrolls the rounds.

\begin{lemma}[Gap recursion]
\label{lem:rec}
Let $\theta>0$ with $l\theta\le1$, let $\eta\in(0,1]$ and $\lambda\in[0,\eta]$, and let
$c=1-\lambda/\eta$. If reals $D_i$, $P_i$ and $R_i$ satisfy $R_i\ge\eta P_i\ge\theta D_i$ for
$i\le l$ and $D_{i+1}=D_i-R_i+\lambda P_i$ for $i<l$, then
\[
 \textstyle\sum_{i=1}^lR_i\ge\frac1c\bigl[1-(1-c\theta)^l\bigr]D_1,
\]
where the right side means $l\theta D_1$ when $c=0$.
\end{lemma}

The proof, in Appendix~\ref{app:known}, is a backward induction on the suffix sums. For greedy
on a submodular $F$ \citep{nemhauser1978analysis}, monotonicity, submodularity and the greedy
choice give $D_i\le\rho_{O\setminus A_{i-1}}(A_{i-1})\le kR_i$ for $D_i=F(O)-F(A_{i-1})$, and
Lemma~\ref{lem:rec} with $P_i=R_i$, $\eta=1$, $\lambda=0$ and $\theta=1/k$ gives
$1-\frac1e$. The gap $F(O)-\alpha F(A_{i-1})$ of \citet{conforti1984submodular} is the case
$\lambda=1-\alpha$. Batch greedy changes only the middle of the chain: the supermodularity ratio
relates $R_i$ to $P_i$, and the $q$ largest round-start gains are on average at least as large as
those of the missing items of $O$.

\begin{lemma}[{Averaging step, \citealp[Eq.~(A.4)]{sakaue2020maximization}}]
\label{lem:avg}
In every round
$\frac1k\sum_{o\in O\setminus A_{i-1}}\rho_o(A_{i-1})\le\frac{P_i}{q}$.
\end{lemma}

\begin{lemma}[Batch step, \citealp{sakaue2020maximization} and \citealp{jagalur2021batch}]
\label{lem:batch}
Every round of batch greedy satisfies
\[
 R_i\ge\eta P_i\ge\frac{q\gamma\eta}{k}\,\rho_{O\setminus A_{i-1}}(A_{i-1}).
\]
\end{lemma}

Both steps are Definitions~\ref{def:gamma} and~\ref{def:eta} at the batch
(Appendix~\ref{app:known}), and with $\rho_{O\setminus A_{i-1}}(A_{i-1})\ge D_i$ they give the
guarantee $1-(1-\frac{q\gamma\eta}{k})^{l}\ge1-e^{-\gamma\eta}$ of \ref{k:sakaue}, which we call
the guarantee without curvature.

\section{Curvature Guarantees for Batch Greedy}
\label{sec:method}

Curvature improves a guarantee when the gap credits the chosen items with part of their gains.
For greedy \citet{conforti1984submodular} and \citet{bian2017guarantees} credit each item with
the fraction $1-\alpha$ of its gain. Three natural extensions to batches fall short. Replacing
$\alpha$ by the smaller $1-\eta$ gives a false guarantee (Proposition~\ref{prop:replacement}),
treating each batch as one item analyzes a different algorithm, which picks the best
$q$-set~\citep{liu2018performance}, and crediting the realized batch gain keeps the exponent
$\alpha$. We credit each item with the fraction $1-\alpha$ of its round-start gain, and the
supermodularity ratio lowers the exponent to $a\le\alpha$. The proofs below treat only runs that
avoid $O$, or avoid it before the last round, and Section~\ref{sec:overlap} covers the rest.
Section~\ref{sec:schedule} turns to the guarantee before a run.

\subsection{The curvature guarantee}
\label{sec:run}

The guarantee of this section holds with global parameters. Once a run is over, its own parameters
are tighter, because the inequalities are needed only at the sets the run visited. Two runs on the
same function can then have different guarantees.

Summing the inequality of $\alpha$ along \eqref{eq:tele} gives
$\rho_T(S)\ge(1-\alpha)\sum_{j\in T}\rho_j(S)$, so every function has $\eta\ge1-\alpha$ and
$1-\eta$ is the smaller of two measures of how far $F$ is from supermodular. Replacing $\alpha$
by $1-\eta$ in \ref{k:bian} would give $\frac1{1-\eta}(1-e^{-(1-\eta)\gamma})$, but that
guarantee is false.

\begin{tightprop}[No replacement]
\label{prop:replacement}
For every $k\ge2$ a coverage function with $\gamma=\alpha=1$ and $\eta\ge\frac12$ has a run of
greedy that attains $1-(1-\frac1k)^k\le\frac34$ of the optimum, while the replaced guarantee
promises at least $2(1-e^{-1/2})>0.78$.
\end{tightprop}

Each element lies in one optimal set and in at most one set that greedy chooses, so a set of
items gains at least half the sum of their gains (Appendix~\ref{app:tight}). Moreover
\citet[Thm.~4]{sakaue2020maximization} shows that with $\gamma=1$ and $\eta\ge\frac12-o(1)$ no
algorithm with polynomially many queries exceeds $1-1/e$, against the $0.787$ of the replacement.

\begin{lemma}[{Curvature step, cf.\ \citealp{conforti1984submodular} and \citealp[Lemma~1]{bian2017guarantees}}]
\label{lem:curv}
If $A_{i-1}\cap O=\varnothing$, then $F(O)+(1-\alpha)\sum_{j<i}P_j\le F(A_{i-1}\cup O)$.
\end{lemma}

\begin{proof}
Add the items of $A_{i-1}$ to $O$ round by round. An item $t\in Q_j$ is added to a set $U$ that
contains $A_{j-1}$ but not $t$, so Definition~\ref{def:alpha} gives
$\rho_t(U)\ge(1-\alpha)\rho_t(A_{j-1})$. These gains sum to $F(A_{i-1}\cup O)-F(O)$ by
\eqref{eq:tele}, and the round-start gains of $Q_j$ sum to $P_j$.
\end{proof}

\setcounter{theorem}{0}
\begin{theorem}[Curvature bound]
\label{thm:batch}\lean{theorem1_credit,theorem1_credit_Phi,theorem1_credit_run,theorem1_credit_run_Phi}\leanfile{Credit}\leanok
Under\clubpenalty=10000\ Definitions~\ref{def:gamma} to~\ref{def:alpha} with $\eta\ge1-\alpha$ (true for the best constants),
let $a=1-(1-\alpha)/\eta$. Batch greedy satisfies
\begin{align*}
 F(A_l)&\ge\frac1a\Bigl[1-\Bigl(1-\frac{qa\gamma\eta}{k}\Bigr)^{l}\Bigr]F(O)\\
 &\ge\frac1a\bigl(1-e^{-a\gamma\eta}\bigr)F(O).
\end{align*}
For $a=0$ both bounds mean their limit $\gamma\eta F(O)$.
\end{theorem}

\begin{proof}
Take a run that chooses no item of $O$ before its last round, and let
$D_i=F(O)-F(A_{i-1})+(1-\alpha)\sum_{j<i}P_j$. Lemma~\ref{lem:curv} gives
$D_i\le\rho_{O\setminus A_{i-1}}(A_{i-1})$, so Lemma~\ref{lem:batch} gives
$R_i\ge\eta P_i\ge\frac{q\gamma\eta}kD_i$. Since $D_{i+1}=D_i-R_i+(1-\alpha)P_i$ and
$D_1=F(O)$, Lemma~\ref{lem:rec} with $\lambda=1-\alpha$ and $\theta=q\gamma\eta/k$ gives the
first bound, and $(1-x/l)^l\le e^{-x}$ gives the second. Lemma~\ref{lem:overlap} gives the
first bound for every run.
\end{proof}
We call Theorem~\ref{thm:batch} the curvature guarantee. Its gap falls by
$R_i-(1-\alpha)P_i\ge aR_i$ in round $i$, because $P_i\le R_i/\eta$, while the gap of
\citet{bian2017guarantees} falls by $\alpha R_i\ge aR_i$. Definition~\ref{def:eta} enters only
at the batch $T=Q_i$, and a batch of one item satisfies it with $\eta=1$. For $q=1$ the theorem
is therefore the guarantee
\ref{k:bian} of \citet{bian2017guarantees}, and for $\alpha=1$ it is \ref{k:sakaue}. One
comparison bounds all three of our run guarantees. With one $\eta$ for all sets none of them exceeds
$\gamma\eta$, by Bernoulli's inequality, and one round of top-$k$ selection already guarantees that
much (Appendix~\ref{app:separate}). Extra rounds therefore raise the guarantee only when $\eta$ is
larger on batches than on $k$-sets. For $q\ge2$ Theorem~\ref{thm:batch} is also attained on a range
of global parameters (Proposition~\ref{prop:global}).

Carrying the credit of \citet{bian2017guarantees} to batches without the round-start step gives
the same expression with $\alpha$ in place of $a$, which is the direct extension used throughout.
It credits an item at the prefix where it is added, so it needs Definition~\ref{def:alpha} at
every set between $A_{i-1}$ and $A_{i-1}\cup Q_i$, while Theorem~\ref{thm:batch} needs it at
$A_{i-1}$ alone, where the constant is a little larger. Curvature also bounds $\eta$ on batches,
since every function satisfies Definition~\ref{def:eta} on sets of at most $q$ items with
$\eta=1-\alpha+\alpha/q$ (Appendix~\ref{app:batchfloor}), so $\eta$ may be replaced by
$\max(\eta,1-\alpha+\alpha/q)$.

The run inequalities ask Definitions~\ref{def:gamma} to~\ref{def:beta} to hold only where a run
needs them: the ratio $\gamma$ at each round start, the ratio $\eta$ on the chosen batch, the
curvature above the round start, the inverse curvature against the empty set, and the ratio
$\eta$ at the empty set for sets that contain the run. The appendix opens with
Definition~\ref{def:run}, which states the five parts (a) to (e), and
$\gamma_A,\eta_A,\alpha_A,\beta_A$ are the best constants for (a) to (d).
Theorem~\ref{thm:batch} uses only (a) to (c), while Theorems~\ref{thm:two} and~\ref{cor:four}
need one ratio for (b) and (e) together, which can be smaller than $\eta_A$, so we report the
best of the three bounds (Table~\ref{tab:ratios}). The run gives $\eta_A$ and $\beta_A$ directly,
while the other constants involve unchosen items, and estimating any one global parameter to
additive error below $0.1$ with probability $2/3$ takes exponentially many value queries in
general (Proposition~\ref{prop:oracle}). What the parameters of a run guarantee is not the best
estimate for that run: the online bound extending \citet[Thm.~4]{leskovec2007cost} is usually
larger and is the number to quote afterwards. Appendix~\ref{app:scale} gives polynomial-time
bounds for the three objectives.

\begin{tightprop}[Sharpness for run parameters]
\label{prop:exact}\lean{RunExact.attained,supermod_floor_run,theorem1_credit_run}\leanfile{RunExact,Credit}\leanok
Fix $k=ql$ with $q\ge2$ and $l\ge1$. Among runs satisfying
Definition~\ref{def:run}(a) to (c) with $F(O)>0$, the feasible triples
$(\gamma_A,\eta_A,\alpha_A)=(\gamma,\eta,\alpha)$ are those with
$0<\gamma\le1$, $0\le\alpha\le1$ and
\[
  1-\alpha+\alpha/q\le\eta\le1.
\]
For each feasible triple, the minimum of $F(A_l)/F(O)$ equals the finite bound
in Theorem~\ref{thm:batch}. A function on $2k$ items attains it with all three
best run constants equal to the prescribed values.
\end{tightprop}

\subsection{Inverse curvature}
\label{sec:inverse}

The inverse curvature $\beta$ is to $\alpha$ what $\gamma$ is to $\eta$. It bounds how far the gain
of an item can rise. Exchanging the roles of the two curvatures gives a second guarantee, which also
uses Definition~\ref{def:eta} at the empty set.

\begin{theorem}[Inverse-curvature bound]
\label{thm:two}\lean{theorem2_credit,theorem2_credit_Phi,theorem2_credit_run,theorem2_credit_run_Phi}\leanfile{Credit}\leanok
Under Definitions~\ref{def:gamma}, \ref{def:eta} and~\ref{def:beta}, batch greedy satisfies
\begin{align*}
 F(A_l)&\ge\frac{\gamma\eta}{\beta}\Bigl[1-\Bigl(1-\frac{q\beta\gamma\eta}{k}\Bigr)^{l}\Bigr]F(O)\\
 &\ge\frac{\gamma\eta}{\beta}\bigl(1-e^{-\beta\gamma\eta}\bigr)F(O).
\end{align*}
For $\beta=0$ both bounds mean their limit $(\gamma\eta)^2F(O)$.
\end{theorem}

The proof follows that of Theorem~\ref{thm:batch} with the gap
$D_i=\gamma\eta F(O)-F(A_{i-1})+\eta(1-\beta)\sum_{j<i}P_j$ (Appendix~\ref{app:inverse}). The
bound is at most $(\gamma\eta)^2$, so it beats Theorem~\ref{thm:batch} only when
$\gamma\eta>0.71455$. The gaps of the two theorems
bound the same gain of the missing items of $O$ in every round, so taking the larger of the two estimates in each round gives a guarantee that can exceed both.

\begin{theorem}[Joint bound]
\label{cor:four}\lean{first_bound,first_bound_run,first_dominates,joint_bound_ge_credit,jointY_ge_max_Phi}\leanfile{First,Joint}\leanok
Under Definitions~\ref{def:gamma} to~\ref{def:beta} with $\eta\ge1-\alpha$ (true for the best constants), set
$a=1-(1-\alpha)/\eta$, $x=\gamma\eta$, $h=x/l$, $y_0=0$ and $y_1=h$.
For $1\le i<l$ let
\[
 y_{i+1}=y_i+h\max\left\{1-ay_i,\ x-\frac{l\beta}{l-1}(y_i-h)\right\}.
\]
Then $F(A_l)\ge y_lF(O)$, and $y_l$ is at least both finite bounds of
Theorems~\ref{thm:batch} and~\ref{thm:two} with these constants.
\end{theorem}

\begin{figure}[t]
\centering
\includegraphics[width=\columnwidth]{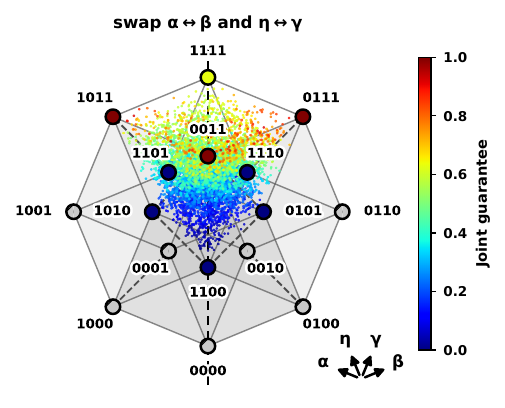}
\caption{The exponential joint guarantee of Theorem~\ref{cor:four} at 5{,}000 sampled parameter
points, with corner labels $(\alpha,\beta,\gamma,\eta)$. Reflection swaps $\alpha$ with $\beta$ and
$\gamma$ with $\eta$, and never raises the guarantee when $\gamma(1-\alpha)\ge\eta(1-\beta)$
(Appendix~\ref{app:symmetry}). Grey regions and hatched corners violate the curvature
inequalities~\citep[Prop.~1]{bogunovic2018robust}.}
\label{fig:tesseract}
\end{figure}

On a family of coverage functions (Example~\ref{ex:greedy}) Theorems~\ref{thm:two}
and~\ref{cor:four} gain $1/e$ over $B_k$ in the limit, which at $k=8$ reads $0.766$ and $0.781$
against $0.656$, while one round guarantees $0.877$ there, in line with the comparison in
Section~\ref{sec:run}. With all four inequalities imposed on the whole function, one run can attain
Theorem~\ref{cor:four} at every round (Proposition~\ref{prop:jointtight}). Figure~\ref{fig:tesseract}
shows it over all four parameters.

\subsection{Runs that choose items of the optimal set}
\label{sec:overlap}

Lemmas~\ref{lem:curv} and~\ref{lem:superadd} assume $A_{i-1}\cap O=\varnothing$ because a chosen
item of $O$ gains nothing at a set that contains $O$. In a run of greedy in Appendix~\ref{app:overlap}
the gap bound of \ref{k:bian} therefore fails.

\begin{lemma}[Every run]
\label{lem:overlap}
The first bounds of Theorems~\ref{thm:batch} and~\ref{thm:two} and the bound of
Theorem~\ref{cor:four} hold for every run of batch greedy.
\end{lemma}

The proof in Appendix~\ref{app:overlap} credits only the chosen items outside $O$. A round that
chooses items of $O$ loses their credit, but fewer items are missing afterwards, and the higher rate
of the later rounds outweighs the loss.

\subsection{Before the run: the exact worst case}
\label{sec:schedule}

The parameters of a run are known only after it, while the schedule of batch sizes is fixed before
any gain is evaluated. For submodular objectives and equal batches, the curvature and the global
supermodularity ratio fix the worst case.

\begin{corollary}[Exact submodular worst case]
\label{cor:subexact}
Let $q\ge2$. Over monotone submodular objectives with $F(O)>0$, curvature at most $\alpha$ and global supermodularity ratio at least $\eta$, put $r=\max\{\eta,1-\alpha+\alpha/q\}$, $a_r=1-(1-\alpha)/r$ and $z=1-a_r r/l$. Let $m$ be the first $i\ge0$ with $z^i\le r$, or $l$ if none occurs earlier. Then
\[
 \min\frac{F(A_l)}{F(O)}
 =\frac{1-z^m}{a_r}+(l-m)\frac{r^2}{l},
\]
with first term $mr/l$ if $a_r=0$.
\end{corollary}
The minimum allows adverse tie choices, and Appendix~\ref{app:jointtight} proves it. For greedy,
Proposition~\ref{prop:prefix} reduces the global minimum to one linear program per overlap
pattern, and with $\gamma=1$, $\beta=0$ and $\eta=0.8$ it is $0.789$, $0.777$ and $0.769$ for
$k=4,6,8$ (Appendix~\ref{app:q1}), below the $\eta$ that one round guarantees.

The two curvatures alone also decide it, for every schedule and beyond submodular functions.

\begin{theorem}[Exact worst case from the curvatures]
\label{thm:schedule}\lean{Schedule.schedule_bound,Schedule.schedule_attained,Schedule.G_equal_sizes,Schedule.G_front,Schedule.best_schedule}\leanfile{Schedule}\leanok
Let round $i$ of batch greedy choose $q_i\ge1$ items, with $\sum_iq_i=k$. Let $\beta<1$ and
$\gamma=\frac{k(1-\beta)}{k-\beta}$. Under Definitions~\ref{def:alpha} and~\ref{def:beta} every run
satisfies the next bound, and for all $\alpha$, $\beta$ and $q_1,\dots,q_l$ some run with adverse
tie choices attains it.
\[
 \frac{F(A_l)}{F(O)}\ge\frac\gamma k\sum_{i=1}^l\Bigl(1-\frac{\alpha\gamma}k\Bigr)^{i-1}\bigl(\alpha+(1-\alpha)q_i\bigr).
\]
\end{theorem}

\begin{proof}[Proof idea]
On sets of at most $k$ items $\beta$ alone gives Definition~\ref{def:gamma} with this $\gamma$. Take
a run that chooses no item of $O$, let $D_i$ be the gap of Theorem~\ref{thm:batch} and let $m_i$ be the
smallest round-start gain in $Q_i$. The $k$ items of $O$ gain at most $m_i$ each, so
Lemma~\ref{lem:curv} gives $\gamma D_i\le km_i$. Adding the largest item of $Q_i$ first gives
$R_i\ge(\alpha+(1-\alpha)q_i)m_i$, and a backward induction over the rounds gives the bound.
Appendix~\ref{app:schedule} gives the full proof, which also covers runs that choose items of $O$, and
builds the attaining instance.
\end{proof}

Another round never lowers this guarantee, which needs its own proof.

\begin{corollary}[Splitting a batch]
\label{cor:split}
Replace one batch of a schedule by two nonempty batches of the same total size. The bound of
Theorem~\ref{thm:schedule} does not fall.
\end{corollary}

Write $z=1-\alpha\gamma/k$ and let $q_i$ split into $q'$ and $q''$. Up to the factor $z^{i-1}$, the two new
terms exceed the old one by $\frac{\alpha\gamma}k[z(1-T)-(1-\alpha)\frac\gamma kq'']$, where $T$ is the
weight the later rounds carry, and $1-T\ge\gamma q_i/k$ because
$\alpha+(1-\alpha)q\le q$ (Appendix~\ref{app:rounds}). No earlier bound we know has this
property, so a fall in one of them is a defect of the bound. At $k=10$ the product bound falls on
24{,}150 of 112{,}896 splits, by up to $0.24$ (Appendix~\ref{app:rounds}). The direct extension falls
rarely, but it falls where it matters: at $k=50$ and curvature $0.3$ it drops from $0.706$ for one
round to $0.674$ when that round is split in two.

Theorem~\ref{thm:schedule} settles what \citet{jagalur2021batch} defer when only the curvatures
are known. For equal batches, $\alpha>0$ and $\beta=0$ it is
$(q(1-\alpha)+\alpha)[1-(1-\alpha/k)^l]/\alpha$, which is Corollary~\ref{cor:subexact} without
$\eta$, and at $q=1$ it is the guarantee of \citet{conforti1984submodular}, so the greedy column
of the tables below is theirs. The guarantee is linear in the batch sizes and the weight $z^{i-1}$
of $q_i$ falls with the round, so among the schedules with $l$ rounds the largest guarantee
belongs to one batch of $k-l+1$ items followed by single items. The runs rank the
schedules the other way: over 660 pairs equal batches were better in 518 and worse in 58
(Appendix~\ref{app:rounds}), so the front-loaded schedule is a guarantee, not a recommendation.

Parallel greedy over agents prefers even rounds instead~\citep{sun2020distributed}, because agents
that decide together may pick the same item (Appendix~\ref{app:rounds}).

A round is one pass over the candidates. For a submodular objective the input is the total
curvature, which costs $2n+1$ values: the $n$ singleton values are the first pass of the run, and
$F(V)$ with the values $F(V\setminus\{j\})$ form one further pass. For the information gain of a
Gaussian linear model that pass is one more scan of a stored pool, since the first scan
accumulates $\sum_ix_ix_i^\top$ and each $F(V\setminus\{j\})$ is a rank-one downdate of it. The
proof compares marginals only inside $A_{i-1}\cup O$, so a bound over sets of at most $2k-1$
items is enough, and with unit prior variance and rows of norm at most $R$ it is
$(2k-1)R^2/(\sigma^2+(2k-1)R^2)$ with no queries at all (Proposition~\ref{prop:smallcurv}). A run
of $l$ rounds with its guarantee therefore costs $l+1$ passes against the $k$ of greedy, and
Table~\ref{tab:passes} shows what each pass adds. We do not measure what a pass costs.

\begin{table}[t]
\caption{What a pass buys. Theorem~\ref{thm:schedule} at $k=50$ and $\beta=0$ against the rounds
$l$ and the $l+1$ passes a run and its guarantee cost, for equal batches (eq.) and for the best
schedule, one batch of $k-l+1$ items and then single items. Earlier is the bound of
\citet{sakaue2020maximization} and \citet{jagalur2021batch} and direct is the credit of
\citet{bian2017guarantees} carried to batches, both on equal batches and fed with the same total
curvature through the batch floor. At $l=50$ all three of direct, eq.\ and best are the bound of
\citet{conforti1984submodular}. Greedy costs $50$ passes.}
\label{tab:passes}
\vskip 0.1in
\centering\small
\begin{tabular}{@{}lcccccc@{}}
\toprule
$\alpha$, $l$ & 1 & 2 & 5 & 10 & 25 & 50\\
passes & 2 & 3 & 6 & 11 & 26 & 51\\
\midrule
$0.3$ earlier & 0.706 & 0.585 & 0.546 & 0.546 & 0.579 & 0.636\\
$0.3$ direct & 0.706 & 0.674 & 0.669 & 0.687 & 0.754 & 0.866\\
$0.3$ eq. & 0.706 & 0.710 & 0.721 & 0.740 & 0.792 & 0.866\\
$0.3$ best & 0.706 & 0.712 & 0.729 & 0.755 & 0.816 & 0.866\\
\midrule
$0.5$ earlier & 0.510 & 0.452 & 0.442 & 0.461 & 0.533 & 0.636\\
$0.5$ direct & 0.510 & 0.486 & 0.493 & 0.525 & 0.629 & 0.790\\
$0.5$ eq. & 0.510 & 0.517 & 0.539 & 0.574 & 0.667 & 0.790\\
$0.5$ best & 0.510 & 0.520 & 0.548 & 0.591 & 0.694 & 0.790\\
\midrule
$0.9$ earlier & 0.118 & 0.131 & 0.176 & 0.247 & 0.427 & 0.636\\
$0.9$ direct & 0.118 & 0.132 & 0.177 & 0.250 & 0.437 & 0.663\\
$0.9$ eq. & 0.118 & 0.135 & 0.183 & 0.258 & 0.446 & 0.663\\
$0.9$ best & 0.118 & 0.136 & 0.186 & 0.265 & 0.456 & 0.663\\
\bottomrule
\end{tabular}
\end{table}

Could another algorithm guarantee more? For submodular $F$, no algorithm that sees only the
gains at its current set can guarantee more than $1-\alpha(1-\frac1k)^l$ in $l$ rounds, and for
$k\le1{,}000$ the best schedule is within $0.03$ of this limit (Theorem~\ref{thm:limit}). The
limit does not cover algorithms that also query other sets.

\section{Experiments}
\label{sec:experiments}

Two questions decide whether the guarantee before the run is useful: how much it gains
over the earlier forms and over a single round, and when it is informative. A-optimal
design with noise variance $\sigma^2$ scores measurements by the drop in posterior variance of a
linear model~\citep{bian2017guarantees}, batch active learning scores unlabeled examples by the
mutual information between their labels and the parameters of that
model~\citep{houlsby2011bayesian,kirsch2019batchbald}, and gradient matching, which is not
submodular, picks training examples whose weighted gradients approximate the full gradient of a
softmax classifier~\citep{killamsetty2021gradmatch} with a ridge term $\lambda$. Each instance
has 20 candidates from a scikit-learn dataset~\citep{pedregosa2011scikit}, and we tabulate $F$ on
all $2^{20}$ subsets, which gives the optimum, the parameters and the mean over all $k$-sets.

\subsection{Before the run}

Table~\ref{tab:apri} compares the schedules at $k=6$ on active learning, where the median total
curvature falls from $0.88$ to $0.36$ as the label noise grows. The comparison that matters is
with the direct extension, the strongest earlier form we know, which at $q=1$ is the bound of
\citet{conforti1984submodular}. Theorem~\ref{thm:schedule} is above it by $0.009$ to $0.030$ for
three rounds in every row with $c<1$, and equals it for greedy. Against the product bound the
margin is larger, $0.020$ to $0.156$, but that bound cannot use curvature on single items at all,
and at $\sigma^2=10$ it gives $0.616$ for three rounds against $0.700$ for one.

What the schedules attain is a different matter. Over these instances one round of six attains
$0.955$ to $0.996$ of the optimum, three rounds of two $0.986$ to $1.000$, greedy $0.997$ to
$1.000$ and the mean random $k$-set $0.788$ down to $0.584$. At $\sigma^2=10$, the only row where
a guarantee passes $0.7$, one round attains $0.996$, so the schedule is worth $0.004$ there and
the guarantees separate the schedules far more than the runs do.

\begin{table}[t]
\caption{Guarantees before the run at $k=6$ for batch active learning, from the median total
curvature $c$ alone, rounded to two decimals, which makes entries differ by up to $0.004$ from
Table~\ref{tab:apriori}. Earlier is $1-\prod_i(1-q_i\eta_{q_i}\gamma/k)$ with the batch floor
$\eta_q=1-c+c/q$, the only way curvature enters it, so it cannot use $c$ when $q=1$. Direct is
the credit of \citet{bian2017guarantees} carried to batches, and at $q=1$ it and
Theorem~\ref{thm:schedule} are the bound of \citet{conforti1984submodular}. One rd.\ takes all
six at once, eq.\ is three rounds of two, front is a batch of four and then single items, and
the last row drops curvature.}
\label{tab:apri}
\vskip 0.1in
\centering\footnotesize
\setlength{\tabcolsep}{2.6pt}
\begin{tabular}{@{}lcccccccc@{}}
\toprule
 & & & \multicolumn{4}{c}{three rounds} & \multicolumn{2}{c}{greedy}\\
\cmidrule(lr){4-7}\cmidrule(lr){8-9}
$\sigma^2$ & $c$ & 1 rd. & earlier & direct & eq. & front & earlier & Thm~\ref{thm:schedule}\\
\midrule
0.03 & 0.88 & 0.267 & 0.462 & 0.473 & 0.482 & 0.490 & 0.665 & 0.698\\
0.1 & 0.87 & 0.275 & 0.465 & 0.477 & 0.487 & 0.496 & 0.665 & 0.700\\
0.3 & 0.84 & 0.300 & 0.475 & 0.491 & 0.503 & 0.513 & 0.665 & 0.709\\
1 & 0.74 & 0.383 & 0.507 & 0.537 & 0.555 & 0.571 & 0.665 & 0.738\\
3 & 0.57 & 0.525 & 0.558 & 0.622 & 0.649 & 0.669 & 0.665 & 0.791\\
10 & 0.36 & 0.700 & 0.616 & 0.742 & 0.772 & 0.791 & 0.665 & 0.861\\
\midrule
any & 1 & 0.167 & 0.421 & 0.421 & 0.421 & 0.421 & 0.665 & 0.665\\
\bottomrule
\end{tabular}
\end{table}

Appendix~\ref{app:apriori} turns this into a rule that picks the fewest rounds meeting a target,
and every run it chooses attains at least $0.997$ of the optimum. Labels from one rater or plate
often share an error, and their information is then not submodular, but the noise covariance
still bounds both curvatures before any label is bought (Appendix~\ref{app:groups}). At $k=50$
with groups of at most ten labels the guarantee of greedy exceeds the mean random set in 26 of
32 settings for independent labels, in 21 at a shared error of $1\%$ and in 4 at $10\%$.

\subsection{Dependence on label noise}

The guarantee is useful in a narrow regime of high label noise. With a norm bound $R$ and a prior variance
$\sigma_p^2$, Proposition~\ref{prop:smallcurv} reaches $0.7$ in $k/2$ rounds once
$\sigma^2/(R^2\sigma_p^2)$ is about $2k$ for the front-loaded schedule and $2.2k$ to $2.5k$ for
batches of two at $k=10$ to $50$. At that noise the selection is nearly uninformative: the $k$
chosen labels carry at most $\frac k2\log(1+\frac1{2k})\le\frac14$ nat together. With the noise
fitted by evidence maximization on the four datasets, $\sigma^2/(R^2\sigma_p^2k)$ is at most
$0.03$, so no schedule reaches $0.7$ within half the passes of greedy
(Appendix~\ref{app:apriori}). The runs show the same boundary: at $k=50$ with up to 1{,}797
candidates the total curvature is $0.79$ to $0.99$ whenever $\sigma^2\le10$ and the guarantee
stays below $0.70$, while the $9$ of 32 settings that reach $0.7$ with fewer passes than greedy
all have $\sigma^2\ge100$, and there one round of fifty attains $0.998$ to $1.000$ of what greedy
attains, against $0.13$ to $0.64$ for the mean random $k$-set.

\subsection{After the run}

\begin{figure}[t]
\centering
\includegraphics[width=\columnwidth]{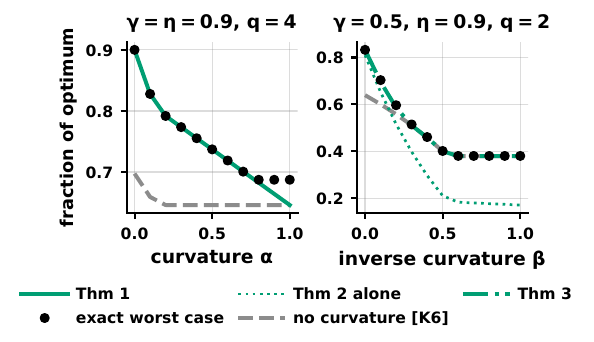}
\caption{Theorems~\ref{thm:batch}, \ref{thm:two} and~\ref{cor:four} (green) against the exact worst
case (dots) for $k=8$. Figure~\ref{fig:tight} has two more classes.}
\label{fig:tightcol}
\end{figure}

Run parameters are sharper, and Table~\ref{tab:body} reports them. Theorem~\ref{thm:batch} with
two items per round is above one round of top-$k$ selection in 24 of the 25 settings of
Table~\ref{tab:real}, by $0.001$ to $0.133$, and above \ref{k:sakaue} by $0.20$ to $0.23$ at the
strongest noise, almost all of it from having curvature at all, since
the direct extension stays within $0.01$ of it in every setting. Against the exact worst case, computed by linear programs,
Theorem~\ref{thm:batch} matches 81 of 88 points to within
$10^{-6}$ (Figure~\ref{fig:tightcol}, Appendix~\ref{app:e3}), while inverse curvature changes little here
(Appendix~\ref{app:families}). On the full datasets gradient matching
reaches $0.944$ against $0.636$ for \ref{k:sakaue} once $\lambda\ge6k$, where the ridge term
makes the objective nearly modular. That number is the direct form, which the polynomial-time
constant proves (Table~\ref{tab:polyscale}), and it is where the chosen subset is worth least
downstream: median test accuracy is $0.944$ at $\lambda=300$ against $0.956$ at $\lambda=0.03$
and $0.951$ for a random weighted subset, and on digits $0.742$ at $\lambda=1{,}000$ against $0.871$ for random.
Extending \citet[Thm.~4]{leskovec2007cost} with $\gamma$ gives an online upper bound on the
optimum (Appendix~\ref{app:scale}), like the instance-specific approximations of
\citet{balkanski2021instance}, and it exceeds the best run bound on 523 of 530 small instances
and is at least as large on all 280 large runs. It is the bound to quote after a run.

\begin{table}[t]
\caption{Median guarantees after the run at $k=6$ and $q=2$ over 15 instances of A-optimal
design (AO), active learning (AL) and gradient matching (GM), at a middle and the strongest noise
or regularization. Direct is Theorem~\ref{thm:batch} with $\alpha$ in place of $a$, 1 rd.\ is
$\gamma\eta_{\varnothing,k}$, rand.\ is the mean over all $k$-sets and att.\ is what batch greedy
reaches.}
\label{tab:body}
\vskip 0.1in
\centering\footnotesize
\setlength{\tabcolsep}{2.4pt}
\begin{tabular}{@{}lccccccc@{}}
\toprule
 & $\alpha_A$ & \ref{k:sakaue} & direct & Thm~\ref{thm:batch} & 1 rd. & rand. & att.\\
\midrule
AO, $\sigma^2{=}1$ & 0.80 & 0.659 & 0.706 & 0.708 & 0.601 & 0.843 & 0.954\\
AO, $\sigma^2{=}30$ & 0.19 & 0.698 & 0.934 & 0.932 & 0.928 & 0.979 & 0.993\\
AL, $\sigma^2{=}0.3$ & 0.67 & 0.640 & 0.711 & 0.717 & 0.659 & 0.723 & 0.993\\
AL, $\sigma^2{=}10$ & 0.28 & 0.687 & 0.884 & 0.888 & 0.882 & 0.622 & 1.000\\
GM, $\lambda{=}0.3$ & 0.79 & 0.474 & 0.480 & 0.479 & 0.414 & 0.476 & 1.000\\
GM, $\lambda{=}10$ & 0.17 & 0.660 & 0.864 & 0.869 & 0.850 & 0.398 & 1.000\\
\bottomrule
\end{tabular}
\end{table}

The guarantee is informative only at low curvature, and Proposition~\ref{prop:oracle} rules out
estimating the tight parameters from value queries. In A-optimal design a random $k$-set attains a
median $0.84$ to $0.98$, above every guarantee.

\section{Related Work}
\label{sec:related}

The submodularity ratio gives greedy
$1-e^{-\gamma}$~\citep{das2011submodular,das2018approximate}, optimal with polynomially many
queries~\citep{harshaw2019submodular}, and restricted strong convexity bounds it in sparse
estimation~\citep{elenberg2018restricted}.
\citet{bogunovic2018robust} introduced the supermodularity ratio and inverse curvature, pairing
the latter with the superadditivity ratio in a robust guarantee, and Theorem~\ref{thm:two} brings
it into the recursion. The upper ratio of \citet{thiery2022two} uses removal gains.
\citet{sakaue2020maximization} and \citet{jagalur2021batch} independently proved
$1-\prod_i(1-q_i\gamma\eta_{q_i}/k)$ for batch greedy, which their papers simplify to
$1-e^{-\gamma\eta}$, and we compare against the product.

Curvature refines greedy guarantees~\citep{conforti1984submodular,bian2017guarantees} and gives optimal algorithms for learning and minimizing submodular functions~\citep{iyer2013curvature}.
\citet{sviridenko2017optimal} reach $1-c/e$ for total curvature $c$ under a matroid constraint,
which no algorithm with polynomially many queries beats, and Theorem~\ref{thm:limit} approaches
that constant as the rounds grow. \citet{welikala2022new} read a bound off the gains past the
budget, a guarantee after the run like ours, and \citet{welikala2024performance} compare
curvature measures by what they cost. Theorem~\ref{thm:batch} at $q=1$ implies the guarantee of
\citet{bai2018greed} for sums of submodular and supermodular functions
(Appendix~\ref{app:known}). Earlier batch curvature bounds assume
submodularity~\citep{wei2014fast,liu2016performance,liu2018performance}, and the last two
maximize joint gain over $q$-sets, which at total curvature $\frac12$, $q=2$ and $k=8$ guarantees
$0.828$ against the $0.683$ of individual ranking with adverse ties
(Corollary~\ref{cor:subexact}).

Parallel algorithms minimize adaptive rounds~\citep{balkanski2018adaptive} and reach
$1-1/e-\epsilon$ in $O(\log n)$ rounds~\citep{fahrbach2019submodular,ene2019submodular,chekuri2019submodular,breuer2020fast},
with curvature helping adaptive sampling~\citep{balkanski2018approximation} and Dash handling
weak submodularity~\citep{qian2019fast}. We fix the objective, unlike adaptive
submodularity~\citep{chen2013near,esfandiari2021adaptivity}.

\section{Conclusion}
\label{sec:conclusion}

One gap recursion gives six known guarantees and two new ones for weakly modular functions, and
the two curvatures alone fix the exact worst case of every schedule before the run. Another round never lowers that worst case, which no earlier bound we know ensures. The guarantee is
informative under high label noise, where one round already attains almost the optimum, and fades
when labels share an error. After the run Theorem~\ref{thm:batch} beats one round of top-$k$
selection in 24 of 25 settings. A closed form for the exact worst case with all four parameters
stays open.

\newpage
\section*{Acknowledgements}

The authors used generative AI language tools to help write the text and the proofs, and take
full responsibility for the content.

\section*{Impact Statement}

This paper presents work whose goal is to advance the field of Machine Learning. There are
many potential societal consequences of our work, none of which we feel must be specifically
highlighted here.

\bibliography{BIB/references}

@article{nemhauser1978analysis,
  author  = {Nemhauser, G. L. and Wolsey, L. A. and Fisher, M. L.},
  title   = {An Analysis of Approximations for Maximizing Submodular Set Functions {I}},
  journal = {Mathematical Programming},
  volume  = {14},
  number  = {1},
  pages   = {265--294},
  year    = {1978},
  doi     = {10.1007/BF01588971}
}

@article{buitrago2015nanomole,
  author  = {Buitrago Santanilla, Alexander and Regalado, Erik L. and Pereira, Tony and Shevlin, Michael and Bateman, Kevin and Campeau, Louis-Charles and Schneeweis, Jonathan and Berritt, Simon and Shi, Zhi-Cai and Nantermet, Philippe and Liu, Yong and Helmy, Roy and Welch, Christopher J. and Vachal, Petr and Davies, Ian W. and Cernak, Tim and Dreher, Spencer D.},
  title   = {Nanomole-Scale High-Throughput Chemistry for the Synthesis of Complex Molecules},
  journal = {Science},
  volume  = {347},
  number  = {6217},
  pages   = {49--53},
  year    = {2015},
  doi     = {10.1126/science.1259203}
}

@article{feige2001dense,
  author  = {Feige, Uriel and Peleg, David and Kortsarz, Guy},
  title   = {The Dense {$k$}-Subgraph Problem},
  journal = {Algorithmica},
  volume  = {29},
  number  = {3},
  pages   = {410--421},
  year    = {2001},
  doi     = {10.1007/s004530010050}
}

@article{conforti1984submodular,
  author  = {Conforti, Michele and Cornu{\'e}jols, G{\'e}rard},
  title   = {Submodular Set Functions, Matroids and the Greedy Algorithm: Tight Worst-Case Bounds and Some Generalizations of the {R}ado-{E}dmonds Theorem},
  journal = {Discrete Applied Mathematics},
  volume  = {7},
  number  = {3},
  pages   = {251--274},
  year    = {1984},
  doi     = {10.1016/0166-218X(84)90003-9}
}

@inproceedings{das2011submodular,
  author    = {Das, Abhimanyu and Kempe, David},
  title     = {Submodular meets Spectral: Greedy Algorithms for Subset Selection, Sparse Approximation and Dictionary Selection},
  booktitle = {Proceedings of the 28th International Conference on Machine Learning (ICML)},
  year      = {2011}
}

@inproceedings{bian2017guarantees,
  author    = {Bian, Andrew An and Buhmann, Joachim M. and Krause, Andreas and Tschiatschek, Sebastian},
  title     = {Guarantees for Greedy Maximization of Non-submodular Functions with Applications},
  booktitle = {Proceedings of the 34th International Conference on Machine Learning (ICML)},
  series    = {Proceedings of Machine Learning Research},
  volume    = {70},
  pages     = {498--507},
  year      = {2017}
}

@inproceedings{bogunovic2018robust,
  author    = {Bogunovic, Ilija and Zhao, Junyao and Cevher, Volkan},
  title     = {Robust Maximization of Non-Submodular Objectives},
  booktitle = {Proceedings of the 21st International Conference on Artificial Intelligence and Statistics (AISTATS)},
  series    = {Proceedings of Machine Learning Research},
  volume    = {84},
  pages     = {890--899},
  year      = {2018}
}

@inproceedings{sakaue2020maximization,
  author    = {Sakaue, Shinsaku},
  title     = {On Maximization of Weakly Modular Functions: Guarantees of Multi-stage Algorithms, Tractability, and Hardness},
  booktitle = {Proceedings of the 23rd International Conference on Artificial Intelligence and Statistics (AISTATS)},
  series    = {Proceedings of Machine Learning Research},
  volume    = {108},
  pages     = {22--33},
  year      = {2020}
}

@article{jagalur2021batch,
  author  = {Jagalur-Mohan, Jayanth and Marzouk, Youssef},
  title   = {Batch Greedy Maximization of Non-submodular Functions: Guarantees and Applications to Experimental Design},
  journal = {Journal of Machine Learning Research},
  volume  = {22},
  number  = {252},
  pages   = {1--62},
  year    = {2021}
}

@inproceedings{liu2016performance,
  author    = {Liu, Yajing and Zhang, Zhenliang and Chong, Edwin K. P. and Pezeshki, Ali},
  title     = {Performance Bounds for the $k$-Batch Greedy Strategy in Optimization Problems with Curvature},
  booktitle = {American Control Conference (ACC)},
  pages     = {7177--7182},
  year      = {2016},
  doi       = {10.1109/ACC.2016.7526805}
}

@inproceedings{wei2014fast,
  author    = {Wei, Kai and Iyer, Rishabh and Bilmes, Jeff},
  title     = {Fast Multi-stage Submodular Maximization},
  booktitle = {Proceedings of the 31st International Conference on Machine Learning (ICML)},
  series    = {Proceedings of Machine Learning Research},
  volume    = {32},
  pages     = {1494--1502},
  year      = {2014}
}

@article{liu2018performance,
  author  = {Liu, Yajing and Zhang, Zhenliang and Chong, Edwin K. P. and Pezeshki, Ali},
  title   = {Performance Bounds with Curvature for Batched Greedy Optimization},
  journal = {Journal of Optimization Theory and Applications},
  volume  = {177},
  number  = {2},
  pages   = {535--562},
  year    = {2018},
  doi     = {10.1007/s10957-017-1177-1}
}

@inproceedings{kuhnle2018fast,
  author    = {Kuhnle, Alan and Smith, J. David and Crawford, Victoria and Thai, My},
  title     = {Fast Maximization of Non-Submodular, Monotonic Functions on the Integer Lattice},
  booktitle = {Proceedings of the 35th International Conference on Machine Learning (ICML)},
  series    = {Proceedings of Machine Learning Research},
  volume    = {80},
  pages     = {2786--2795},
  year      = {2018}
}

@article{shi2023greedy,
  author  = {Shi, Majun and Yang, Zishen and Wang, Wei},
  title   = {Greedy Guarantees for Non-submodular Function Maximization Under Independent System Constraint with Applications},
  journal = {Journal of Optimization Theory and Applications},
  volume  = {196},
  number  = {2},
  pages   = {516--543},
  year    = {2023},
  doi     = {10.1007/s10957-022-02145-5}
}

@inproceedings{sun2020distributed,
  author    = {Sun, Haoyuan and Grimsman, David and Marden, Jason R.},
  title     = {Distributed Submodular Maximization with Parallel Execution},
  booktitle = {American Control Conference (ACC)},
  pages     = {1477--1482},
  year      = {2020},
  doi       = {10.23919/ACC45564.2020.9147476}
}

@inproceedings{soma2015generalization,
  author    = {Soma, Tasuku and Yoshida, Yuichi},
  title     = {A Generalization of Submodular Cover via the Diminishing Return Property on the Integer Lattice},
  booktitle = {Advances in Neural Information Processing Systems 28 (NeurIPS)},
  pages     = {847--855},
  year      = {2015}
}

@inproceedings{qian2019fast,
  author    = {Qian, Sharon and Singer, Yaron},
  title     = {Fast Parallel Algorithms for Statistical Subset Selection Problems},
  booktitle = {Advances in Neural Information Processing Systems 32 (NeurIPS)},
  year      = {2019}
}

@article{pedregosa2011scikit,
  author  = {Pedregosa, Fabian and Varoquaux, Ga{\"e}l and Gramfort, Alexandre and Michel, Vincent and Thirion, Bertrand and Grisel, Olivier and Blondel, Mathieu and Prettenhofer, Peter and Weiss, Ron and Dubourg, Vincent and Vanderplas, Jake and Passos, Alexandre and Cournapeau, David and Brucher, Matthieu and Perrot, Matthieu and Duchesnay, {\'E}douard},
  title   = {Scikit-learn: Machine Learning in {P}ython},
  journal = {Journal of Machine Learning Research},
  volume  = {12},
  pages   = {2825--2830},
  year    = {2011}
}

@article{krause2008near,
  author  = {Krause, Andreas and Singh, Ajit and Guestrin, Carlos},
  title   = {Near-Optimal Sensor Placements in {G}aussian Processes: Theory, Efficient Algorithms and Empirical Studies},
  journal = {Journal of Machine Learning Research},
  volume  = {9},
  pages   = {235--284},
  year    = {2008}
}

@article{elenberg2018restricted,
  author  = {Elenberg, Ethan R. and Khanna, Rajiv and Dimakis, Alexandros G. and Negahban, Sahand},
  title   = {Restricted Strong Convexity Implies Weak Submodularity},
  journal = {The Annals of Statistics},
  volume  = {46},
  number  = {6B},
  pages   = {3539--3568},
  year    = {2018},
  doi     = {10.1214/17-AOS1679}
}

@article{sviridenko2017optimal,
  author  = {Sviridenko, Maxim and Vondr{\'a}k, Jan and Ward, Justin},
  title   = {Optimal Approximation for Submodular and Supermodular Optimization with Bounded Curvature},
  journal = {Mathematics of Operations Research},
  volume  = {42},
  number  = {4},
  pages   = {1197--1218},
  year    = {2017},
  doi     = {10.1287/moor.2016.0842}
}

@inproceedings{balkanski2018adaptive,
  author    = {Balkanski, Eric and Singer, Yaron},
  title     = {The Adaptive Complexity of Maximizing a Submodular Function},
  booktitle = {Proceedings of the 50th Annual ACM SIGACT Symposium on Theory of Computing (STOC)},
  pages     = {1138--1151},
  year      = {2018},
  doi       = {10.1145/3188745.3188752}
}

@inproceedings{harshaw2019submodular,
  author    = {Harshaw, Chris and Feldman, Moran and Ward, Justin and Karbasi, Amin},
  title     = {Submodular Maximization beyond Non-negativity: Guarantees, Fast Algorithms, and Applications},
  booktitle = {Proceedings of the 36th International Conference on Machine Learning (ICML)},
  series    = {Proceedings of Machine Learning Research},
  volume    = {97},
  pages     = {2634--2643},
  year      = {2019}
}

@inproceedings{chamon2017approximate,
  author    = {Chamon, Luiz F. O. and Ribeiro, Alejandro},
  title     = {Approximate Supermodularity Bounds for Experimental Design},
  booktitle = {Advances in Neural Information Processing Systems 30 (NeurIPS)},
  year      = {2017}
}

@inproceedings{breuer2020fast,
  author    = {Breuer, Adam and Balkanski, Eric and Singer, Yaron},
  title     = {The {FAST} Algorithm for Submodular Maximization},
  booktitle = {Proceedings of the 37th International Conference on Machine Learning (ICML)},
  series    = {Proceedings of Machine Learning Research},
  volume    = {119},
  pages     = {1134--1143},
  year      = {2020}
}

@inproceedings{lean4,
  author    = {de Moura, Leonardo and Ullrich, Sebastian},
  title     = {The {Lean} 4 Theorem Prover and Programming Language},
  booktitle = {Automated Deduction -- {CADE} 28},
  series    = {Lecture Notes in Computer Science},
  pages     = {625--635},
  publisher = {Springer},
  year      = {2021},
  doi       = {10.1007/978-3-030-79876-5_37}
}

@inproceedings{mathlib20,
  author    = {{The mathlib Community}},
  title     = {The {Lean} Mathematical Library},
  booktitle = {Proceedings of {ACM SIGPLAN CPP} 2020},
  pages     = {367--381},
  year      = {2020},
  doi       = {10.1145/3372885.3373824}
}

@misc{bailey2026nanoda,
  author       = {Bailey, Chris},
  title        = {nanoda: A Type Checker for the {Lean} 4 Programming Language and Theorem Prover},
  howpublished = {\url{https://github.com/ammkrn/nanoda_lib}},
  note         = {Version 0.4.25, commit 9d6964f},
  year         = {2026}
}

@inproceedings{thiery2022two,
  author    = {Thiery, Theophile and Ward, Justin},
  title     = {Two-Sided Weak Submodularity for Matroid Constrained Optimization and Regression},
  booktitle = {Proceedings of the 35th Conference on Learning Theory (COLT)},
  series    = {Proceedings of Machine Learning Research},
  volume    = {178},
  pages     = {3605--3634},
  year      = {2022}
}

@article{karaca2021performance,
  author  = {Karaca, Orcun and Tihanyi, Daniel and Kamgarpour, Maryam},
  title   = {Performance Guarantees of Forward and Reverse Greedy Algorithms for Minimizing Nonsupermodular Nonsubmodular Functions on a Matroid},
  journal = {Operations Research Letters},
  volume  = {49},
  number  = {6},
  pages   = {855--861},
  year    = {2021},
  doi     = {10.1016/j.orl.2021.09.006}
}

@article{ilev2001approximation,
  author  = {Il'ev, Victor P.},
  title   = {An Approximation Guarantee of the Greedy Descent Algorithm for Minimizing a Supermodular Set Function},
  journal = {Discrete Applied Mathematics},
  volume  = {114},
  number  = {1--3},
  pages   = {131--146},
  year    = {2001},
  doi     = {10.1016/S0166-218X(00)00366-8}
}

@inproceedings{kohara2020sensor,
  author    = {Kohara, Akira and Okano, Kunihisa and Hirata, Kentaro and Nakamura, Yukinori},
  title     = {Sensor Placement Minimizing the State Estimation Mean Square Error: Performance Guarantees of Greedy Solutions},
  booktitle = {Proceedings of the 59th {IEEE} Conference on Decision and Control (CDC)},
  pages     = {1706--1711},
  year      = {2020},
  doi       = {10.1109/CDC42340.2020.9304166}
}

@inproceedings{killamsetty2021gradmatch,
  author    = {Killamsetty, Krishnateja and S, Durga and Ramakrishnan, Ganesh and De, Abir and Iyer, Rishabh},
  title     = {{GRAD-MATCH}: Gradient Matching based Data Subset Selection for Efficient Deep Model Training},
  booktitle = {Proceedings of the 38th International Conference on Machine Learning (ICML)},
  series    = {Proceedings of Machine Learning Research},
  volume    = {139},
  pages     = {5464--5474},
  publisher = {PMLR},
  year      = {2021}
}

@inproceedings{kirsch2019batchbald,
  author    = {Kirsch, Andreas and van Amersfoort, Joost and Gal, Yarin},
  title     = {{BatchBALD}: Efficient and Diverse Batch Acquisition for Deep {Bayesian} Active Learning},
  booktitle = {Advances in Neural Information Processing Systems 32 (NeurIPS)},
  year      = {2019}
}

@article{houlsby2011bayesian,
  author  = {Houlsby, Neil and Husz{\'a}r, Ferenc and Ghahramani, Zoubin and Lengyel, M{\'a}t{\'e}},
  title   = {{Bayesian} Active Learning for Classification and Preference Learning},
  journal = {arXiv preprint arXiv:1112.5745},
  year    = {2011}
}

@inproceedings{williams2001using,
  author    = {Williams, Christopher and Seeger, Matthias},
  title     = {Using the {Nystr{\"o}m} Method to Speed Up Kernel Machines},
  booktitle = {Advances in Neural Information Processing Systems 13 (NIPS)},
  year      = {2000}
}

@inproceedings{amiri2018netgist,
  author    = {Amiri, Sorour E. and Adhikari, Bijaya and Bharadwaj, Aditya and Prakash, B. Aditya},
  title     = {{NetGist}: Learning to Generate Task-Based Network Summaries},
  booktitle = {IEEE International Conference on Data Mining (ICDM)},
  pages     = {857--862},
  year      = {2018},
  doi       = {10.1109/ICDM.2018.00101}
}

@inproceedings{jang2023detecting,
  author    = {Jang, Hankyu and Fu, Andrew and Cui, Jiaming and Kamruzzaman, Methun and Prakash, B. Aditya and Vullikanti, Anil and Adhikari, Bijaya and Pemmaraju, Sriram V.},
  title     = {Detecting Sources of Healthcare Associated Infections},
  booktitle = {Proceedings of the AAAI Conference on Artificial Intelligence},
  volume    = {37},
  pages     = {4347--4355},
  year      = {2023},
  doi       = {10.1609/aaai.v37i4.25554}
}

@inproceedings{balkanski2018approximation,
  author    = {Balkanski, Eric and Singer, Yaron},
  title     = {Approximation Guarantees for Adaptive Sampling},
  booktitle = {Proceedings of the 35th International Conference on Machine Learning},
  series    = {Proceedings of Machine Learning Research},
  volume    = {80},
  pages     = {384--393},
  publisher = {PMLR},
  year      = {2018}
}

@inproceedings{fahrbach2019submodular,
  author    = {Fahrbach, Matthew and Mirrokni, Vahab and Zadimoghaddam, Morteza},
  title     = {Submodular Maximization with Nearly Optimal Approximation, Adaptivity and Query Complexity},
  booktitle = {Proceedings of the Thirtieth Annual ACM-SIAM Symposium on Discrete Algorithms},
  pages     = {255--273},
  publisher = {SIAM},
  year      = {2019},
  doi       = {10.1137/1.9781611975482.17}
}

@inproceedings{ene2019submodular,
  author    = {Ene, Alina and Nguyen, Huy L.},
  title     = {Submodular Maximization with Nearly-optimal Approximation and Adaptivity in Nearly-linear Time},
  booktitle = {Proceedings of the Thirtieth Annual ACM-SIAM Symposium on Discrete Algorithms},
  pages     = {274--282},
  publisher = {SIAM},
  year      = {2019},
  doi       = {10.1137/1.9781611975482.18}
}

@inproceedings{chekuri2019submodular,
  author    = {Chekuri, Chandra and Quanrud, Kent},
  title     = {Submodular Function Maximization in Parallel via the Multilinear Relaxation},
  booktitle = {Proceedings of the Thirtieth Annual ACM-SIAM Symposium on Discrete Algorithms},
  pages     = {303--322},
  publisher = {SIAM},
  year      = {2019},
  doi       = {10.1137/1.9781611975482.20}
}

@inproceedings{chekuri2019parallelizing,
  author    = {Chekuri, Chandra and Quanrud, Kent},
  title     = {Parallelizing Greedy for Submodular Set Function Maximization in Matroids and Beyond},
  booktitle = {Proceedings of the 51st Annual ACM SIGACT Symposium on Theory of Computing},
  pages     = {78--89},
  publisher = {ACM},
  year      = {2019},
  doi       = {10.1145/3313276.3316406}
}

@inproceedings{esfandiari2021adaptivity,
  author    = {Esfandiari, Hossein and Karbasi, Amin and Mirrokni, Vahab},
  title     = {Adaptivity in Adaptive Submodularity},
  booktitle = {Proceedings of Thirty Fourth Conference on Learning Theory},
  series    = {Proceedings of Machine Learning Research},
  volume    = {134},
  pages     = {1823--1846},
  publisher = {PMLR},
  year      = {2021}
}

@inproceedings{chen2013near,
  author    = {Chen, Yuxin and Krause, Andreas},
  title     = {Near-optimal Batch Mode Active Learning and Adaptive Submodular Optimization},
  booktitle = {Proceedings of the 30th International Conference on Machine Learning},
  series    = {Proceedings of Machine Learning Research},
  volume    = {28},
  pages     = {160--168},
  publisher = {PMLR},
  year      = {2013}
}

@inproceedings{khanna2017scalable,
  author    = {Khanna, Rajiv and Elenberg, Ethan and Dimakis, Alex and Negahban, Sahand and Ghosh, Joydeep},
  title     = {Scalable Greedy Feature Selection via Weak Submodularity},
  booktitle = {Proceedings of the 20th International Conference on Artificial Intelligence and Statistics},
  series    = {Proceedings of Machine Learning Research},
  volume    = {54},
  pages     = {1560--1568},
  publisher = {PMLR},
  year      = {2017}
}

@inproceedings{mirzasoleiman2013distributed,
  author    = {Mirzasoleiman, Baharan and Karbasi, Amin and Sarkar, Rik and Krause, Andreas},
  title     = {Distributed Submodular Maximization: Identifying Representative Elements in Massive Data},
  booktitle = {Advances in Neural Information Processing Systems},
  volume    = {26},
  publisher = {Curran Associates, Inc.},
  year      = {2013}
}

@inproceedings{barbosa2015power,
  author    = {Barbosa, Rafael and Ene, Alina and Nguyen, Huy and Ward, Justin},
  title     = {The Power of Randomization: Distributed Submodular Maximization on Massive Datasets},
  booktitle = {Proceedings of the 32nd International Conference on Machine Learning},
  series    = {Proceedings of Machine Learning Research},
  volume    = {37},
  pages     = {1236--1244},
  publisher = {PMLR},
  year      = {2015}
}

@inproceedings{leskovec2007cost,
  author    = {Leskovec, Jure and Krause, Andreas and Guestrin, Carlos and Faloutsos, Christos and VanBriesen, Jeanne and Glance, Natalie},
  title     = {Cost-effective Outbreak Detection in Networks},
  booktitle = {Proceedings of the 13th ACM SIGKDD International Conference on Knowledge Discovery and Data Mining},
  pages     = {420--429},
  publisher = {ACM},
  year      = {2007},
  doi       = {10.1145/1281192.1281239}
}

@article{smith2017deterministic,
  author    = {Smith, J. David and Thai, My T.},
  title     = {Deterministic \& Adaptive Non-Submodular Maximization via the Primal Curvature},
  journal   = {arXiv preprint arXiv:1702.07002},
  year      = {2017},
  doi       = {10.48550/arXiv.1702.07002}
}

@inproceedings{bai2018greed,
  author    = {Bai, Wenruo and Bilmes, Jeff},
  title     = {Greed is Still Good: Maximizing Monotone Submodular+Supermodular ({BP}) Functions},
  booktitle = {Proceedings of the 35th International Conference on Machine Learning},
  series    = {Proceedings of Machine Learning Research},
  volume    = {80},
  pages     = {304--313},
  publisher = {PMLR},
  year      = {2018}
}

@inproceedings{santiago2020weakly,
  author    = {Santiago, Richard and Yoshida, Yuichi},
  title     = {Weakly Submodular Function Maximization Using Local Submodularity Ratio},
  booktitle = {31st International Symposium on Algorithms and Computation (ISAAC 2020)},
  series    = {Leibniz International Proceedings in Informatics (LIPIcs)},
  volume    = {181},
  pages     = {64:1--64:17},
  publisher = {Schloss Dagstuhl--Leibniz-Zentrum f{\"u}r Informatik},
  year      = {2020},
  doi       = {10.4230/LIPIcs.ISAAC.2020.64}
}

@article{chen2026curvature,
  author  = {Chen, Yixin and Kuhnle, Alan},
  title   = {Curvature Beyond Positivity: Greedy Guarantees for Arbitrary Submodular Functions},
  journal = {arXiv preprint arXiv:2605.07902},
  year    = {2026},
  doi     = {10.48550/arXiv.2605.07902}
}

@article{ward2026maximizing,
  author  = {Ward, Justin and Feldman, Moran},
  title   = {On Maximizing a Weakly Submodular Function over a Matroid Constraint via the Greedy Algorithm},
  journal = {arXiv preprint arXiv:2609.05008},
  year    = {2026},
  doi     = {10.48550/arXiv.2609.05008}
}

@article{zhang2026weak,
  author  = {Zhang, Qixin and Fu, Shi and Chen, Shengminjie and Qian, Chao and Tao, Dacheng},
  title   = {When Weak Submodularity Meets Matroids: How Does Standard Greedy Behave?},
  journal = {arXiv preprint arXiv:2610.26967},
  year    = {2026},
  doi     = {10.48550/arXiv.2610.26967}
}

@article{lyu2026greedy,
  author  = {Lyu, Feier},
  title   = {Greedy Algorithms for Cardinality-Constrained Submodular Maximization},
  journal = {Archive of Formal Proofs},
  month   = may,
  year    = {2026},
  note    = {\url{https://isa-afp.org/entries/Submodular_Greedy.html}, Formal proof development},
  issn    = {2150-914x}
}

@article{iwata2001combinatorial,
  author = {Iwata, Satoru and Fleischer, Lisa and Fujishige, Satoru},
  title = {A Combinatorial Strongly Polynomial Algorithm for Minimizing Submodular Functions},
  journal = {Journal of the ACM},
  volume = {48},
  number = {4},
  pages = {761--777},
  year = {2001}
}

@article{gatmiry2018non,
  author = {Gatmiry, Khashayar and Gomez-Rodriguez, Manuel},
  title = {Non-submodular Function Maximization subject to a Matroid Constraint, with Applications},
  journal = {arXiv preprint arXiv:1811.07863},
  year = {2018},
  doi = {10.48550/arXiv.1811.07863}
}

@article{wang2016approximation,
  author = {Wang, Zengfu and Moran, Bill and Wang, Xuezhi and Pan, Quan},
  title = {Approximation for maximizing monotone non-decreasing set functions with a greedy method},
  journal = {Journal of Combinatorial Optimization},
  volume = {31},
  number = {1},
  pages = {29--43},
  year = {2016},
  doi = {10.1007/s10878-014-9707-3}
}

@inproceedings{iyer2013curvature,
  author    = {Iyer, Rishabh K. and Jegelka, Stefanie and Bilmes, Jeff A.},
  title     = {Curvature and Optimal Algorithms for Learning and Minimizing Submodular Functions},
  booktitle = {Advances in Neural Information Processing Systems 26 (NeurIPS)},
  year      = {2013}
}

@article{das2018approximate,
  author  = {Das, Abhimanyu and Kempe, David},
  title   = {Approximate Submodularity and its Applications: Subset Selection, Sparse Approximation and Dictionary Selection},
  journal = {Journal of Machine Learning Research},
  volume  = {19},
  number  = {3},
  pages   = {1--34},
  year    = {2018}
}

@article{hashemi2021randomized,
  author  = {Hashemi, Abolfazl and Ghasemi, Mahsa and Vikalo, Haris and Topcu, Ufuk},
  title   = {Randomized Greedy Sensor Selection: Leveraging Weak Submodularity},
  journal = {IEEE Transactions on Automatic Control},
  volume  = {66},
  number  = {1},
  pages   = {199--212},
  year    = {2021},
  doi     = {10.1109/TAC.2020.2980924}
}

@inproceedings{balkanski2021instance,
  author    = {Balkanski, Eric and Qian, Sharon and Singer, Yaron},
  title     = {Instance Specific Approximations for Submodular Maximization},
  booktitle = {Proceedings of the 38th International Conference on Machine Learning},
  series    = {Proceedings of Machine Learning Research},
  volume    = {139},
  pages     = {609--618},
  publisher = {PMLR},
  year      = {2021}
}

@inproceedings{li2020polynomial,
  author    = {Li, Wenzheng and Liu, Paul and Vondr{\'a}k, Jan},
  title     = {A Polynomial Lower Bound on Adaptive Complexity of Submodular Maximization},
  booktitle = {Proceedings of the 52nd Annual ACM SIGACT Symposium on Theory of Computing (STOC)},
  pages     = {140--152},
  year      = {2020},
  doi       = {10.1145/3357713.3384311}
}

@article{welikala2022new,
  author  = {Welikala, Shirantha and Cassandras, Christos G. and Lin, Hai and Antsaklis, Panos J.},
  title   = {A New Performance Bound for Submodular Maximization Problems and Its Application to Multi-agent Optimal Coverage Problems},
  journal = {Automatica},
  volume  = {144},
  pages   = {110493},
  year    = {2022},
  doi     = {10.1016/j.automatica.2022.110493}
}

@inproceedings{welikala2024performance,
  author    = {Welikala, Shirantha and Cassandras, Christos G.},
  title     = {Performance-Guaranteed Solutions for Multi-agent Optimal Coverage Problems Using Submodularity, Curvature, and Greedy Algorithms},
  booktitle = {Proceedings of the 63rd IEEE Conference on Decision and Control (CDC)},
  pages     = {5379--5386},
  year      = {2024},
  doi       = {10.1109/CDC56724.2024.10886187}
}
\bibliographystyle{icml2026}

\newpage
\appendix
\onecolumn
\raggedbottom
\renewcommand{\topfraction}{0.9}
\renewcommand{\bottomfraction}{0.8}
\renewcommand{\textfraction}{0.07}
\renewcommand{\floatpagefraction}{0.85}
\setcounter{topnumber}{3}
\setcounter{bottomnumber}{2}
\setcounter{totalnumber}{5}

\section*{Algorithm, Run Inequalities and Parameter Variants}

\begin{algorithm}[!htb]
\caption{Batch greedy~\citep{sakaue2020maximization,jagalur2021batch}}
\label{alg:batch}
\begin{algorithmic}
\STATE {\bfseries Input:} $F$, budget $k\le|V|$, batch size $q$ that divides $k$
\STATE $A_0\leftarrow\varnothing$ and $l\leftarrow k/q$
\FOR{$i=1$ {\bfseries to} $l$}
\STATE compute $\rho_v(A_{i-1})$ for every $v\in V\setminus A_{i-1}$
\STATE $Q_i\leftarrow$ the $q$ items with the largest of these gains
\STATE $A_i\leftarrow A_{i-1}\cup Q_i$
\ENDFOR
\STATE {\bfseries Output:} $A_l$
\end{algorithmic}
\end{algorithm}

\begin{definition}[Run inequalities]
\label{def:run}
A run of batch greedy satisfies the run inequalities with constants $\gamma$, $\eta$,
$\alpha$ and $\beta$ when the following hold in every round $i$.
(a) Definition~\ref{def:gamma} holds at $S=A_{i-1}$ for every $T\subseteq V\setminus A_{i-1}$
with $|T|\le k$. (b) Definition~\ref{def:eta} holds at $S=A_{i-1}$ and $T=Q_i$.
(c) Definition~\ref{def:alpha} holds at $S=A_{i-1}$ for every $t\in Q_i$ and every
$U\supseteq A_{i-1}$ with $t\notin U$ and $|U\setminus A_{i-1}|\le k+q-1$.
(d) Definition~\ref{def:beta} holds with the base $\varnothing$ for the same $t$ at
$S=A_{i-1}$, that is $(1-\beta)\rho_t(A_{i-1})\le\rho_t(\varnothing)$.
(e) Definition~\ref{def:eta} holds at $S=\varnothing$ for every $T\supseteq A_{i-1}$ with
$|T\setminus A_{i-1}|\le k$.
\end{definition}

Let $\gamma_A,\eta_A,\alpha_A,\beta_A$ be the best constants for (a) to (d).

Following \citet[Def.~6]{jagalur2021batch}, we write $\eta_{U,m}$ for the best constant in
Definition~\ref{def:eta} over pairs with $S\subseteq U$ and $|T|\le m$. The best $\eta$ is thus
$\eta_{V,|V|}$, and $\eta_{\varnothing,|V|}$ is the superadditivity ratio. Both $\eta_{V,q}$ and
$\eta_{\varnothing,|V|}$ restrict the pairs and are thus at least $\eta$.
Table~\ref{tab:ratios} lists every variant of the four parameters used in the paper. The common
ratio $\hat\eta_A$ tests unions with unchosen items, even for $q=1$. With run parameters
Theorem~\ref{cor:four} uses $\max(\alpha_A,1-\hat\eta_A)$ for the curvature, which keeps $a\ge0$.

\begin{table}[!htb]
\caption{The parameter variants. Each is the best constant in the named definition over the
stated pairs. Restricting the pairs can only improve a parameter.}
\label{tab:ratios}
\vskip 0.1in
\centering
\small
\begin{tabular}{lll}
\toprule
parameter & pairs or sets & used in\\
\midrule
$\gamma$ & Definition~\ref{def:gamma}, all pairs & Theorems~\ref{thm:batch} to~\ref{cor:four}\\
$\gamma_k$ & Definition~\ref{def:gamma} with $|T|\le k$ & synthetic grids (Appendix~\ref{app:e3})\\
$\gamma_A$ & Definition~\ref{def:run}(a) & run guarantees (Section~\ref{sec:run})\\
$\underline\gamma_A$ & lower bound on $\gamma_A$ in polynomial time & large instances (Appendix~\ref{app:scale})\\
$\eta$ & Definition~\ref{def:eta}, all pairs & Theorems~\ref{thm:batch} to~\ref{cor:four}\\
$\eta_{U,m}$ & Definition~\ref{def:eta} with $S\subseteq U$ and $|T|\le m$ & notation of \citet{jagalur2021batch}\\
$\eta_{V,q}$ & Definition~\ref{def:eta} with $|T|\le q$ & Theorem~\ref{thm:batch}, synthetic grids\\
$\eta_{\varnothing,m}$ & Definition~\ref{def:eta} at $S=\varnothing$ with $|T|\le m$ & one round of top-$k$ selection (Appendix~\ref{app:separate})\\
$\eta_A$ & Definition~\ref{def:run}(b) & Theorem~\ref{thm:batch} with run parameters\\
$\hat\eta_A$ & Definition~\ref{def:run}(b) and (e) together & Theorems~\ref{thm:two} and~\ref{cor:four} with run parameters\\
$\eta_{\rm b},\eta_{\rm e}$ & Definition~\ref{def:run}(b), and (e) separately & separate ratios (Appendix~\ref{app:separate})\\
$\alpha$ & Definition~\ref{def:alpha}, all pairs & Theorems~\ref{thm:batch} and~\ref{cor:four}\\
$\alpha_A$ & Definition~\ref{def:run}(c) & run guarantees (Section~\ref{sec:run})\\
$\bar\alpha_A$ & upper bound on $\alpha_A$ in polynomial time & large instances (Appendix~\ref{app:scale})\\
$\beta$ & Definition~\ref{def:beta}, all pairs & Theorems~\ref{thm:two} and~\ref{cor:four}\\
$\beta_A$ & Definition~\ref{def:run}(d) & run guarantees (Section~\ref{sec:run})\\
\bottomrule
\end{tabular}
\end{table}

\section{Proofs of the Known Guarantees}
\label{app:known}

This appendix proves the six known guarantees of Table~\ref{tab:all} in the framework of
Section~\ref{sec:framework}, together with Lemmas~\ref{lem:rec} to~\ref{lem:batch} and the
example at the end of Section~\ref{sec:setting}. Three elementary facts are used.

\textbf{(F1)} $(1-y)^r\ge1-ry$ for $y\in[0,1]$ and every integer $r\ge0$.
\textbf{(F2)} $b^n-a^n=(b-a)\sum_{j=0}^{n-1}b^ja^{n-1-j}$ for all reals $a,b$ and every integer
$n\ge1$. \textbf{(F3)} $(1-x/n)^n\le e^{-x}$ for every integer $n\ge1$ and $0\le x\le n$.

\begin{proof}[Proof of Lemma~\ref{lem:rec}]
Let $\psi_r=\frac1c[1-(1-c\theta)^r]$, or $r\theta$ when $c=0$. Then $\psi_{r+1}=\theta+(1-c\theta)\psi_r$,
$0\le\psi_r\le r\theta\le1$ and $c\psi_r\le1$. We show
$\sum_{r\ge i}R_r\ge\psi_{l-i+1}D_i$ by backward induction, and $i=l$ is $R_l\ge\theta D_l$. With
$\psi=\psi_{l-i}$ the claim for $i+1$ and $R_i\ge\eta P_i$ give
\[
 \textstyle\sum_{r\ge i}R_r\ge\psi D_i+(1-\psi)R_i+\psi\lambda P_i\ge\psi D_i+(1-c\psi)\eta P_i ,
\]
and $\eta P_i\ge\theta D_i$ gives the claim for $i$.
\end{proof}

\begin{proof}[Proof of Lemma~\ref{lem:avg}]
Sort the round-start gains of the items of $V\setminus A_{i-1}$ as $g_1\ge g_2\ge\cdots$, and
let $m=|O\setminus A_{i-1}|\le k$. Then $P_i=g_1+\cdots+g_q$, because $Q_i$ holds the $q$
largest gains. The $m$ gains of the missing items of $O$ sum to at most $g_1+\cdots+g_m$,
and $g_q\le P_i/q$. If $m\ge q$, then
\[
 g_1+\cdots+g_m\le P_i+(m-q)g_q\le\frac mqP_i,
\]
so $\frac1k\sum_{o\in O\setminus A_{i-1}}\rho_o(A_{i-1})\le\frac1m\sum_{o\in O\setminus A_{i-1}}\rho_o(A_{i-1})\le\frac{P_i}q$.
If $m<q$, then $g_1+\cdots+g_m\le P_i$ and $\frac{P_i}k\le\frac{P_i}q$.
\end{proof}

\begin{proof}[Proof of Lemma~\ref{lem:batch}]
Definition~\ref{def:eta} with $S=A_{i-1}$ and $T=Q_i$ gives $R_i\ge\eta P_i$. Lemma~\ref{lem:avg} gives
$\eta P_i\ge\frac{q\eta}{k}\sum_{o\in O\setminus A_{i-1}}\rho_o(A_{i-1})$.
Definition~\ref{def:gamma} with $T=O\setminus A_{i-1}$ bounds this sum from below by
$\gamma\rho_{O\setminus A_{i-1}}(A_{i-1})$.
\end{proof}

In the proof of Theorem~1 of \citet{sakaue2020maximization}, Lemma~\ref{lem:avg} is Eq.~(A.4)
and Lemma~\ref{lem:batch} is the first three steps of the chain that uses it.
\citet{jagalur2021batch} prove the same chain in Eqs.~(35b) to~(35e) of their proof of
Theorem~7.

\begin{known}[\citealp{nemhauser1978analysis}]
\label{k:nwf}
If $F$ is monotone and submodular, then greedy satisfies
$F(A_k)\ge\bigl[1-(1-\frac1k)^k\bigr]F(O)\ge(1-e^{-1})F(O)$.
\end{known}

\begin{proof}
\begin{align*}
 &F(O)\le F(A_{i-1}\cup O)=F(A_{i-1})+\rho_{O\setminus A_{i-1}}(A_{i-1})
 \rs{monotonicity}\\
 &\rho_{O\setminus A_{i-1}}(A_{i-1})\le\textstyle\sum_{o\in O\setminus A_{i-1}}\rho_o(A_{i-1})
 \rs{submodularity}\\
 &\rho_o(A_{i-1})\le R_i\text{ for }o\in O\setminus A_{i-1},\quad|O\setminus A_{i-1}|\le k
 \rs{greedy choice, $|O|=k$}\\
 &D_i=F(O)-F(A_{i-1})\le kR_i
 \rs{three previous lines}\\
 &D_{i+1}=D_i-R_i,\quad D_1=F(O)
 \rs{$R_i=F(A_i)-F(A_{i-1})$, $F(A_0)=0$}\\
 &F(A_k)=\textstyle\sum_iR_i\ge\bigl[1-(1-\tfrac1k)^k\bigr]F(O)\ge(1-e^{-1})F(O)
 \rs{Lemma~\ref{lem:rec}, $P_i=R_i$, $\eta=1$, $\lambda=0$, $\theta=\frac1k$, F3}
\end{align*}
\end{proof}

\begin{known}[\citealp{conforti1984submodular}]
\label{k:cc}
Let $F$ be monotone and submodular with total curvature
$\alpha=1-\min_j\rho_j(V\setminus\{j\})/\rho_j(\varnothing)$, the minimum over the $j$ with
$\rho_j(\varnothing)>0$ and $\alpha=0$ when there is no such $j$. Then greedy satisfies
$F(A_k)\ge\frac1\alpha\bigl[1-(1-\frac\alpha k)^k\bigr]F(O)\ge\frac1\alpha(1-e^{-\alpha})F(O)$.
For $\alpha=0$ both bounds mean their limit $F(O)$.
\end{known}

\begin{proof}
First, $\alpha$ satisfies Definition~\ref{def:alpha}. Let $S\subseteq U$ and $j\notin U$.
\begin{align*}
 &\rho_j(U)\ge\rho_j(V\setminus\{j\})
 \rs{submodularity, $U\subseteq V\setminus\{j\}$}\\
 &\rho_j(V\setminus\{j\})\ge(1-\alpha)\rho_j(\varnothing)
 \rs{definition of $\alpha$, monotonicity when $\rho_j(\varnothing)=0$}\\
 &\rho_j(\varnothing)\ge\rho_j(S)
 \rs{submodularity}\\
 &\rho_j(U)\ge(1-\alpha)\rho_j(S)
 \rs{three previous lines, $1-\alpha\ge0$}
\end{align*}
Now take a run in which $A_{i-1}\cap O=\varnothing$ for every $i$, and let
$\tilde D_i=F(O)-\alpha F(A_{i-1})$. For $q=1$ the batch $Q_j$ is one item, so $P_j=R_j$ and
$\sum_{j<i}P_j=F(A_{i-1})$.
\begin{align*}
 &F(O)+(1-\alpha)F(A_{i-1})\le F(A_{i-1}\cup O)
 \rs{Lemma~\ref{lem:curv}, $P_j=R_j$}\\
 &F(A_{i-1}\cup O)\le F(A_{i-1})+\textstyle\sum_{o\in O}\rho_o(A_{i-1})\le F(A_{i-1})+kR_i
 \rs{submodularity, greedy choice}\\
 &\tilde D_i\le kR_i
 \rs{two previous lines}\\
 &\tilde D_{i+1}=\tilde D_i-R_i+(1-\alpha)R_i,\quad\tilde D_1=F(O)
 \rs{$R_i=F(A_i)-F(A_{i-1})$, $F(A_0)=0$}\\
 &F(A_k)\ge\tfrac1\alpha\bigl[1-(1-\tfrac\alpha k)^k\bigr]F(O)\ge\tfrac1\alpha(1-e^{-\alpha})F(O)
 \rs{Lemma~\ref{lem:rec}, $P_i=R_i$, $\eta=1$, $\lambda=1-\alpha$, $\theta=\frac1k$, F3}
\end{align*}
Lemma~\ref{lem:overlap1} gives the first bound for every run with $q=1$, $\gamma=1$ and
$\eta=1$. Here (b) of Definition~\ref{def:run} holds with $\eta=1$ because the batches have one
item.
\end{proof}

\begin{known}[\citealp{das2011submodular}]
\label{k:dk}
Greedy satisfies $F(A_k)\ge\bigl[1-(1-\frac\gamma k)^k\bigr]F(O)\ge(1-e^{-\gamma})F(O)$.
\end{known}

\begin{proof}
\begin{align*}
 &F(O)\le F(A_{i-1}\cup O)=F(A_{i-1})+\rho_{O\setminus A_{i-1}}(A_{i-1})
 \rs{monotonicity}\\
 &\gamma\,\rho_{O\setminus A_{i-1}}(A_{i-1})\le\textstyle\sum_{o\in O\setminus A_{i-1}}\rho_o(A_{i-1})\le kR_i
 \rs{Definition~\ref{def:gamma} with $T=O\setminus A_{i-1}$, greedy choice}\\
 &D_i\le\tfrac k\gamma R_i,\quad D_{i+1}=D_i-R_i,\quad D_1=F(O)
 \rs{two previous lines}\\
 &F(A_k)=\textstyle\sum_iR_i\ge\bigl[1-(1-\tfrac\gamma k)^k\bigr]F(O)\ge(1-e^{-\gamma})F(O)
 \rs{Lemma~\ref{lem:rec}, $P_i=R_i$, $\eta=1$, $\lambda=0$, $\theta=\frac\gamma k$, F3}
\end{align*}
\end{proof}

\begin{known}[\citealp{bian2017guarantees}]
\label{k:bian}
Greedy satisfies
$F(A_k)\ge\frac1\alpha\bigl[1-(1-\frac{\alpha\gamma}k)^k\bigr]F(O)\ge\frac1\alpha(1-e^{-\alpha\gamma})F(O)$.
For $\alpha=0$ both bounds mean their limit $\gamma F(O)$.
\end{known}

\begin{proof}
Take a run in which $A_{i-1}\cap O=\varnothing$ for every $i$, and let
$\tilde D_i=F(O)-\alpha F(A_{i-1})$. As in the proof of \ref{k:cc}, $P_j=R_j$.
\begin{align*}
 &F(O)+(1-\alpha)F(A_{i-1})\le F(A_{i-1}\cup O)
 \rs{Lemma~\ref{lem:curv}, $P_j=R_j$}\\
 &F(A_{i-1}\cup O)\le F(A_{i-1})+\tfrac1\gamma\textstyle\sum_{o\in O}\rho_o(A_{i-1})\le F(A_{i-1})+\tfrac k\gamma R_i
 \rs{Definition~\ref{def:gamma} with $T=O$, greedy choice}\\
 &\tilde D_i\le\tfrac k\gamma R_i,\quad\tilde D_{i+1}=\tilde D_i-R_i+(1-\alpha)R_i,\quad\tilde D_1=F(O)
 \rs{two previous lines}\\
 &F(A_k)\ge\tfrac1\alpha\bigl[1-(1-\tfrac{\alpha\gamma}k)^k\bigr]F(O)\ge\tfrac1\alpha(1-e^{-\alpha\gamma})F(O)
 \rs{Lemma~\ref{lem:rec}, $P_i=R_i$, $\eta=1$, $\lambda=1-\alpha$, $\theta=\frac\gamma k$, F3}
\end{align*}
For $\alpha=0$ the gap is $F(O)$ in every step, so $R_i\ge\frac\gamma kF(O)$ and
$F(A_k)\ge\gamma F(O)$. Lemma~\ref{lem:overlap1} with $q=1$ and $\eta=1$ gives the first
bound for every run.
\end{proof}

The ratio $\eta$ cannot replace the ceiling $1/\gamma$ in the second line of this proof, because
that line bounds $F(A_{i-1}\cup O)$ from above and the supermodularity ratio only bounds gains
from below.

\begin{known}[\citealp{bogunovic2018robust} with \citealp{das2011submodular}]
\label{k:bog}
If Definition~\ref{def:beta} holds with $\beta<1$, then greedy satisfies
$F(A_k)\ge\bigl(1-e^{-(1-\beta)}\bigr)F(O)$.
\end{known}

\begin{proof}
Summing the inequality of $\beta$ along the chain \eqref{eq:tele} gives
$(1-\beta)\rho_T(S)\le\sum_{j\in T}\rho_j(S)$, so Definition~\ref{def:gamma} holds with
$\gamma=1-\beta$~\citep[Prop.~1]{bogunovic2018robust}. Then \ref{k:dk} gives
$D_i\le\frac{k}{1-\beta}R_i$ and the bound.
\end{proof}

For batch greedy the inverse curvature alone gives no constant that holds for every batch size.
A batch of a monotone $F$ gains at least as much as its best item, so every batch satisfies the
inequality of Definition~\ref{def:eta} with $\eta=1/q$. The proof of \ref{k:sakaue} below uses
Definition~\ref{def:eta} only at the batches, so with $\gamma=1-\beta$ it gives
$1-e^{-(1-\beta)/q}$. This factor vanishes as $q$ grows, and so can the ratio of batch greedy to
the optimum. Let $F$ count the weight of the elements covered by the chosen items, where $k$
items cover the same element of weight $1$ and $k$ other items cover distinct elements of weight
$1-\delta$. This $F$ is submodular and thus has $\beta=0$, but one round with $q=k$ chooses the
$k$ copies of the first element and gets $1$. The optimum takes one copy and $k-1$ other items
and gets $1+(k-1)(1-\delta)$, so this ratio tends to $0$ as $k$ grows. The $k$ copies at
$S=\varnothing$ give $\eta\le1/k$, and \ref{k:sakaue} accounts for this loss.

\begin{known}[\citealp{sakaue2020maximization} and \citealp{jagalur2021batch}]
\label{k:sakaue}
Batch greedy satisfies
$F(A_l)\ge\bigl[1-(1-\frac{q\gamma\eta}k)^l\bigr]F(O)\ge(1-e^{-\gamma\eta})F(O)$. For
submodular $F$ this is $1-e^{-\eta}$, and for $q=1$ it is \ref{k:dk}.
\end{known}

\begin{proof}
\begin{align*}
 &D_i=F(O)-F(A_{i-1})\le\rho_{O\setminus A_{i-1}}(A_{i-1})\le\tfrac{k}{q\gamma\eta}\,\eta P_i
 \rs{monotonicity, Lemma~\ref{lem:batch}}\\
 &D_{i+1}=D_i-R_i,\quad D_1=F(O),\quad R_i\ge\eta P_i
 \rs{$R_i=F(A_i)-F(A_{i-1})$, Lemma~\ref{lem:batch}}\\
 &F(A_l)\ge\bigl[1-(1-\tfrac{q\gamma\eta}k)^l\bigr]F(O)\ge(1-e^{-\gamma\eta})F(O)
 \rs{Lemma~\ref{lem:rec}, $\lambda=0$, $\theta=\frac{q\gamma\eta}k$, $\frac qk=\frac1l$, F3}
\end{align*}
A submodular $F$ has $\gamma=1$, and for $q=1$ the batches have one item and satisfy
Definition~\ref{def:eta} with $\eta=1$.
\end{proof}

The proof uses Definition~\ref{def:eta} only at the batches. \citet{jagalur2021batch} state
the bound with $\eta_{V,q}$ and \citet[Thm.~1]{sakaue2020maximization} with ratios over
subsets of the sets of the run, and both ratios are at least $\eta$.

\textbf{Sums of submodular and supermodular functions.} Let $F=f+g$ with $f$ monotone
submodular, $g$ monotone supermodular and $f(\varnothing)=g(\varnothing)=0$, write $\rho^f$ and
$\rho^g$ for their gains, and let $\kappa_f=1-\min_v\rho^f_v(V\setminus\{v\})/f(\{v\})$ and
$\kappa^g=1-\min_v g(\{v\})/\rho^g_v(V\setminus\{v\})$ be the curvatures of
\citet{bai2018greed}. Let $S\subseteq U$ and $j\notin U$. Submodularity gives
$\rho^f_j(U)\ge\rho^f_j(V\setminus\{j\})\ge(1-\kappa_f)f(\{j\})\ge(1-\kappa_f)\rho^f_j(S)$, and
supermodularity gives $\rho^g_j(U)\ge\rho^g_j(S)$. The sum shows $\alpha\le\kappa_f$. For
disjoint $S$ and $T$, submodularity gives $\sum_{j\in T}\rho^f_j(S)\ge\rho^f_T(S)$. Supermodularity
gives $\sum_{j\in T}\rho^g_j(S)\ge\sum_{j\in T}g(\{j\})\ge(1-\kappa^g)\sum_{j\in T}\rho^g_j(V\setminus\{j\})\ge(1-\kappa^g)\rho^g_T(S)$,
where the last step bounds each term of \eqref{eq:tele} by the gain at $V$ without the item.
Hence $\gamma\ge1-\kappa^g$. The finite bound of Theorem~\ref{thm:batch} decreases in $\alpha$ and
increases in $\gamma$. For $q=1$ it is therefore at least
$\frac1{\kappa_f}\bigl[1-\bigl(1-\kappa_f(1-\kappa^g)/k\bigr)^k\bigr]$, which is the guarantee of
\citet[Lemma~3.5 and Thm.~3.6]{bai2018greed}. For $q>1$ Theorem~\ref{thm:batch} extends it to
batch greedy, with $\eta\ge1-\kappa_f+\kappa_f/q$ on batches by Appendix~\ref{app:e3}. This
derivation is not part of the Lean formalization.

\textbf{The example of Section~\ref{sec:setting}.} Let $V=\{a,b,c\}$, $k=2$, $0<\epsilon<1$ and
$F(S)=[\{a,b\}\subseteq S]+\epsilon\,[c\in S]$, where $[P]=1$ when $P$ holds and $[P]=0$
otherwise. The gain of $c$ is $\rho_c(S)=\epsilon$ for every $S$ without $c$, while
$\rho_a(S)=[b\in S]$ for every $S$ without $a$ and the same holds for $b$. Hence $O=\{a,b\}$ and
$F(O)=1$. Greedy chooses $c$ with $R_1=\epsilon$ and then $a$ or $b$ with $R_2=0$, so
$F(A_2)=\epsilon$. Since no gain ever falls, $\alpha=0$. Every gain of a set is at least the sum
of the gains of its items, and therefore $\eta=1$. However, no $\gamma>0$ satisfies
Definition~\ref{def:gamma} because $\gamma\,\rho_{\{a,b\}}(\varnothing)=\gamma$ must be at most
$\rho_a(\varnothing)+\rho_b(\varnothing)=0$. Similarly, no $\beta<1$ satisfies
Definition~\ref{def:beta} because $\rho_a(\varnothing)=0\ge(1-\beta)\rho_a(\{b\})=1-\beta$
forces $\beta\ge1$. The pair bonus is the one-edge case of counting induced edges,
the objective of densest $k$-subgraph~\citep{feige2001dense}.

\paragraph{Related curvature bounds.}
Total curvature also yields optimal approximation algorithms for submodular
objectives~\citep{sviridenko2017optimal}. Other extensions cover signed
values~\citep{chen2026curvature} and greedy descent via steepness~\citep{ilev2001approximation}.
Local submodularity ratios~\citep{santiago2020weakly} and primal
curvature~\citep{smith2017deterministic} also use instance information.
Under matroid constraints, \citet{wang2016approximation} use elemental curvature,
while \citet{gatmiry2018non} give separate bounds in terms of generalized curvature
and the submodularity ratio. Recent work studies how the guarantee depends on
matroid rank~\citep{ward2026maximizing,zhang2026weak}. Related analyses cover
matroid minimization~\citep{karaca2021performance} and independence
systems~\citep{shi2023greedy}. Our overlap count uses the cardinality constraint
directly, since every missing optimal item remains eligible until the budget is filled.

\section{Inverse Curvature and Runs that Choose Items of the Optimal Set}
\label{app:overlap}

\subsection{Proof of Theorem~\ref{thm:two} and remarks on Theorem~\ref{cor:four}}
\label{app:inverse}

Every function has $\gamma\ge1-\beta$, just as $\eta\ge1-\alpha$. The next lemma takes the place of
Lemma~\ref{lem:curv}.

\begin{lemma}[{Superadditivity step, cf.\ \citealp[Eqs.~(11) and~(14)]{bogunovic2018robust}}]
\label{lem:superadd}
If $A_{i-1}\cap O=\varnothing$, then
$F(A_{i-1}\cup O)\ge\eta(1-\beta)\sum_{j<i}P_j+\gamma\eta F(O)$.
\end{lemma}

\begin{proof}
Definition~\ref{def:eta} with $S=\varnothing$ and $T=A_{i-1}\cup O$ gives
$F(A_{i-1}\cup O)\ge\eta\sum_{t\in A_{i-1}\cup O}F(\{t\})$. Definition~\ref{def:beta} with
$S=\varnothing$ and $U=A_{j-1}$ gives $F(\{t\})\ge(1-\beta)\rho_t(A_{j-1})$ for $t\in Q_j$, so
the sum over $A_{i-1}$ is at least $(1-\beta)\sum_{j<i}P_j$. Over $O$ it is at least
$\gamma F(O)$ by Definition~\ref{def:gamma} at $S=\varnothing$.
\end{proof}

\begin{proof}[Proof of Theorem~\ref{thm:two}]
Let $D_i=\gamma\eta F(O)-F(A_{i-1})+\eta(1-\beta)\sum_{j<i}P_j$. As in the proof of
Theorem~\ref{thm:batch}, Lemmas~\ref{lem:superadd} and~\ref{lem:batch} give
$R_i\ge\eta P_i\ge\frac{q\gamma\eta}kD_i$, and Lemma~\ref{lem:rec} with $\lambda=\eta(1-\beta)$,
so that $c=\beta$, gives the bound. Lemma~\ref{lem:overlap} covers every run.
\end{proof}

The inverse-curvature estimate starts lower, at $\gamma\eta F(O)$, but its gap
falls more slowly when $\beta<a$. Since $1-(1-x)^l\le lx$, Theorem~\ref{thm:two}
gives at most $(\gamma\eta)^2$. To beat Theorem~\ref{thm:batch} it therefore needs
$(\gamma\eta)^2>1-e^{-\gamma\eta}$, hence $\gamma\eta>0.71455$, but it can approach one even at
$\alpha=1$ (Example~\ref{ex:greedy}).

In Theorem~\ref{cor:four}, inverse curvature accounts for possible growth from an item's initial
gain to its gain at selection. These gains coincide in the first batch. Crediting that batch in full raises the second term
above $x-\beta y_i$ by $\beta(x-y_i)/(l-1)$. The factor $l/(l-1)$ covers first batches that contain items of $O$
and can be dropped if the first $l-1$ batches miss $O$
(Appendix~\ref{app:separate}). Lemma~\ref{lem:rec} does not apply, because the two estimates
use different gaps. The proof in Appendix~\ref{app:joint} shows by induction that the surplus
$F(A_i)-y_iF(O)$ with correction terms stays nonnegative.
For $q=1$ the recursion applies $\eta$ to the curvature
estimate as well, so there we report the larger of $y_l$ and $B_k$. Figure~\ref{fig:tesseract} and Figure~\ref{fig:cube}
(Appendix~\ref{app:joint}) compare the exponential guarantees and illustrate the parameter symmetry.

\begin{example}[A separation for ordinary greedy]
\label{ex:greedy}\lean{Blocks.sharp,Blocks.limits,Blocks.comparisons}\leanfile{Blocks}\leanok
Let $q=1$ and $1\le d<k$. The items are $k$ disjoint blocks of $d$ points each, one
set $E$ containing one point from each block, and at least $k$ sets covering one private point each.
Let $F$ count covered points. Then $\alpha=\gamma=1$, $\beta=0$ and $\eta=d/(d+1)$.
For $d=k-1$ each of Theorems~\ref{thm:two} and~\ref{cor:four} gains $1/e$ over $B_k$ in the limit as $k\to\infty$.
\end{example}

For $k=8$ and $d=7$ the joint update is $y_{i+1}=y_i+(\eta/8)\max\{1-y_i,\eta\}$ from $y_0=0$.
Against $B_8=0.6564$, Theorems~\ref{thm:two} and~\ref{cor:four} give $0.7656$ and $0.7810$, and
greedy attains $50/56$. One round of top-$k$ selection guarantees $50/57=0.877$ there
(Appendix~\ref{app:separate}), above all three, which is the fair comparison whenever a single
round is an option.

With all four inequalities imposed on the whole function, one run can attain
Theorem~\ref{cor:four} at every round.

\begin{tightprop}[Attaining the joint bound]
\label{prop:jointtight}\lean{Clipped.clipped_attained}\leanfile{Clipped}\leanok
Let $q\ge2$, $\eta\ge1-\alpha+\alpha/q$, $\gamma\ge k(1-\beta)/(k-\beta)$.
If $\beta=0$ or $(1-a\gamma\eta/l)^{l-1}\ge\eta$, a function satisfying the four global
inequalities has a run with $F(A_i)=y_iF(O)$ for all $i\le l$.
\end{tightprop}

\renewcommand{\thelemma}{B.\arabic{lemma}}
\renewcommand{\theHlemma}{B.\arabic{lemma}}
\setcounter{lemma}{0}

\paragraph{Overlap with the optimal set.}
Lemmas~\ref{lem:curv} and~\ref{lem:superadd} need $A_{i-1}\cap O=\varnothing$, and the gap
bounds of \ref{k:cc}, \ref{k:bian}, Theorem~\ref{thm:batch} and Theorem~\ref{thm:two} can fail
in runs that choose items of $O$. For example, let $V=\{o,x,y\}$, $k=2$, $q=1$ and
$F(S)=10[o\in S]+5[x\in S]+[y\in S]-0.1[x,y\in S]$. This $F$ is monotone and submodular with
$\alpha=0.1$, and $O=\{o,x\}$. Greedy chooses $o$ and then $x$, so at step 2 we have
$F(O)+(1-\alpha)F(A_1)=24>15=F(A_1\cup O)$, and the gap $D_2=14$ of \ref{k:cc} exceeds
$kR_2=10$. The final bound still holds in this run because $A_2=O$, and this appendix proves
that the bounds hold in every run.

\begin{lemma}
\label{lem:overlap1}
Let $\eta>0$. Let $(\tau,\lambda)$ be $(1,1-\alpha)$ with $\eta\ge1-\alpha$ under (c) of
Definition~\ref{def:run}, or $\bigl(\gamma\eta,\eta(1-\beta)\bigr)$ under (d) and (e) of
Definition~\ref{def:run}, and let $c=1-\lambda/\eta$. Under (a) and (b) of
Definition~\ref{def:run}, every run of batch greedy satisfies
\[
 F(A_l)\ge\frac\tau c\Bigl[1-\Bigl(1-\frac{qc\gamma\eta}{k}\Bigr)^l\Bigr]F(O),
\]
where the right side means $\tau\gamma\eta F(O)$ when $c=0$.
\end{lemma}

With $(1,1-\alpha)$ we have $c=a$, and the bound is the first bound of Theorem~\ref{thm:batch}.
With the second pair we have $c=\beta$, and the bound is the first bound of
Theorem~\ref{thm:two}. Appendix~\ref{app:joint} proves the bound of Theorem~\ref{cor:four} for
every run, so Lemma~\ref{lem:overlap} follows. For $q=1$ the first pair gives the first bound
of \ref{k:bian}, and for submodular $F$ and $q=1$ that of \ref{k:cc}. For $q=1$
\citet[Lemmas~2 and~3]{bian2017guarantees} treat the same problem with one linear program for
each pattern of overlap, and they show that the pattern without overlap has the smallest value.
The backward induction below replaces these programs and covers batches.

\subsection{Notation for runs with overlap}

For round $i$ write $Q_i^{\mathrm{in}}=Q_i\cap O$ and $Q_i^{\mathrm{out}}=Q_i\setminus O$, and
\[
 s_i=|Q_i^{\mathrm{in}}|,\qquad K_i=k-\textstyle\sum_{r<i}s_r,\qquad
 \Pin_i=\sum_{t\in Q_i^{\mathrm{in}}}\rho_t(A_{i-1}),\qquad
 \Pout_i=\sum_{t\in Q_i^{\mathrm{out}}}\rho_t(A_{i-1}),
\]
\[
 m_i=\min_{t\in Q_i}\rho_t(A_{i-1}),\qquad X_i=\Pin_i+(K_i-s_i)\,m_i,\qquad
 D_i=\tau F(O)-F(A_{i-1})+\lambda\textstyle\sum_{j<i}\Pout_j ,
\]
where $(\tau,\lambda)$ is a pair of Lemma~\ref{lem:overlap1}. $K_i$ counts the items of $O$
that are still missing when round $i$ starts. Every item that round $i$ does not choose has
round-start gain at most $m_i$, so $X_i$ bounds the sum of the round-start gains of the $K_i$
missing items of $O$. By the definition, $D_1=\tau F(O)$ and
$D_{i+1}=D_i-R_i+\lambda\Pout_i$. Moreover \textbf{(N1)} $K_i\ge(l-i+1)q$, because
$\sum_{r<i}s_r\le|A_{i-1}|=(i-1)q$. If no round chooses an item of $O$, then $\Pout_j=P_j$ and
$D_i$ is the gap of Theorem~\ref{thm:batch} or Theorem~\ref{thm:two}.

\subsection{Round inequalities}

\begin{lemma}
\label{lem:low}
Every round $i$ satisfies the following.
(a) Under (c) of Definition~\ref{def:run},
$F(A_{i-1}\cup O)\ge F(O)+(1-\alpha)\sum_{j<i}\Pout_j$.
(b) Under (a), (d) and (e) of Definition~\ref{def:run},
$F(A_{i-1}\cup O)\ge\gamma\eta F(O)+\eta(1-\beta)\sum_{j<i}\Pout_j$.
\end{lemma}

\begin{proof}
For (a), add the items of $A_{i-1}\setminus O$ to $O$ round by round. An item
$t\in Q_j^{\mathrm{out}}$ is added to a set $U$ made of $O$, the items of $A_{j-1}\setminus O$
and some items of $Q_j^{\mathrm{out}}$. Hence $U\supseteq A_{j-1}$, $t\notin U$ and
$|U\setminus A_{j-1}|\le K_j+q-s_j-1\le k+q-1$, so (c) of Definition~\ref{def:run} gives
$\rho_t(U)\ge(1-\alpha)\rho_t(A_{j-1})$. These gains sum to $F(A_{i-1}\cup O)-F(O)$ by
\eqref{eq:tele}, and the round-start gains of $Q_j^{\mathrm{out}}$ sum to $\Pout_j$. Part (b)
uses three instances of Definition~\ref{def:run}. Definition~\ref{def:eta} with
$S=\varnothing$ and $T=A_{i-1}\cup O$ is (e). Definition~\ref{def:gamma} with $S=\varnothing$
and $T=O$ is (a) in round~1, and (d) gives $F(\{t\})\ge(1-\beta)\rho_t(A_{j-1})$ for
$t\in Q_j$. Together they give
\[
 F(A_{i-1}\cup O)\ge\eta\Bigl[\sum_{t\in O}F(\{t\})+\sum_{t\in A_{i-1}\setminus O}F(\{t\})\Bigr]
 \ge\eta\Bigl[\gamma F(O)+(1-\beta)\sum_{j<i}\Pout_j\Bigr].
\]
When $A_{i-1}\cap O=\varnothing$, (a) and (b) are Lemmas~\ref{lem:curv}
and~\ref{lem:superadd}.
\end{proof}

\begin{lemma}
\label{lem:valid}
For every round $i$ and each pair $(\tau,\lambda)$ of Lemma~\ref{lem:overlap1}, under the hypotheses of that lemma,
(a) $\gamma D_i\le X_i$.
(b) $R_i\ge\eta(\Pin_i+\Pout_i)$.
(c) $\Pout_i\ge(q-s_i)m_i$ and $\Pin_i\ge s_im_i$.
\end{lemma}

\begin{proof}
For (a), Definition~\ref{def:gamma} with $T=O\setminus A_{i-1}$ gives
$\gamma\bigl(F(A_{i-1}\cup O)-F(A_{i-1})\bigr)\le\sum_{o\in O\setminus A_{i-1}}\rho_o(A_{i-1})\le X_i$,
and Lemma~\ref{lem:low}(a) or (b) gives $D_i\le F(A_{i-1}\cup O)-F(A_{i-1})$. For $q=1$ and the
pair $(1,1-\alpha)$ this is Lemma~1 of \citet{bian2017guarantees}. Part (b) is
Definition~\ref{def:eta} with $T=Q_i$. Part (c) holds because every item of $Q_i$ has
round-start gain at least $m_i$. Every use of Definition~\ref{def:gamma} here is at
$S=A_{i-1}$ with $|T|\le k$ and the use of Definition~\ref{def:eta} is at $T=Q_i$, so the proof
uses (a) and (b) in addition to the corresponding lower estimate.
\end{proof}

\subsection{Proof of Lemma~\ref{lem:overlap1}}

The next lemma bounds the gain of one round and the gap that it leaves. It uses the function
$\varphi$ of Lemma~\ref{lem:phi} below.

\begin{lemma}
\label{lem:oneround}
Let $(\tau,\lambda)$ be a pair of Lemma~\ref{lem:overlap1} and let $\varphi$ be the function
of Lemma~\ref{lem:phi} with $c=1-\lambda/\eta$ and $x=\gamma\eta$. In round $i$ let $r=l-i+1$,
$\psi=\varphi_{r-1}(K_i-s_i)$ and $\varphi=\varphi_r(K_i)$. If $0\le D\le X_i/\gamma$, then
\[
 R_i+\psi\,(D-R_i+\lambda\Pout_i)\ \ge\ \varphi D .
\]
\end{lemma}

\begin{proof}
Drop the index $i$ and write $h=\Pin-sm$, which is nonnegative by Lemma~\ref{lem:valid}(c).
(N1) gives $K\ge rq$ and $K-s\ge(r-1)q$, so Lemma~\ref{lem:phi}(ii) gives $0\le\psi\le x\le1$
and $\varphi\le x$, and $c\psi\le1$ since $c\le1$. As $\lambda=\eta(1-c)$,
Lemma~\ref{lem:valid}(b) and~(c) give
\[
 R+\psi(D-R+\lambda\Pout)=\psi D+(1-\psi)R+\psi\lambda\Pout
 \ge\psi D+\eta(1-\psi)\Pin+\eta(1-c\psi)\Pout\ge\psi D+\eta\bigl[(1-\psi)h+\mu m\bigr],
\]
where $\mu=q(1-c\psi)-s(1-c)\psi\ge q(1-\psi)\ge0$. If $\varphi\le\psi$, the right side is at
least $\psi D\ge\varphi D$. Otherwise $X=h+Km$ and $\gamma D\le X$ give
$(\varphi-\psi)D\le(\varphi-\psi)(h+Km)/\gamma$, and since $\eta=x/\gamma$ it suffices that
$x(1-\psi)\ge\varphi-\psi$ and $x\mu\ge K(\varphi-\psi)$. The first holds because
$\varphi\le x$ and $\psi\ge x\psi$. For the second let $\xi=cqx/K$ and
$\varphi'=\varphi_{r-1}(K)$. Lemma~\ref{lem:phi}(i) gives $K\varphi=qx+K(1-\xi)\varphi'$, and
$xqc=K\xi$, so
\[
 x\mu-K(\varphi-\psi)=K(1-\xi)(\psi-\varphi')-x(1-c)\psi s
 \ge K\Bigl[(1-\xi)(\psi-\varphi')-(1-c)\,\psi\,\frac sK\Bigr]\ge0
\]
by $x\le1$ and Lemma~\ref{lem:phi}(iii).
\end{proof}

\begin{lemma}
\label{lem:phi}
Fix $c\in[0,1]$ and $x\in(0,1]$. Let $\varphi_0(K)=0$ for every integer $K\ge0$. For integers
$r\ge1$ and $K\ge rq$ let $\varphi_r(K)=\frac1c\bigl[1-(1-cqx/K)^r\bigr]$ if $c>0$ and
$\varphi_r(K)=rqx/K$ if $c=0$. Then for $r\ge1$ and $K\ge rq$:
(i) $\varphi_r(K)=\frac{qx}K+\bigl(1-\frac{cqx}K\bigr)\varphi_{r-1}(K)$.
(ii) $0\le\varphi_r(K)\le rqx/K\le x\le1$.
(iii) Let $0\le s\le q$, $\psi=\varphi_{r-1}(K-s)$, $\varphi'=\varphi_{r-1}(K)$ and
$\xi=cqx/K$. Then
\[
 (1-\xi)(\psi-\varphi')\ge(1-c)\,\psi\,s/K.
\]
\end{lemma}

\begin{proof}
Write $\xi=cqx/K$. Part (i) follows from $(1-\xi)^r=(1-\xi)(1-\xi)^{r-1}$ when $c>0$, and from
$rqx/K=qx/K+(r-1)qx/K$ when $c=0$. For (ii) with $c>0$ we have $0\le\xi\le q/K\le1/r$ because
$c,x\le1$ and $K\ge rq$. Hence $0\le1-(1-\xi)^r\le r\xi$ by F1, and dividing by $c$ gives
$0\le\varphi_r(K)\le rqx/K$. For $c=0$ this holds with equality on the right, and in both cases
$rqx/K\le x\le1$ because $K\ge rq$.

For (iii) both sides are $0$ when $s=0$ or $r=1$. When $c=0$ the left side is
$(r-1)qx\bigl[\frac1{K-s}-\frac1K\bigr]=\psi s/K$, which is the right side. Let now $s\ge1$,
$r\ge2$ and $c>0$, and put $n=r-1$, $b=1-\xi$ and $a=1-cqx/(K-s)$. Then $K-s\ge nq$, so
$0\le a\le b\le1$ and $b-a=(1-a)s/K$. By F2,
\[
 c\psi=1-a^n=(1-a)\sum_{j=0}^{n-1}a^{j},\qquad
 c(\psi-\varphi')=b^n-a^n=(b-a)\sum_{j=0}^{n-1}b^{j}a^{n-1-j}.
\]
Each $j\le n-1$ has $b^{j+1}\ge b^n\ge1-n\xi\ge1-c$ by F1 because $nq\le K$ and $x\le1$.
Hence
\[
 c(1-\xi)(\psi-\varphi')=(b-a)\sum_{j=0}^{n-1}b^{j+1}a^{n-1-j}
 \ge(1-c)\frac sK(1-a)\sum_{j=0}^{n-1}a^{n-1-j}=(1-c)\frac sK\,c\psi,
\]
and dividing by $c$ gives (iii).
\end{proof}

\begin{lemma}
\label{lem:suffix}
Let $(\tau,\lambda)$ be a pair of Lemma~\ref{lem:overlap1} and let $\varphi$ be the function of
Lemma~\ref{lem:phi} with $c=1-\lambda/\eta$ and $x=\gamma\eta$. For $i=l+1,l,\ldots,1$,
\[
 \textstyle\sum_{r=i}^{l}R_r\ge\max(0,D_i)\,\varphi_{l-i+1}(K_i).
\]
\end{lemma}

\begin{proof}
Write $S_i=\sum_{r=i}^lR_r$. For $i=l+1$ both sides are $0$, and for $D_i\le0$ the claim holds
because $S_i\ge0$. Assume the claim for $i+1$ and $D_i>0$. Since $K_{i+1}=K_i-s_i$ and
$D_{i+1}=D_i-R_i+\lambda\Pout_i$, the claim for $i+1$ gives
$S_i=R_i+S_{i+1}\ge R_i+\psi\,(D_i-R_i+\lambda\Pout_i)$ with $\psi=\varphi_{l-i}(K_i-s_i)\ge0$.
Lemma~\ref{lem:valid}(a) gives $D_i\le X_i/\gamma$, and Lemma~\ref{lem:oneround} gives
$S_i\ge\varphi_{l-i+1}(K_i)\,D_i$.
\end{proof}

\begin{proof}[Proof of Lemma~\ref{lem:overlap1}]
At $i=1$ we have $K_1=k$ and $D_1=\tau F(O)$, so Lemma~\ref{lem:suffix} gives
\[
 F(A_l)=\sum_{r=1}^lR_r\ge\tau F(O)\,\varphi_l(k)=\frac\tau c\Bigl[1-\Bigl(1-\frac{qc\gamma\eta}{k}\Bigr)^l\Bigr]F(O),
\]
and for $c=0$ the middle term is $\tau F(O)\,lq\gamma\eta/k=\tau\gamma\eta F(O)$.
\end{proof}

\subsection{Proof of Theorem~\ref{cor:four} for every run}
\label{app:joint}

The proof has three steps. Inequality~\eqref{eq:joint1} bounds $xG_i$, where $G_i$ is the joint
gain of the missing optimal items, by the excess $e_i=R_i-v_i$ of the batch gain over
$v_i=\eta qm_i$ plus $(K_i/q)v_i$. Inequality~\eqref{eq:joint2} bounds $G_i$ below by
$(K/k)g_i-M$. Here $g_i$ is the larger of the curvature estimate $1-ay$ and the
inverse-curvature estimate $t(y)$, $K$ counts the missing optimal items, and $M$ is the surplus
$E=F(A_{i-1})-y_{i-1}$ plus correction terms from rounds whose increment $d_j$ exceeds $v_j$. An
induction on rounds combines the two inequalities and proves $E_i\ge0$ together with
$K_{i+1}E_i\ge(l-i)qM_i$. Lean checks this proof (Table~\ref{tab:leanmap}).

Let $\eta>0$ and scale $F$ so that $F(O)=1$ (the zero cases are immediate). Write $x=\gamma\eta$, $h=x/l$, $b=\beta$ and $d_i=y_i-y_{i-1}=h g_i$. Thus $g_1=1$. In later rounds set
\[
 t(y)=x-\frac{lb}{l-1}(y-h),\qquad g_i=\max\{1-ay_{i-1},t(y_{i-1})\}.
\]
The first round needs no division by $l-1$. For $h\le y\le x$ we have $(1-b)x\le t(y)\le x$, so induction gives $0\le d_i\le h$ and $0\le y_i\le ih\le x$. Write $G_i=\rho_{O\setminus A_{i-1}}(A_{i-1})$,
$\theta_i=s_i/q$, $v_i=\eta q m_i$ and $e_i=R_i-v_i$. Lemma~\ref{lem:valid}(b) and (c) give $e_i\ge\eta(\Pin_i-s_i m_i)\ge0$. The sum of the gains of the missing optimal items is at most $X_i$, so
\begin{equation}\label{eq:joint1}
 x G_i\le \eta X_i\le e_i+(K_i/q)v_i.
\end{equation}

\paragraph{Overlap and first-batch credit.}
Let $E_i=F(A_i)-y_i$ and
\[
 M_i=E_i+\sum_{j\le i}(1-\theta_j)\max(0,d_j-v_j).
\]
We prove $E_i\ge0$ and $K_{i+1} E_i\ge(l-i)q M_i$ by induction. The initial values are zero. In round $i$ abbreviate $E=E_{i-1}$, $M=M_{i-1}$, $y=y_{i-1}$, $K=K_i$, $r=l-i+1$, $s=s_i$. We first show
\begin{equation}\label{eq:joint2}
 G_i\ge(K/k)g_i-M .
\end{equation}
For $0\le p_j\le1-\theta_j$, replacing $v_j$ by $d_j$ in $\sum_{j<i}p_j v_j$ costs at most $M-E$. Since $\eta\Pout_j\ge(1-\theta_j)v_j$, the curvature estimate of Lemma~\ref{lem:low} with $p_j=(1-a)(1-\theta_j)$ gives
\[
 G_i\ge 1-ay-(1-a)\sum_{j<i}\theta_j d_j-M\ge (K/k)(1-ay)-M .
\]
Indeed $\sum_{j<i}\theta_jd_j\le x(1-K/k)$ and $1-ay\ge(1-a)x$.

For $i>1$, in the proof of Lemma~\ref{lem:superadd} the first batch already has its singleton gains. Thus in the inverse-curvature estimate we may credit $\eta\Pout_1$ in full. Taking $p_1=1-\theta_1$ and $p_j=(1-b)(1-\theta_j)$ for $j>1$ gives
\[
 G_i\ge x-b(y-h)-\theta_1 h-(1-b)\sum_{2\le j<i}\theta_j d_j-M.
\]
The first three terms exceed $(1-\theta_1/l)t(y)$ by $(1-\theta_1)(x-t(y))/l\ge0$. The remaining sum costs at most $t(y)\sum_{2\le j<i}\theta_j/l$. This proves~\eqref{eq:joint2} for either choice.

\paragraph{Induction.}
Let $z_i=R_i-d_i$. Equations~\eqref{eq:joint1} and~\eqref{eq:joint2} imply
\[
 K z_i\ge -xq M+(K-q)e_i,\qquad K z_i\ge -q M+(K-q)\widehat e_i,\qquad \widehat e_i=\max(e_i,z_i).
\]
The second inequality follows from the first when $e_i\ge z_i$, and the bound $Kz_i\ge-qM+(K-q)z_i$ is immediate when $z_i>e_i$. Thus $E_i=E+z_i\ge0$ since $K E\ge rq M$. Also $M_i=M+(s/q)z_i+(1-s/q)\widehat e_i$. Hence
\begin{align*}
 (K-s)E_i-(r-1)q M_i
 &\ge q(K-rs)M/K+(K-rs)z_i-(r-1)(q-s)\widehat e_i\\
 &\ge (K-rq)(K-s)\widehat e_i/K\ge0.
\end{align*}
Here $K\ge rq\ge rs$, and $(K-rs)(K-q)-K(r-1)(q-s)=(K-rq)(K-s)$. This closes the induction and $E_l\ge0$ proves the guarantee.

\paragraph{Comparison and limit.}
Call the recursion with $g(y)=\max\{1-ay,x-by\}$ at every round the baseline and write its iterates as $\bar y_i$. Its update map is nondecreasing, so it dominates each separate bound. The new iterates dominate it since $t(y)-(x-by)=b(x-y)/(l-1)\ge0$ after the first round. For $b>0$, if the baseline's second line ties or wins at any $\bar y_j$ with $1\le j<l$, the improvement is strict at the end. Indeed $\bar y_j\le jh<x$ and the baseline map is strictly increasing for $l>1$, so an earlier strict gain persists. Otherwise equality up to that step yields a strict gain then.

\begin{figure}[t]
\centering
\includegraphics[width=\textwidth]{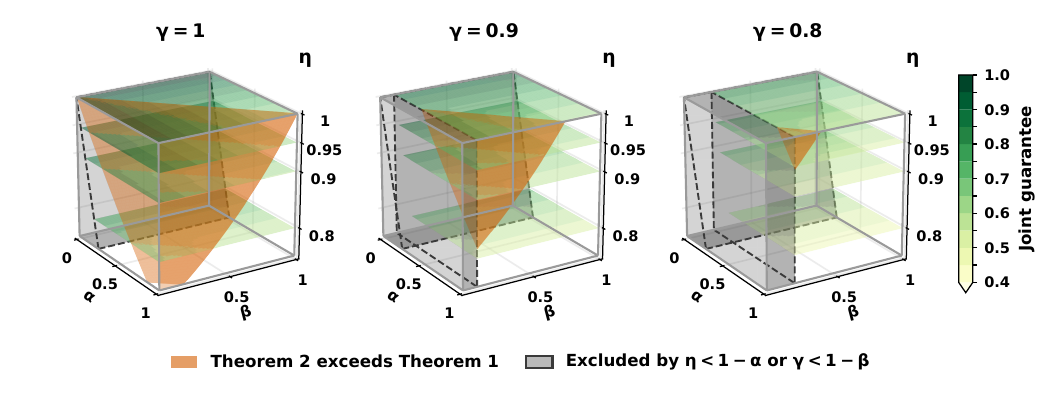}
\caption{Where does inverse curvature help? Fix $\gamma$ by choosing a cube and $\eta$ by choosing a horizontal layer. The layer colors show the exponential joint guarantee (Theorem~\ref{cor:four}). Inside the orange region Theorem~\ref{thm:two} exceeds Theorem~\ref{thm:batch}. The orange region shrinks across the three panels. Grey marks parameter combinations excluded by the curvature inequalities~\citep[Prop.~1]{bogunovic2018robust}.}
\label{fig:cube}
\end{figure}

Both recursions have the same continuous limit. The baseline update is $1$-Lipschitz on $[0,x]$ and each step changes by at most $hb x/(l-1)$ under the correction. Thus $0\le y_l-\bar y_l\le b x^2/l$ for $l>1$. The baseline is the forward Euler scheme for a Lipschitz right-hand side. With
$H_c(t)=(1-e^{-ct})/c$ and $H_0(t)=t$, comparing the recursion with the solution of
$Y'=g(Y)$, $Y(0)=0$, on $[0,x]$ gives the exponential form
\[
 F(A_l)\ge y_l\,F(O)\ge\bigl[e^{-b(x-t_*)}H_a(t_*)+xH_b(x-t_*)\bigr]F(O),
\]
where $t_*=x$ if $(a-b)H_a(x)\le1-x$ and $t_*=\frac1a\log\frac{a-b}{ax-b}$ otherwise. Indeed $Y$
increases and $g$ does not, so $Y(t+h)\le Y(t)+h\,g(Y(t))$, and the update map
$y\mapsto y+hg(y)$ does not decrease, so $y_i\ge\bar y_i\ge Y(ih)$ by induction. If there is no switch, $Y=H_a$ throughout. Otherwise $(a-b)H_a(x)>1-x$ implies $a>b$ and $ax>b$.
Solving $(a-b)H_a(t_*)=1-x$ gives the stated time. Thereafter $Y'=x-bY$. Figures~\ref{fig:tesseract} and~\ref{fig:cube} show this exponential guarantee. Lean verifies the finite recursion and the comparison with the two separate bounds.

\paragraph{Closed form for any parameters in Theorem~\ref{cor:four}.}
For $l=1$ the value is $h$. Otherwise put $c=l\beta/(l-1)$ and order the two pairs $(1,a),(x+ch,c)$ as $(u,d),(v,e)$ so $u-dh\ge v-eh$, breaking a tie in favor of the larger slope magnitude $d$. Define
\[
 P_{u,d}(n,w)=(1-hd)^n w+hu\sum_{j=0}^{n-1}(1-hd)^j .
\]
This is the $n$-fold update on the first line, with the sum equal to $[1-(1-hd)^n]/(hd)$ when $hd>0$ and $n$ otherwise. Put $N=l-1$. If $d\le e$, take $s=N$. Otherwise let $T=(u-v)/(d-e)$ and $W=u/d$. Take $s=0$ if $T=h$, $s=N$ if $T\ge W$, and for $h<T<W$ take
\[
 s=\min\left\{N,\left\lceil\frac{\log((W-T)/(W-h))}{\log(1-hd)}\right\rceil\right\},
 \qquad\text{using }s=1\text{ if }hd=1 .
\]
Then $y_l=P_{v,e}(N-s,P_{u,d}(s,h))$. Indeed the iterates are nondecreasing, and the difference of the lines is affine. When $d>e$ the second line takes over at $T\ge h$. The first trajectory is $W-(W-h)(1-hd)^n$, so the displayed index counts the steps before reaching $T$. This evaluates the guarantee even when it is slack.

\paragraph{Strict improvement.}
For $0<x<1$ and $l>1$ write $L_a(j)=[1-(1-ah)^j]/a$ and $L_0(j)=jh$. The joint bound strictly exceeds both finite bounds exactly when $t(L_a(j))>1-aL_a(j)$ for some $1\le j<l$. The first round already improves strictly on the inverse-curvature bound alone. Until the second line wins strictly, the iterates equal $L_a(j)$. A strict lead persists since each baseline update is strictly increasing.

The interior parameter point $(\alpha,\beta,\gamma,\eta)=(4/5,1/5,8/9,9/10)$ at $k=8$ and $q=2$
is realizable. Give one pair of items
singleton values $5,35$ and joint value $36$, and a disjoint pair singleton values $4,4$
and joint value $9$. Sum these normalized functions and eight unit modular items.
The first pair has $\alpha=4/5$ and $\eta=9/10$. The second has $\beta=1/5$ and
$\gamma=8/9$. The ratio inequalities add and marginal comparisons stay within components,
so all four extrema persist. At $k=8,q=2$ the two lines after the first round cross at $y=33/115$.
The iterates are $0.2,0.368889,0.519881,0.662821$ to six decimals.

\subsection{Symmetry of the parameter space}\label{app:symmetry}

The reflection in Figure~\ref{fig:tesseract} exchanges $\alpha$ with $\beta$ and $\eta$ with $\gamma$.
It exchanges the infeasible regions $\eta<1-\alpha$ and $\gamma<1-\beta$
and preserves $x=\gamma\eta$. For $x>0$, suppose $\gamma(1-\alpha)\ge\eta(1-\beta)$.
Then $a=1-(1-\alpha)/\eta\le\bar a=1-(1-\beta)/\gamma$.
The reflected baseline uses the two rates $1-\bar a y$ and $x-\alpha y$.
Both are at most $1-ay$ on $[0,x]$, since $a\le\alpha$.
The update maps are nondecreasing, so induction followed by the limit in the number
of rounds gives at least as large an exponential guarantee before reflection.
For $x=0$ both values vanish. Comparing the curvatures alone does not suffice.
The vector $(0.5,0.5,0.6,0.9)$ gives $0.48$ and its reflection gives $0.52$.

\subsection{Separate ratios for batches and the empty set}\label{app:separate}

Theorem~\ref{thm:two} uses $\eta$ twice. One use compares a batch gain with the sum of
its item gains. The other compares the value of $A_{i-1}\cup O$ with its singleton sum.
Ordinary greedy loses nothing in the first comparison.

\paragraph{Inverse curvature for every run.}
Assume (a) and (d) of Definition~\ref{def:run}. Let $\eta_{\rm b},\eta_{\rm e}\in(0,1]$
satisfy (b) and (e), respectively. Write
\[
 x_{\rm b}=\gamma\eta_{\rm b},\quad x_{\rm e}=\gamma\eta_{\rm e},\quad
 h=x_{\rm b}/l,\quad \lambda=\min\{\eta_{\rm b},(1-\beta)\eta_{\rm e}\},
 \quad c=1-\lambda/\eta_{\rm b}.
\]
Then every run, including one that chooses items of $O$, satisfies
\begin{equation}\label{eq:split}
 F(A_l)\ \ge\ \frac{x_{\rm e}}c\bigl[1-(1-ch)^l\bigr]F(O)
 \ \ge\ \frac{x_{\rm e}}c\bigl(1-e^{-c x_{\rm b}}\bigr)F(O).
\end{equation}
At $c=0$ both factors are $x_{\rm e}x_{\rm b}$. Equal ratios recover Theorem~\ref{thm:two}.

Indeed, put $D_i=x_{\rm e}F(O)-F(A_{i-1})+\lambda\sum_{j<i}\Pout_j$.
Lemma~\ref{lem:low}(b) uses only $\eta_{\rm e}$, so
$D_i\le F(A_{i-1}\cup O)-F(A_{i-1})$.
Hence $\gamma D_i\le X_i$ by (a), while $R_i\ge\eta_{\rm b}(\Pin_i+\Pout_i)$ by (b).
These are the two ratio inequalities in the proof of Lemma~\ref{lem:oneround}.
Its argument applies with $x=x_{\rm b}$ since $\lambda=\eta_{\rm b}(1-c)$ and $0\le c\le1$.
The recursion $D_{i+1}=D_i-R_i+\lambda\Pout_i$ now gives the same backward induction as
Lemma~\ref{lem:suffix}. At $K_1=k$ this gives the first inequality of~\eqref{eq:split}.
The second follows from $1-ch\le e^{-ch}$.

The finite factor in~\eqref{eq:split} dominates Theorem~\ref{thm:two} with
$m=\min\{\eta_{\rm b},\eta_{\rm e}\}$. Indeed it iterates the nondecreasing map
$f(w)=w+(\gamma/l)[\eta_{\rm b}(x_{\rm e}-w)+\lambda w]$ from zero $l$ times.
The common-ratio iterates stay in $[0,(\gamma m)^2]$, since each increment is at most
$(\gamma m)^2/l$. There $x_{\rm e}\ge\gamma m\ge w$ and $\lambda\ge(1-\beta)m$,
so replacing both ratios by $m$ can only decrease $f(w)$. Induction proves the claim.

\paragraph{Ordinary greedy and the one-round comparison.}
With global parameters take $\eta_{\rm e}=\eta$ and
$\eta_{\rm b}=\max\{\eta,1-\alpha+\alpha/q\}$ by Proposition~\ref{prop:exact}.
For $q=1$ this gives $\eta_{\rm b}=1$ and $c=1-(1-\beta)\eta$.
In Example~\ref{ex:greedy}, \eqref{eq:split} becomes
$d[1-(1-1/((d+1)k))^k]$. At $k=8$ it gives $0.8286$ for $d=7$ and $0.7334$ for $d=4$,
even though greedy starts picking blocks of $O$ in round two.
For $d=k-1$ this is $1-3/(2k)+O(k^{-2})$ by the binomial expansion.

The factor in~\eqref{eq:split} is at most $x_{\rm e}x_{\rm b}\le x_{\rm e}$ by Bernoulli's inequality.
One round of top-$k$ selection already guarantees $\gamma\eta_{\varnothing,k}\ge x_{\rm e}$.
Indeed, (e) in round one covers all sets of size at most $k$, and the selected singleton
sum is at least that of $O$, which is at least $\gamma F(O)$ by (a).
For $k=8,d=7$ the worst such set consists of $E$ and seven blocks, giving
$\eta_{\varnothing,8}=50/57$ since the duplicate fraction $t/(8+7t)$ increases with
the number $t$ of blocks. Thus~\eqref{eq:split} improves the guarantee for a specified run, without implying
that more rounds improve this worst-case comparison.

\paragraph{Comparison with total curvature.}
Let $F$ be submodular with total curvature $\kappa>0$, and take $q=1$ and $\gamma=1$. Then
$\beta=0$, $\eta_{\rm b}=1$, $\lambda=\eta_{\rm e}$ and $c=1-\eta_{\rm e}$, so~\eqref{eq:split}
reads $(\eta_{\rm e}/c)[1-(1-c/k)^k]$. Theorem~\ref{thm:batch} is the bound
$(1/\kappa)[1-(1-\kappa/k)^k]$ of \citet{conforti1984submodular}. Adding the items of a set $T$
one at a time shows $F(T)\ge(1-\kappa)\sum_{j\in T}F(\{j\})$, so $\eta_{\rm e}\ge1-\kappa$. At this
floor the new bound is $1-\kappa$ times the old one. It wins only when $\eta_{\rm e}$ is well above
the floor. For $\kappa=1$ it needs $\eta_{\rm e}$ above about $0.74$ at $k=8$ and about $0.72$ as
$k\to\infty$. Example~\ref{ex:greedy} with $d=7$ has $\kappa=1$ and $\eta_{\rm e}=7/8$, giving
$0.8286$ against $0.6564$.

\paragraph{Joint bound without early overlap.}
Assume also (c), $\eta_{\rm b}\ge1-\alpha$ and $A_{l-1}\cap O=\varnothing$.
Put $a=1-(1-\alpha)/\eta_{\rm b}$, $\pi_1=\min\{1,\eta_{\rm e}/\eta_{\rm b}\}$ and
$\pi=1-c$. Set $y_0=0$, $y_1=h$ and, for $1\le i<l$,
\[
 t(y)=x_{\rm e}-cy+(\pi_1-\pi)h,\qquad
 y_{i+1}=y_i+h\max\{1-ay_i,t(y_i)\}.
\]
Then $F(A_l)\ge y_l F(O)$. The update dominates the separate updates of
Theorem~\ref{thm:batch} with $\eta_{\rm b}$ and~\eqref{eq:split}, since $\pi_1\ge\pi$.
Both are nondecreasing and start with increments at most $h$.

To prove the bound, normalize $F(O)=1$ (the zero case is immediate).
Use Appendix~\ref{app:joint} with $x=x_{\rm b}$ and $v_i=\eta_{\rm b}qm_i$.
Both lines are at most one for $y\ge h$, since $t(h)=x_{\rm e}-(1-\pi_1)h$.
The first is nonnegative up to $x_{\rm b}$, so $0\le d_i\le h$ by induction.
Equation~\eqref{eq:joint1} uses only the batch ratio and (a).
Here $K_i=k$ and $\theta_j=0$ for $j<i$. The curvature argument for~\eqref{eq:joint2}
is unchanged. For $i>1$ the first batch has its singleton gains, giving
\[
 G_i\ge x_{\rm e}+\pi_1 v_1+\pi\sum_{2\le j<i}v_j-F(A_{i-1})
 \ge t(y_{i-1})-M_{i-1}.
\]
Indeed, replacing $v_j$ by $d_j$ costs at most $M_{i-1}-E_{i-1}$ as both coefficients
are in $[0,1]$ and $d_1=h$. This proves~\eqref{eq:joint2}, so the same induction gives
$E_l\ge0$. With equal ratios $t(y)=x-\beta(y-h)$, so the new recurrence gives
$0.669248$ versus $0.662821$ for Theorem~\ref{cor:four} at the four-round parameters of Appendix~\ref{app:joint}.
With early overlap the proof would need to offset the missing credit on chosen
optimal items. The estimate $t(y)\ge\pi x_{\rm b}$ used for that step can fail.
For arbitrary overlap we may always take the larger of Theorem~\ref{thm:batch}
with $\eta_{\rm b}$ and~\eqref{eq:split}.

\section{Formal Verification in Lean}
\label{app:lean}

For a formal treatment of submodular greedy in Isabelle see \citet{lyu2026greedy}.
We formalized Theorems~1 to 3 and~\ref{thm:schedule}, Example~\ref{ex:greedy} without its private sets,
Propositions~2, 3, 5 to 7 and~\ref{prop:oracle}, and their dependencies. Each \leanmark\ opens the first
Lean declaration of its statement on GitHub, and Table~\ref{tab:leanmap} links to all of them. \leansources{}
All \leanguards{} axiom checks allow only propositional extensionality, choice and quotient
soundness. We replayed the project and the full environment including Mathlib.
Lean accepted the export from an empty environment on two machines. The independent
checker nanoda~\citep{bailey2026nanoda} found no type errors.

In the formal statements a run is a sequence of batches $Q_0,\dots,Q_{l-1}$, each of $q$
items and disjoint from the union $A_i$ of the earlier batches. Greediness is the hypothesis
that every chosen item gains at least as much at $A_i$ as every unchosen item, so every
tie-breaking rule is covered. The parameters enter as inequalities that hold with the given
constants, not as best constants, and $O$ is any set of $k$ items. For Theorem~\ref{thm:batch}
the hypotheses are the run inequalities (a) to (c) with the cap $k+q-1$, stated as
\texttt{RunSubmodRatio}, \texttt{RunSupermodRatio} and \texttt{RunCurvStart}. The other
hypotheses are $0<\gamma\le1$, $\alpha\le1$, $1-\alpha\le\eta\le1$, $F(\varnothing)=0$ and
monotonicity. The conclusion is the finite bound on $F(A_l)$.
For Theorem~\ref{thm:schedule} the batches have sizes $q_1,\dots,q_l\ge1$ with sum $k$, the two
curvature inequalities hold for all sets, and $O$ is any set of at most $k$ items. One declaration
gives the bound. A second one gives, for all $0\le\alpha\le1$, $0\le\beta<1$ and batch sizes, a function
and a run that attain it, and $\alpha$, and for $k\ge2$ also $\beta$, are the best constants of this function.
The other three give the values for equal batches and for one batch followed by single items, and show
that no schedule with the same number of rounds has a larger value than the latter.
For Example~\ref{ex:greedy}, a set with $t$ blocks covers $dt$ points, plus $k-t$ more if it
contains $E$, and one more for each private set it contains. Lean defines $F$ by the count without
the private sets, which is the coverage function of the instance they leave unchanged. For Proposition~\ref{prop:oracle}, fixing the random tape fixes the
output whenever the oracle replies agree on the queried sets.
Proposition~\ref{prop:prefix} uses at least $3k$ labels, allowing zero-gain padding.
The proofs of Propositions~\ref{prop:triples} and~\ref{prop:orders} include the
sampling construction, endpoint and interaction bounds. The separate-ratio bounds
in Appendix~\ref{app:separate}, the remaining parameter computations in Appendix~\ref{app:scale}, the switching and determinant formulas
and the experiments are outside the formalization. So are Propositions~\ref{prop:replacement} and~\ref{prop:global}, Corollaries~\ref{cor:subexact} and~\ref{cor:split}, Theorem~\ref{thm:limit} and
Propositions~\ref{prop:corrnoise} and~\ref{prop:groups}.

\section{Experimental Details and Further Results}
\label{app:experiments}

\expdetails{} For the small instances we tabulate
$F$ on all subsets. For each item a pass over the subset lattice computes the extremes of its
gain over the subsets of every $U$. We distinguish the all-pairs ratios of
Definitions~\ref{def:gamma} and~\ref{def:eta} from $\gamma_k$ (increments of size at most $k$),
$\eta_{V,q}$ (increments of size at most $q$) and $\eta_{\varnothing,m}$ (increments of size
at most $m$ at the empty base). We use $\gamma_k$ for the synthetic grids and compute $\eta$
over all disjoint pairs. On the 20-item learning instances we enumerate only the parameter
comparisons in Definition~\ref{def:run}. In particular $\eta_A$ in the tables is the batch
ratio. The best bound uses the conventions of Section~\ref{sec:run}.

For $x=\gamma\eta$ we evaluate $[1-(1-cx/l)^l]/c$ as
$-\mathrm{expm1}(l\,\mathrm{log1p}(-cx/l))/c$ with its limit $x$ at $c=0$ and value $1$ at
$cx=l$. We iterate the joint recursion directly. No violation exceeded $10^{-9}$ in
7{,}315 runs with run parameters or 6{,}607 runs with parameters computed over all bases.

\subsection{Distance to the exact worst case}
\label{app:e3}

\begin{figure*}[t]
\centering
\includegraphics[width=\textwidth]{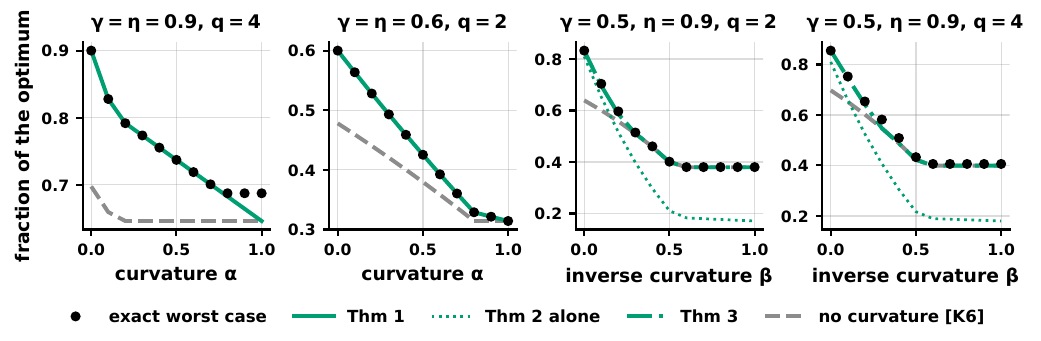}
\caption{The new guarantees (green) against the exact worst case (black dots) and \ref{k:sakaue}
(grey, dashed) for $k=8$. The left panels vary $\alpha$
(Theorem~\ref{thm:batch}, solid). The right panels vary $\beta$ with $\alpha$ unconstrained
(Theorem~\ref{cor:four}, dash-dotted, and Theorem~\ref{thm:two}, dotted).}
\label{fig:tight}
\end{figure*}

Figure~\ref{fig:tight} plots these optima against the guarantees.
We solve one linear program per overlap pattern and report numerical optima.
The run and comparator together use at most $2k$ items. Partition each batch by membership in
$O$ and group the remaining items of $O$ together. Averaging over permutations within each
class preserves the objective and all linear constraints, so a variable for each count vector
suffices. We impose $F(\varnothing)=0$, $F(O)=1$, optimality of $O$, monotonicity,
the parameter inequalities and greedy comparisons allowing ties. The smallest optimum
across patterns is the worst case.

A class fixes lower bounds on $\gamma_k$ and $\eta_{V,q}$, and in the study of $\beta$ it fixes the same lower
bound on $\eta_{\varnothing,|V|}$ with $|V|=2k$. These are the restrictions that the proofs use,
so the class may contain functions whose $\eta=\eta_{V,|V|}$ is smaller and the guarantees still
hold for all of them. Here $\gamma$ and $\eta$ denote the specified lower bounds. The study of $\alpha$ fixes both and varies $\alpha$ from
$0$ to $1$, which tests Theorem~\ref{thm:batch}. The study of $\beta$ fixes $\gamma$ and $\eta$
and leaves $\alpha$ unconstrained. It varies $\beta$ from $0$ to $1$, which tests
Theorem~\ref{cor:four}. Both studies use eleven values of the varied parameter. The guarantees
use the parameters that every function of the class has. Let $P=\sum_{j\in T}\rho_j(S)$ and let $M$ be the largest of these gains. Putting an item
with gain $M$ first in \eqref{eq:tele} gives $\rho_T(S)\ge M+(1-\alpha)(P-M)\ge(1-\alpha+\alpha/|T|)P$
and $(1-\beta)\rho_T(S)\le P-\beta M\le(1-\beta/|T|)P$. A batch of at most $q$ items thus
satisfies the inequality of $\eta$ with $1-\alpha+\alpha/q$, which sharpens
$1-\alpha$~\citep[Prop.~1]{bogunovic2018robust}, and $\gamma_k\ge k(1-\beta)/(k-\beta)$
sharpens $\gamma_k\ge1-\beta$. We raise the input bounds to these floors for both the new guarantees and \ref{k:sakaue}.

\begin{table}[!htb]
\caption{The largest distance between the exact worst case and the guarantee named in the group
header, over the eleven values of $\alpha$ or $\beta$. The gain is the largest improvement of
that guarantee over \ref{k:sakaue}. Values are fractions of the optimum.}
\label{tab:e3}
\vskip 0.1in
\centering\small
\begin{tabular}{@{}lcccccccc@{}}
\toprule
 & \multicolumn{2}{c}{$k=8$, $q=2$} & \multicolumn{2}{c}{$k=8$, $q=4$} & \multicolumn{2}{c}{$k=6$, $q=2$} & \multicolumn{2}{c}{$k=6$, $q=3$}\\
\cmidrule(lr){2-3}\cmidrule(lr){4-5}\cmidrule(lr){6-7}\cmidrule(lr){8-9}
class & distance & gain & distance & gain & distance & gain & distance & gain\\
\midrule
\multicolumn{9}{@{}l}{Theorem~\ref{thm:batch}, study of $\alpha$}\\
\quad $\gamma=\eta=0.9$ & 0.000 & 0.261 & 0.041 & 0.203 & 0.007 & 0.243 & 0.043 & 0.203\\
\quad $\gamma=\eta=0.6$ & 0.000 & 0.122 & 0.000 & 0.090 & 0.000 & 0.112 & 0.000 & 0.090\\
\midrule
\multicolumn{9}{@{}l}{Theorem~\ref{cor:four}, study of $\beta$}\\
\quad $\gamma=0.5$, $\eta=0.9$ & 0.010 & 0.193 & 0.034 & 0.157 & 0.022 & 0.183 & 0.040 & 0.157\\
\quad $\gamma=0.5$, $\eta=0.8$ & 0.003 & 0.090 & 0.010 & 0.080 & 0.006 & 0.088 & 0.014 & 0.080\\
\bottomrule
\end{tabular}
\end{table}

\subsection{Two families of synthetic functions}
\label{app:families}
We compare Theorems~\ref{thm:batch} and~\ref{thm:two} on two families
of functions on 14 items with $k=8$ and $q\in\{1,2,4,8\}$, with every parameter computed
exactly. The first family is
\[
 F(S)=\sum_{j\in S}w_j+\omega\sum_g u_g[S\text{ meets group }g]
 +\xi\sum_{(i,j)\in E}s_{ij}[i,j\in S].
\]
Every item has a private value $w_j$. The items of a group share a value $u_g$ that is counted
once, so the gain of an item falls once another member of its group is chosen. The pairs of a
random graph $E$ receive a bonus $s_{ij}$ when both ends are chosen, so the gain of an item rises
when a neighbor is chosen. In the second family seven heavy items cover private regions. Each of
seven light items has the value $\epsilon v_s$ with $v_s$ uniform on $[0.5,1.5]$, and the fraction
$\phi$ of this value is also covered by a parent heavy item. This weighted coverage function is
monotone and submodular with $\alpha=\phi$ for every $\epsilon$, while the light items weigh only
about $\epsilon$ in the sums that define $\eta$. Twenty draws of the weights fill each cell of a
$6\times6$ grid of $(\omega,\xi)$ or $(\epsilon,\phi)$, giving 720 functions per family. We use
$\gamma_k$, and for $q=1$ Theorem~\ref{thm:batch} and \ref{k:sakaue} use the singleton ratio one.

In the first family Theorem~\ref{thm:two} is never larger than Theorem~\ref{thm:batch}. There
redundancy spread over items of similar value lowers $\eta$ about as fast as it raises $\alpha$.
In the second family Theorem~\ref{thm:two} is larger for 19, 27 and 20 percent of the functions at
$q=1$, $2$ and $4$. Its median lead in a cell reaches $0.147$ of the optimum at $q=2$ with
$\phi=1$ and $\epsilon=0.05$. The joint recursion strictly improves on both separate bounds in 844
of the 2{,}880 runs of this family, by up to $0.080$. The median gain of the best bound over
\ref{k:sakaue} in a cell reaches $0.204$, $0.171$ and $0.132$ in the first family and $0.296$,
$0.283$ and $0.225$ in the second at $q=1$, $2$ and $4$. At $q=k$ Theorem~\ref{thm:batch}, the best bound and \ref{k:sakaue} all
equal $\gamma\eta$. In 5{,}760 runs of batch greedy on both families no run falls below any bound.

\subsection{Experimental design and machine learning}

Approximate supermodularity has been used to analyze experimental
design~\citep{chamon2017approximate}. Related sensor selection problems use
estimation error~\citep{kohara2020sensor}, whose weak submodularity supports randomized
greedy~\citep{hashemi2021randomized}, or Gaussian process information
gain~\citep{krause2008near}. Our Nystr\"om experiment selects kernel
landmarks~\citep{williams2001using}.

Every objective of this part is tabulated over all subsets of 20 candidates, so its parameters
are exact. The rows of the datasets are standardized, and for active learning and data
selection they are divided by $\sqrt d$ so that a row has squared norm $1$ on average. A-optimal
design selects measurements $x_i$ of a parameter $\theta$ with prior $\mathcal N(0,I)$, and its
objective is $F(S)=d-\operatorname{tr}\bigl((I+\sigma^{-2}X_S^\top X_S)^{-1}\bigr)$ with rows of
unit norm. Batch active learning observes $y_i=x_i^\top\theta+\varepsilon_i$ with the same
prior and noise variance $\sigma^2$. Its objective
$F(S)=I(y_S;\theta)=\frac12\log\det\bigl(I+\sigma^{-2}X_SX_S^\top\bigr)$ is submodular.
Gradient matching trains a softmax classifier with ten steps of gradient descent from zero. The
gradients $g_i$ of the loss at the candidates form the columns of $G$, and $g$ is the mean
gradient over the whole dataset. All gradients are scaled so that a candidate gradient has
squared norm $1$ on average, and the objective is
\[
F(S)=\|g\|^2-\min_w\bigl(\|G_Sw-g\|^2+\lambda\|w\|^2\bigr)=c_S^\top(A_{SS}+\lambda I)^{-1}c_S
\quad\text{with } A=G^\top G\text{ and } c=G^\top g.
\]

\begin{table}[!htb]
\caption{Bounds as fractions of the optimum for 20 candidates, $k=6$ and $q=2$, as medians
over fifteen instances (Toeplitz predictors for the two regressions). $\alpha_A$, $\gamma_A$ and $\eta_A$ are
run parameters. The column ``direct'' is Theorem~\ref{thm:batch} with $\alpha$ in place of $a$,
evaluated with the curvature constant its own proof needs, and ``1 rd.'' is the guarantee
$\gamma_A\eta_{\varnothing,k}$ of one round of top-$k$ selection. The worst $k$-set is the smallest
value of any $k$-set and the random $k$-set is the mean value of a $k$-set. The column ``above'' counts the instances on which
the best bound and \ref{k:sakaue} exceed the random $k$-set. The additional regression
replicates in this table are excluded from the 530-instance comparison. Over all settings of the four further objectives the best bound exceeds the random $k$-set on 21 of 50 sparse regression, 24 of 60 logistic regression, 20 of 90 V-optimal and 9 of 60 Nystr\"om instances, against 21, 22, 15 and 0 for \ref{k:sakaue}.}
\label{tab:real}
\vskip 0.1in
\centering
\small
\setlength{\tabcolsep}{4.5pt}
\begin{tabular}{@{}llrccccccccccc@{}}
\toprule
 & & & & & & & & & & \multicolumn{2}{c}{$k$-set} & & batch\\
\cmidrule(lr){11-12}
objective & \multicolumn{2}{l}{setting} & $\alpha_A$ & $\gamma_A$ & $\eta_A$ & \ref{k:sakaue} & direct & best & 1 rd. & worst & random & above & greedy\\
\midrule
A-optimal design & $\sigma^2$ & 0.1 & 0.87 & 0.98 & 0.94 & 0.660 & 0.688 & 0.689 & 0.688 & 0.720 & 0.892 & 0/0 & 0.955\\
 &  & 0.3 & 0.86 & 0.97 & 0.91 & 0.649 & 0.688 & 0.691 & 0.607 & 0.662 & 0.846 & 0/0 & 0.947\\
 &  & 1 & 0.80 & 0.99 & 0.91 & 0.659 & 0.706 & 0.708 & 0.601 & 0.652 & 0.843 & 0/0 & 0.954\\
 &  & 3 & 0.63 & 1.00 & 0.93 & 0.673 & 0.776 & 0.774 & 0.688 & 0.722 & 0.890 & 0/0 & 0.969\\
 &  & 10 & 0.39 & 1.00 & 0.98 & 0.695 & 0.866 & 0.863 & 0.833 & 0.850 & 0.947 & 0/0 & 0.986\\
 &  & 30 & 0.19 & 1.00 & 0.99 & 0.698 & 0.934 & 0.932 & 0.928 & 0.936 & 0.979 & 0/0 & 0.993\\
\midrule
active learning & $\sigma^2$ & 0.03 & 0.75 & 1.00 & 0.92 & 0.668 & 0.731 & 0.731 & 0.685 & 0.601 & 0.808 & 3/0 & 0.988\\
 &  & 0.1 & 0.69 & 1.00 & 0.90 & 0.659 & 0.730 & 0.733 & 0.649 & 0.542 & 0.766 & 5/2 & 0.990\\
 &  & 0.3 & 0.67 & 1.00 & 0.87 & 0.640 & 0.711 & 0.717 & 0.659 & 0.472 & 0.723 & 8/3 & 0.993\\
 &  & 1 & 0.55 & 1.00 & 0.92 & 0.667 & 0.765 & 0.768 & 0.714 & 0.403 & 0.685 & 13/6 & 0.999\\
 &  & 3 & 0.41 & 1.00 & 0.93 & 0.672 & 0.819 & 0.815 & 0.792 & 0.357 & 0.645 & 15/9 & 1.000\\
 &  & 10 & 0.28 & 1.00 & 0.96 & 0.687 & 0.884 & 0.888 & 0.882 & 0.305 & 0.622 & 15/15 & 1.000\\
\midrule
gradient matching & $\lambda$ & 0.03 & 0.98 & 0.53 & 0.79 & 0.312 & 0.312 & 0.312 & 0.186 & 0.125 & 0.539 & 5/4 & 0.971\\
 &  & 0.1 & 0.91 & 0.59 & 0.81 & 0.411 & 0.415 & 0.418 & 0.310 & 0.123 & 0.521 & 6/6 & 0.981\\
 &  & 0.3 & 0.79 & 0.65 & 0.91 & 0.474 & 0.480 & 0.479 & 0.414 & 0.102 & 0.476 & 7/7 & 1.000\\
 &  & 1 & 0.68 & 0.75 & 0.92 & 0.533 & 0.563 & 0.567 & 0.529 & 0.065 & 0.448 & 14/13 & 1.000\\
 &  & 3 & 0.40 & 0.83 & 0.92 & 0.587 & 0.677 & 0.684 & 0.690 & 0.049 & 0.427 & 15/15 & 1.000\\
 &  & 10 & 0.17 & 0.93 & 0.98 & 0.660 & 0.864 & 0.869 & 0.850 & 0.036 & 0.398 & 15/15 & 1.000\\
\midrule
sparse regression & $\rho$ & 0 & 0.28 & 0.87 & 0.97 & 0.631 & 0.787 & 0.790 & 0.760 & 0.022 & 0.384 & 15/15 & 1.000\\
 &  & 0.2 & 0.50 & 0.74 & 0.94 & 0.543 & 0.619 & 0.622 & 0.582 & 0.017 & 0.412 & 15/15 & 1.000\\
logistic regression & $\rho$ & 0 & 0.19 & 0.84 & 0.99 & 0.622 & 0.793 & 0.795 & 0.737 & 0.020 & 0.373 & 15/15 & 1.000\\
 &  & 0.2 & 0.44 & 0.74 & 0.97 & 0.538 & 0.623 & 0.626 & 0.585 & 0.012 & 0.366 & 15/15 & 1.000\\
V-optimal selection & $\sigma^2$ & 3 & 0.81 & 0.98 & 0.83 & 0.615 & 0.664 & 0.670 & 0.537 & 0.316 & 0.689 & 5/2 & 1.000\\
 &  & 10 & 0.56 & 0.99 & 0.92 & 0.664 & 0.773 & 0.778 & 0.726 & 0.206 & 0.574 & 15/13 & 1.000\\
Nystr\"om landmarks & length & 0.25 & 0.53 & 1.00 & 0.89 & 0.652 & 0.768 & 0.777 & 0.762 & 0.561 & 0.758 & 9/0 & 0.991\\
\bottomrule
\end{tabular}
\end{table}

Three things were written down from earlier experiments before the instances below were
generated: the rule, the success criterion and a prediction for each of the 41 settings. The rule predicts larger improvements for intermediate batches, low run
curvature and heterogeneous candidates. A submodularity ratio below one further distinguishes
the cases that need a non-submodular analysis. At $k=6$, $q=2$, success means exceeding the mean
$k$-set on at least half the instances and improving on \ref{k:sakaue} by a median of at least
$0.05$. Neither the rule nor the predictions changed afterwards. Scored against the bounds of
this paper, 39 of the 41 predictions are correct, and 38 were correct against the bounds
available at the time. The two misses are gradient matching at
$\lambda=1$ (median gain $0.044$) and Nystr\"om landmarks at a quarter of the median
distance (gain $0.113$ and 9 of 15 above the mean). The prediction set also includes GP
information gain and least-squares stacking of 20 models. Over the 90 active learning instances
of Table~\ref{tab:real} the best run bound exceeds the mean $k$-set on 59, against 35 for
\ref{k:sakaue}.

\paragraph{Batch size and baselines.}
The number of rounds matters when evaluations run in parallel, as in high-throughput
chemistry~\citep{buitrago2015nanomole}. We measure rounds for a fixed centralized objective.
Distributed greedy partitions candidates~\citep{mirzasoleiman2013distributed,barbosa2015power,khanna2017scalable},
while \citet{sun2020distributed} study parallel decisions by multiple agents.
Other parallel methods address matroid and packing constraints~\citep{chekuri2019parallelizing}
or integer lattices~\citep{kuhnle2018fast}.

Our large instances cover design and learning. Applications of subset selection
such as network summarization~\citep{amiri2018netgist} and infection source
detection~\citep{jang2023detecting} would require separate estimates of the parameters. A-optimal design and
GP variance reduction use every row of the diabetes, wine, breast cancer and digits datasets,
which have up to 1{,}797 candidates. Sparse regression uses a synthetic design of 500 predictors in
which neighboring predictors have correlation 0.8 and the target depends on 50 of them. Mutual
information uses 600 candidate observations, and these last two have five seeds each. Every objective
is computed with rank-one updates, which match the direct formulas to machine precision. The
budget is $k=50$ and the batch size $q$ ranges over 1, 2, 5, 10, 25 and 50. We record the value
relative to greedy, the number of rounds, the number of gain evaluations and the batch efficiency $\rho_{Q_i}(A_{i-1})/P_i$ of each round. Its minimum over the rounds is the run
parameter $\eta_A$ of Theorem~\ref{thm:batch}, the best constant in (b) of
Definition~\ref{def:run}.

Dash uses 57 guesses in parallel for the unknown optimum and differential submodularity
parameter. We count all evaluations and report the best result. With five or ten rounds
batch greedy beats Dash with as many outer iterations on A-optimal design, sparse regression and
mutual information. Dash does better on GP variance reduction up to five rounds. Its random sets
avoid near duplicates that lower $\eta_A$. One Dash configuration uses $1.9$ to $5.1$ times as
many gain evaluations as batch greedy, and the grid of 57 uses $90$ to $194$ times as many.

We also implemented FAST~\citep{breuer2020fast} from its pseudocode with accuracy $0.025$ and
failure probability $0.05$. Its first guess of the optimum is the sum of the $k$ largest singleton
values, which exceeds the value of greedy by a median factor of $1.4$ to $7.5$ on these redundant
objectives. FAST then tries up to eight guesses in sequence. On A-optimal design, GP variance
reduction and sparse regression it needs a median of 580 to 660 rounds, more than the 50 of
greedy, and reaches $0.86$ to $0.91$ of greedy. On mutual information it reaches $0.93$ of greedy
in 28 rounds, while batch greedy reaches $0.99$ in 25 rounds and is higher on all fifteen
instances.

\subsection{Polynomial-time parameters, larger instances and online bounds}
\label{app:scale}

\begin{queryprop}[Randomized value queries]
\label{prop:oracle}\lean{Oracle.randomized,Oracle.deterministic}\leanfile{Oracle}\leanok
Fix $n=|V|\ge4$ and one of the best global parameters $\gamma,\eta,\alpha,\beta$.
Suppose an adaptive randomized algorithm, given value queries to any normalized monotone
$F$, estimates that parameter with absolute error strictly below $1/10$ with probability
at least $2/3$ on each input. Even on $F_0(S)=|S|$ its expected number of distinct
queries is at least $\frac13\binom{n}{\lfloor n/2\rfloor}$. A deterministic algorithm
with the same accuracy must make at least $\binom{n}{\lfloor n/2\rfloor}$ distinct queries.
\end{queryprop}

\begin{proof}
For each $H$ of size $\lfloor n/2\rfloor$ set
$F_H(S)=|S|+\tfrac12\mathbf{1}\{S=H\}$. Every marginal lies between $1/2$ and $3/2$,
so $F_H$ is monotone, and $F_H(\varnothing)=0$.
For $F_0$ the ratios are one and the curvatures zero.
For $F_H$ at $H$, two outside items each gain $1/2$ and together gain $3/2$,
so $\gamma\le2/3$. Either item's gain falls from one at the empty set to $1/2$
at $H$ and returns to one after adding the other item, so $\alpha,\beta\ge1/2$.
At $H\setminus\{i\}$ with $i\in H$, adding $i$ and an outside item gives two
against a sum of $5/2$, so $\eta\le4/5$.

For each parameter the two correct answer intervals are disjoint, since their
centers differ by at least $1/5$ and the error inequality is strict.
Run the algorithm on $F_0$ and $F_H$ with the same random tape.
Both answers are correct with probability at least $2/3+2/3-1=1/3$.
Unless the run on $F_0$ queries $H$, every reply, hence every subsequent query
and the final output, agrees on the two inputs. Thus the probability of querying
$H$ on $F_0$ is at least $1/3$. Summing the query indicators over $H$ and taking
expectations proves the claim. A correct deterministic algorithm must query every $H$.
\end{proof}

\paragraph{Exact run parameters.}
Even along a fixed run, $\gamma_A$, $\alpha_A$ and $\hat\eta_A$ can each be expensive.
Take $n\ge6$, $q=1$, $k=\lfloor n/2\rfloor$ and let $H$ avoid the first chosen item $t$.
After the singleton queries, greedy only queries sets containing $t$, so the same run works
for either sign of the perturbation. At the empty base, $T=H$ forces
$\gamma_A\le k/(k+1/2)$ for the positive sign and $\hat\eta_A\le1-1/(2k)$ for
the negative sign. Also $\rho_t(H)=1/2$ for the positive sign, so $\alpha_A\ge1/2$.
Hence deterministic exact computation of any of these three run parameters requires
$\binom{n-1}{k}$ queries in the worst case. For fixed $k$, enumerating the sets in
Definition~\ref{def:run} takes polynomial time in $n$ since $q\le k$ and each
extension adds at most $k+q-1$ items.

\paragraph{Quantities available from the run.}
With minima capped at one and zero denominators omitted (empty minimum one),
\[
 \eta_A=\min_i R_i/P_i,\qquad
 \beta_A=1-\min_{i,\,t\in Q_i}\rho_t(\varnothing)/\rho_t(A_{i-1}).
\]
These need only the recorded initial and round-start gains and the values of the chosen sets.
Write $w(T)=\sum_{t\in T}F(\{t\})$ and
$r_0=\min_{T:w(T)>0}F(T)/w(T)$, taking one if the family is empty.
Then $\min\{\eta_A,r_0\}$ is a valid lower bound on $\hat\eta_A$ in
Definition~\ref{def:run}(b),(e). This tests all sets at the empty base and can be
conservative. For Theorem~\ref{cor:four} raise the upper bound on $\alpha_A$ to at least
one minus the chosen ratio.

\paragraph{Submodular functions.}
Here $\gamma=1$ and $\beta=0$. The global curvature is
$1-\min_{t:F(\{t\})>0}\rho_t(V\setminus\{t\})/F(\{t\})$ by diminishing returns,
so $2n+1$ queries suffice. With exact oracle arithmetic we can also compute $r_0$.
Discard zero-weight items, which have zero gain everywhere. Starting with $u=1$,
minimize $F(T)-u w(T)$ by submodular minimization~\citep{iwata2001combinatorial}.
If the minimum is zero, return $u$. Otherwise a minimizer $T$ gives the smaller
upper bound $v=F(T)/w(T)$ on $r_0$. Repeat at $v$.
For a minimizer $U$ at $v$, compare $T$ with $T\cup U$ at $u$ and $U$ with
$T\cap U$ at $v$. Adding and using submodularity gives
$(u-v)w(U\setminus T)\le0$. Thus $U\subseteq T$, strictly if the new minimum
is negative since $F(T)-v w(T)=0$. At most $n+1$ minimizations suffice.
This computes the empty-base ratio, which need not equal the global $\eta$.

For weighted coverage, each minimization is a minimum cut. Connect the source to
each item $t$ with capacity $uF(\{t\})$, each item to its covered points with infinite
capacity, and each point to the sink with capacity equal to its weight.
For items $T$ on the source side the cheapest cut costs $u w(V)+F(T)-u w(T)$.
In Example~\ref{ex:greedy} the empty-base ratio already equals the global one.

\paragraph{Batch active learning.}
The objective is the submodular function
$F(S)=\frac12\log\det(I+\sigma^{-2}X_S^\top X_S)$. Thus $\gamma_A=1$ and $\eta_A$ needs only the
gains of the batches. To bound $\alpha_A$ at a round start $A=A_{i-1}$, fix
$t\in Q_i$ and write $U=A\cup W$, with $t\notin U$ and $|W|\le m=k+q-1$. The gain is
$\rho_t(U)=\frac12\log(1+\sigma^{-2}x_t^\top\Sigma_Ux_t)$, with
$\Sigma_U=(I+\sigma^{-2}X_U^\top X_U)^{-1}$. For $z\ne0$, Cauchy-Schwarz gives
\[
 x_t^\top\Sigma_Ux_t\ge
 \frac{(x_t^\top z)^2}{z^\top\Sigma_A^{-1}z+\sigma^{-2}\sum_{v\in W}(x_v^\top z)^2}.
\]
Use the largest $m$ terms outside $A\cup\{t\}$ in the denominator (all if fewer remain).
The result is valid for every $W$. Frank-Wolfe steps on the continuous relaxation supply
trial vectors $z$. Dividing the resulting lower bound on $\rho_t(U)$ by $\rho_t(A)$ for
each positive denominator, taking the minimum and subtracting from one gives
$\bar\alpha_A\ge\alpha_A$. These polynomial bounds are outside the Lean formalization.

At $k=50$, over 60 runs on four datasets with three noise levels and
$q\in\{1,2,5,10,25\}$, Theorem~\ref{thm:batch} with $\bar\alpha_A$ exceeds \ref{k:sakaue}
by a median of $0.020$ and a maximum of $0.094$.

A completed run also gives an online bound. \citet[Thm.~4]{leskovec2007cost} bound $F(O)$ by
$F(A)$ plus the $k$ largest gains at $A$ for submodular $F$, and Definition~\ref{def:gamma} at
$S=A$ extends this to $F(A)+\frac1{\gamma}$ times these gains. We apply it at every set of the
run with $\gamma_A$ at $A_0,\dots,A_{l-1}$ and with the submodularity ratio of $A_l$ at $A_l$. We
keep the smallest upper bound $U$. The ratio
$F(A_l)/U$ is a lower bound on $F(A_l)/F(O)$ that depends on the run. It exceeds
the best run bound on 523 of the 530 instances of the seven objectives.

\paragraph{Gradient matching and A-optimal design.}
For both objectives the Woodbury identity writes
the joint gain of a set $T$ at $S$ as $\rho_T(S)=\operatorname{tr}(C_{TT}^{-1}H_{TT})$ and the gain
of an item as $\rho_j(S)=H_{jj}/C_{jj}$, where $C\succ0$ and $H\succeq0$ are indexed by the items
outside $S$. For A-optimal design $C=\sigma^2I+X\Sigma_SX^\top$ and $H=X\Sigma_S^2X^\top$ with
$\Sigma_S=(I+\sigma^{-2}X_S^\top X_S)^{-1}$. For gradient matching the rows of $X$ are the
candidate gradients, $K_S=(\lambda I+X_S^\top X_S)^{-1}$, $C=I+XK_SX^\top$ and $H=\lambda bb^\top$
with $b=XK_Sg$. Let $D$ be the diagonal of $C$ and $R=D^{-1/2}CD^{-1/2}$. Cauchy interlacing gives
$C_{TT}\succeq\lambda_{\min}(R)D_{TT}$, so $\sum_{j\in T}\rho_j(S)\ge\lambda_{\min}(R)\rho_T(S)$.
The reverse comparison $C_{TT}\preceq\lambda_{\max}(R)D_{TT}$ at $S=\varnothing$
gives $r_0\ge 1/\lambda_{\max}(R)$ by inversion and tracing against $H_{TT}\succeq0$.
Together with the recorded gains this supplies the extra inputs for
Theorems~\ref{thm:two} and~\ref{cor:four}. The reported large-instance comparisons
use the curvature guarantee.

At each base we take the largest of $\lambda_{\min}(R)$ and two other lower bounds on
$\lambda_{\min}(R_{TT})$ for $|T|\le k$. One is the identity coefficient in $C$
($\sigma^2$ or $1$) divided by $\max_j C_{jj}$. The other is one minus the largest row sum
of the $k-1$ largest absolute off-diagonal entries of $R$ (Gershgorin).

For A-optimal design we also take the maximum with
$\min_{j:Z_{jj}>0}H_{jj}/(Z_{jj}\|\Sigma_S\|_2)$, where $Z=X\Sigma_S X^\top$.
Indeed, $H\preceq\|\Sigma_S\|_2 Z$ and concavity of $f(u)=u/(\sigma^2+u)$ gives
$\rho_T(S)\le\|\Sigma_S\|_2\operatorname{tr} f(Z_{TT})
\le\|\Sigma_S\|_2\sum_{j\in T}f(Z_{jj})$ by applying Jensen's inequality in an eigenbasis.
If $Z=0$ all gains vanish and we use one.
The minimum of the resulting bounds over round starts gives $\underline\gamma_A$.
The large-instance online bound uses each base's own lower bound, including at $A_l$.
The ratio $\eta_A$ needs only the gains of the batches. For $\alpha_A$ the
Cauchy-Schwarz bound above applies to the quadratic forms in $\rho_t(U)$. Gradient matching also
has the cross term $x_t^\top K_Ug$, which we bound by the Cauchy-Schwarz inequality for the
positive semidefinite matrix $K_{A_{i-1}}-K_U$.

For A-optimal design, if $L$ bounds $x_t^\top\Sigma_U x_t$ from below and
$\ell_0$ bounds $\lambda_{\min}(\Sigma_U)$ from below, then the gain is at least
$\max\{L^2/\|x_t\|^2,\ell_0L\}/(\sigma^2+L)$ by Cauchy-Schwarz and monotonicity of both
fractions in $L$. For gradient matching let $D'=K_A-K_U\succeq0$ and
$s=\operatorname{sign}(x_t^\top K_Ag)$ (take $s=1$ at zero). For any $p>0$,
\[
 s x_t^\top D'g\le \tfrac14(px_t+sg/p)^\top D'(px_t+sg/p).
\]
Bounding the quadratic form of $K_U$ from below as above therefore bounds the loss
of the signed cross term from above. Subtract the smaller of this and the Cauchy-Schwarz
bound from $|x_t^\top K_Ag|$, truncate at zero and square. Multiplying by
$\lambda/(1+x_t^\top K_Ax_t)$ gives a lower bound on the gain.

We checked the upper bound on $\alpha_A$ on the same selected batches as the exact calculation
for 1{,}260 runs (180 instances, $k=4,6$ and all divisors $q$). It never fell below the exact
value. On the full datasets in Table~\ref{tab:polyscale}, computing the upper bound on curvature
including state updates took a median of 1.15 seconds for gradient matching and 0.31 seconds for
A-optimal design, with maxima of 73.4 and 1.5 seconds, respectively. These times exclude the
eigenvalue calculation. At $\lambda\ge300$, over 45 runs, the median guarantee is $0.944$
against $0.636$ for \ref{k:sakaue}. The median gain falls from $0.31$ at $q=1$ to $0.20$ at
$q=25$. For A-optimal design the bound remains below the sample mean for random sets in
all 160 runs. The online bound is at least as large as the best run bound in all 280 runs.

\paragraph{Ridge regularization and test accuracy.}
As $\lambda$ grows, $F(S)=\|c_S\|^2/\lambda+O(\lambda^{-2})$ for fixed data. The leading
term is modular and ignores redundancy. On the digits, breast cancer and wine datasets we
used five stratified 75/25 train/test splits and the five batch sizes of
Table~\ref{tab:polyscale}. After ten full training steps we selected 50 examples, fitted
nonnegative least-squares weights to the mean gradient and trained for 200 more steps on the
fixed weighted subset. Over the 75 runs per penalty, median test accuracy was $0.956$ at
$\lambda=0.03$ and $\lambda=100$ and $0.944$ at $\lambda=300$ and $\lambda=1{,}000$, against
$0.951$ for random weighted subsets and $0.972$ with all data. The median guarantees at
$\lambda=100$ and $300$ were $0.682$ and $0.843$. Digits shows the largest effect. There median
test accuracy was $0.922$ at $\lambda=0.03$ and $0.742$ at $\lambda=1{,}000$, against $0.871$ for
100 random weighted subsets. Reselecting every ten steps gave $0.949$ and $0.933$ at the two
penalties. The guarantee concerns the regularized objective, so it need not track test accuracy.

\begin{table}[!htb]
\caption{Gradient matching ($\lambda$) and A-optimal design ($\sigma^2$) on the full datasets
with $k=50$ and $q\in\{1,2,5,10,25\}$. Medians over 15 runs per $\lambda$ (digits, breast cancer
and wine) and 20 runs per $\sigma^2$ (the same and diabetes). $\underline\gamma_A$ and
$\bar\alpha_A$ take polynomial time. The column ``best'' reports the direct form, because $\bar\alpha_A$
bounds the curvature over every set between $A_{i-1}$ and $A_{i-1}\cup Q_i$, which is what the
direct form needs. Theorem~\ref{thm:batch} needs the same constant only at $A_{i-1}$, so it also
holds here. It is larger by a median of $0.0002$ and at most $0.0099$, and the column understates it
by that much.
The last column uses the mean of 200 random $k$-sets divided by the value of batch greedy in
the same run, before taking medians.}
\label{tab:polyscale}
\vskip 0.1in
\centering\small
\begin{tabular}{@{}lcccccc@{}}
\toprule
setting & $\underline\gamma_A$ & $\bar\alpha_A$ & best & \ref{k:sakaue} & online & random\\
\midrule
\multicolumn{7}{@{}l}{gradient matching, $\lambda$}\\
1 & 0.09 & 1.00 & 0.040 & 0.040 & 0.812 & 0.44\\
3 & 0.21 & 1.00 & 0.113 & 0.113 & 0.784 & 0.37\\
10 & 0.45 & 1.00 & 0.288 & 0.288 & 0.764 & 0.29\\
30 & 0.68 & 1.00 & 0.444 & 0.444 & 0.811 & 0.23\\
100 & 0.87 & 0.68 & 0.658 & 0.576 & 0.886 & 0.20\\
300 & 0.95 & 0.32 & 0.832 & 0.620 & 0.936 & 0.18\\
1{,}000 & 0.98 & 0.10 & 0.944 & 0.640 & 0.970 & 0.18\\
3{,}000 & 0.99 & 0.03 & 0.980 & 0.648 & 0.990 & 0.17\\
\midrule
\multicolumn{7}{@{}l}{A-optimal design, $\sigma^2$}\\
0.3 & 0.31 & 1.00 & 0.173 & 0.173 & 0.803 & 0.93\\
1 & 0.52 & 1.00 & 0.302 & 0.301 & 0.761 & 0.88\\
3 & 0.75 & 0.99 & 0.468 & 0.465 & 0.705 & 0.85\\
10 & 0.91 & 0.93 & 0.592 & 0.576 & 0.715 & 0.88\\
30 & 0.97 & 0.76 & 0.689 & 0.624 & 0.869 & 0.93\\
100 & 0.99 & 0.44 & 0.818 & 0.643 & 0.955 & 0.97\\
300 & 1.00 & 0.20 & 0.917 & 0.648 & 0.984 & 0.99\\
1{,}000 & 1.00 & 0.07 & 0.971 & 0.650 & 0.995 & 1.00\\
\bottomrule
\end{tabular}
\end{table}

\paragraph{Computational limits.}
The study over all bases of Appendix~\ref{app:e3} is limited to $k\le8$ by the size of the linear programs. The 6{,}556
programs took 27.6 hours of solver time, 97\% of it at $(k,q)=(8,2)$, where one program took up
to 70 minutes. At $(k,q)=(12,4)$ the largest program has 7.1 million constraints, sixteen times as many as the
largest at $(8,2)$, and a single solve did not finish within 30 minutes. Appendix~\ref{app:tight} distinguishes tightness for run parameters from
attainment with global parameters.

\subsection{A priori guarantees from total curvature}
\label{app:apriori}

For a submodular $F$ the total curvature
$c=1-\min_j\rho_j(V\setminus\{j\})/\rho_j(\varnothing)$ of \ref{k:cc} equals the generalized
curvature $\alpha$ of Definition~\ref{def:alpha}. Submodularity gives
$\rho_j(U)\ge\rho_j(V\setminus\{j\})\ge(1-c)\rho_j(\varnothing)\ge(1-c)\rho_j(S)$ for
$S\subseteq U$ and $j\notin U$, with equality at $S=\varnothing$ and $U=V\setminus\{j\}$. It needs
$F(V)$, $F(V\setminus\{j\})$ and $F(\{j\})$ for every $j$, which is $2n+1$ value queries.
Before any run we take $\gamma=1$, $\alpha=c$ and the batch floor $\eta=1-c+c/q$ of
Appendix~\ref{app:batchfloor}. For $q=1$ this gives \ref{k:cc}. For $q\ge2$
Corollary~\ref{cor:subexact} gives the exact worst case over submodular objectives with curvature
at most $c$. On all instances below its switch index is $m=l$, so the worst case equals the finite
bound of Theorem~\ref{thm:batch}. Without curvature ($c=1$) the same calculation gives
$1-(1-1/k)^l$.

Table~\ref{tab:apriori} lists medians over the fifteen active learning instances of
Table~\ref{tab:real} for each $\sigma^2$. All 630 runs, at $k\in\{4,6\}$ and every batch size,
attain their a priori guarantee. Higher noise lowers the total curvature. At $\sigma^2=10$, $k=6$
and $q=2$ the a priori guarantee $0.772$ exceeds the median bound $0.687$ that \ref{k:sakaue}
gives after the run.

\begin{table}[h]
\caption{A priori guarantees from the total curvature $c$ for active learning with 20 candidates,
as medians over fifteen instances. The rows $c=1$ give the guarantee without curvature. A batch
size that does not divide $k$ is marked n/a.}
\label{tab:apriori}
\vskip 0.1in
\centering\small
\begin{tabular}{@{}ccccccc@{}}
\toprule
$k$ & $\sigma^2$ & $c$ & $q=1$ & $q=2$ & $q=3$ & $q=k$\\
\midrule
4 & 0.03 & 0.88 & 0.715 & 0.498 & n/a & 0.339\\
4 & 0.1 & 0.87 & 0.719 & 0.504 & n/a & 0.348\\
4 & 0.3 & 0.84 & 0.728 & 0.522 & n/a & 0.374\\
4 & 1 & 0.74 & 0.755 & 0.572 & n/a & 0.446\\
4 & 3 & 0.57 & 0.805 & 0.663 & n/a & 0.572\\
4 & 10 & 0.36 & 0.873 & 0.783 & n/a & 0.730\\
4 & any & 1 & 0.684 & 0.438 & n/a & 0.250\\
\midrule
6 & 0.03 & 0.88 & 0.697 & 0.481 & 0.382 & 0.265\\
6 & 0.1 & 0.87 & 0.701 & 0.488 & 0.390 & 0.276\\
6 & 0.3 & 0.84 & 0.710 & 0.505 & 0.412 & 0.304\\
6 & 1 & 0.74 & 0.738 & 0.556 & 0.476 & 0.384\\
6 & 3 & 0.57 & 0.790 & 0.649 & 0.590 & 0.524\\
6 & 10 & 0.36 & 0.862 & 0.772 & 0.738 & 0.700\\
6 & any & 1 & 0.665 & 0.421 & 0.306 & 0.167\\
\bottomrule
\end{tabular}
\end{table}

For a target $\tau$ the a priori rule chooses the fewest rounds whose guarantee meets $\tau$.
At $\sigma^2=10$ and $k=6$, the target $0.7$ allows a single round on 8 of 15 instances. The
target $0.75$ gives one, two, three and six rounds on 2, 4, 4 and 5 instances, a median of three.
The target $0.8$ gives three rounds on 3 instances and six on the other 12. Every chosen run
attains at least $0.997$ of the optimum. For $\sigma^2\le3$ the target $0.75$ is met only with
six rounds, on 16 of 75 instances.

On the full datasets of Table~\ref{tab:polyscale} with $k=50$ the total curvature ranges from
$0.79$ to $0.99$, with medians $0.99$, $0.98$ and $0.91$ at $\sigma^2=0.3$, $1$ and $10$. The a
priori guarantee is $0.64$ to $0.69$ for greedy and at most $0.501$ for batches. On these
instances curvature helps only through the run parameters.

The $2n+1$ queries are not always needed. The proof of Theorem~\ref{thm:schedule} compares
marginals only between subsets of $A_{i-1}\cup O$, which holds at most $2k$ items, and the item
whose marginal is compared lies outside the larger set, so a curvature bound over sets of at most
$2k-1$ items is enough. Write $\alpha_m$ for the smallest number with
$\rho_j(T)\ge(1-\alpha_m)\rho_j(S)$ for all $S\subseteq T$ with $|T|\le m$ and all $j\notin T$.
For the information gain of a Gaussian linear model this restricted curvature has a closed form
that costs no queries at all.

\begin{queryprop}[Curvature of information gain on small sets]
\label{prop:smallcurv}
Let $F(S)=\frac12\log\det(I+\sigma^{-2}\sigma_p^2X_S^\top X_S)$ be the information gain of a
Gaussian linear model with prior covariance $\sigma_p^2I$, noise variance $\sigma^2$ and candidate
rows of Euclidean norm at most $R$. Then for every $m$,
\[
\alpha_m\;\le\;\frac{mR^2\sigma_p^2}{\sigma^2+mR^2\sigma_p^2}.
\]
\end{queryprop}

\begin{proof}
Let $\Sigma_S=(\sigma_p^{-2}I+\sigma^{-2}X_S^\top X_S)^{-1}$ be the posterior covariance after
$S$, so that $\rho_j(S)=\frac12\log(1+\sigma^{-2}x_j^\top\Sigma_Sx_j)$ and
$\Sigma_\varnothing=\sigma_p^2I$. For $|S|\le m$ the largest eigenvalue of $X_S^\top X_S$ is at
most its trace $\sum_{i\in S}\|x_i\|^2\le mR^2$, so
$\Sigma_S\succeq(\sigma_p^{-2}+\sigma^{-2}mR^2)^{-1}I=t\sigma_p^2I$ with
$t=\sigma^2/(\sigma^2+mR^2\sigma_p^2)$. Put $u=\sigma^{-2}\sigma_p^2\|x_j\|^2$, so that
$\rho_j(S)\ge\frac12\log(1+tu)$ and $\rho_j(\varnothing)=\frac12\log(1+u)$. The map
$s\mapsto\log(1+su)$ is concave on $[0,1]$ and vanishes at $s=0$, so it lies above its chord and
$\log(1+tu)\ge t\log(1+u)$. Hence $\rho_j(S)\ge t\,\rho_j(\varnothing)$ for every such $S$ and
every $j$. The function is submodular, so $\rho_j(\varnothing)$ is the largest marginal of $j$ and
$\rho_j(T)\ge t\,\rho_j(S)$ whenever $S\subseteq T$ and $|T|\le m$, which is $\alpha_m\le1-t$.
\end{proof}

The bound is attained in the limit $\|x_j\|\to0$, where $\log(1+tu)/\log(1+u)\to t$. At $k=6$,
$R=\sigma_p=1$ and $m=2k-1=11$ it gives $\alpha_m\le0.524$ at $\sigma^2=10$ and $0.099$ at
$\sigma^2=100$, so Corollary~\ref{cor:subexact} guarantees $0.676$ and $0.935$ with two items a
round, against the $0.772$ that the measured total curvature gives at $\sigma^2=10$. The closed
form is therefore the weaker of the two where the noise is moderate, and it needs nothing but
$\sigma^2$, $\sigma_p^2$ and a norm bound. With $R=\sigma_p=1$ and the best schedule it reaches
$0.7$ in $k/2$ rounds once $\sigma^2$ is about $2k$, at $18.7$, $39.7$ and $102.8$ for $k=10$,
$20$ and $50$.

We asked whether that regime contains the pools we already use. The test was fixed before it ran.
Selection of $k\in\{10,20,50\}$ items from diabetes, wine, breast cancer and digits, standardized
and divided by $\sqrt d$ as everywhere else, with $\sigma^2$ and $\sigma_p^2$ from evidence
maximization on each pool and $R$ the largest row norm, passes if some schedule guarantees $0.7$
within half the passes of greedy, which allows $l\le k/2$ rounds with
Proposition~\ref{prop:smallcurv} and $l+1\le k/2$ with the total curvature. No pool and no $k$
passes. The fitted $\sigma^2/(R^2\sigma_p^2k)$ is $0.030$ on diabetes, $0.008$ on wine, $0.002$
on breast cancer and $0.001$ on digits at $k=10$, and smaller at larger $k$, against the $2$ the
rule of thumb asks for. The restricted curvature is then $0.984$ or more and the total curvature
$0.982$ or more, and the best guarantee within the pass budget is $0.40$. So
the guarantee before the run belongs to selection under strong noise. These pools
are far from it, and we report the ratios rather than an application. \citet{elenberg2018restricted} bound the submodularity
ratio over sets of at most $2k$ items through restricted strong convexity, and this is the
curvature counterpart. \citet{bian2017guarantees} and \citet{jagalur2021batch} bound the
parameters of this objective over all sets or along the greedy run.

\FloatBarrier

\section{Instances and Tightness}
\label{app:tight}

This appendix gives the instances of Section~\ref{sec:method} on which $1-\eta$ cannot replace
the curvature. It also proves the floor $\eta_A\ge1-\alpha_A+\alpha_A/q$ and the tightness of
Theorems~\ref{thm:batch} and~\ref{cor:four} in the stated regimes. Lean verifies the floor
as \texttt{supermod\_floor\_run} and the joint construction as \texttt{Clipped.clipped\_attained}.
Appendices~\ref{app:sharp} to~\ref{app:orders} study the global worst case where
Corollary~\ref{cor:subexact} does not apply. The main text uses from them only the prefix
formula of Proposition~\ref{prop:prefix}, for the greedy minima of Table~\ref{tab:q1}.

We start with the proofs of Proposition~\ref{prop:exact} and Example~\ref{ex:greedy}.

\begin{proof}[Proof of Proposition~\ref{prop:exact}]
The largest gain in a batch accounts for at least $P_i/q$. Adding that item first
and applying (c) to the others gives $R_i\ge(1-\alpha_A+\alpha_A/q)P_i$.
Theorem~\ref{thm:batch} then gives the lower bound.
For equality, the construction below builds blocks of $q$ items that tie every remaining
optimal item, so each round gains exactly $\eta P_i$ and all three parameters are attained.
\end{proof}

\begin{proof}[Proof of Example~\ref{ex:greedy}]
Greedy chooses $E$ first since $k>d$, then $k-1$ blocks. The $k$ blocks form an optimum $O$.
They erase the entire gain of $E$, so even the greedy curvature of
\citet[Def.~2]{bian2017guarantees} is one. Submodularity gives $\beta=0$ and
$\gamma=1$. The blocks have additive gains at the empty set, so the greedy
submodularity ratio is also one.

For disjoint $S,T$, individual gains add unless $E\in T$.
If $T$ contains $E$ and $t$ blocks, the sum counts exactly $t$ points twice
and the joint gain is at least $dt$. Thus $\eta\ge d/(d+1)$, with equality
at $S=\varnothing$ and $T=O\cup\{E\}$. A private set has the same gain at every set, so it
changes none of the four parameters, and dropping $r$ of them from $T$ lowers both sides of
Definition~\ref{def:eta} by $r$. It does change what a poor selection can cost, since the worst $k$
sets now cover $k$ points instead of $k+(k-1)(d-1)$.
Theorem~\ref{thm:batch} uses $\eta=1$ on singleton batches and gives
$B_k=1-(1-1/k)^k$. Theorem~\ref{thm:two} uses the larger sets too and gives
$[d/(d+1)]^2$. For $d=k-1$ this tends to one, as does the joint bound
by Theorem~\ref{cor:four}, while $B_k\to1-1/e$.
\end{proof}

\subsection{The supermodularity ratio cannot replace the curvature}

\textbf{Greedy.} Let $k\ge2$ and $N=k^k$. The elements form $k$ disjoint blocks $B_1,\dots,B_k$
of $N$ elements each. The ground set has $2k$ items $O_1,\dots,O_k,G_1,\dots,G_k$, and $F$
counts the elements covered by the chosen items. Item $O_j$ covers $B_j$, and $G_i$ covers
$(k-1)^{i-1}k^{k-i}$ elements of each block, chosen among the elements that
$G_1,\dots,G_{i-1}$ do not cover. Before round $i$ of the run $G_1,\dots,G_{i-1}$ each block
has $(1-\frac1k)^{i-1}N$ uncovered elements. Each $O_j$ then gains $(1-\frac1k)^{i-1}N$, $G_i$
gains the same amount and every later $G_{i'}$ gains less. Greedy with ties broken against it
chooses $G_i$, and after $k$ rounds it covers $kN[1-(1-\frac1k)^k]$ elements, while
$\{O_1,\dots,O_k\}$ covers all $kN$. Coverage functions are submodular, so $\gamma=1$. The item
$G_1$ gains nothing once $O_1,\dots,O_k$ are chosen, so $\alpha=1$. Every element lies in one
$O_j$ and in at most one $G_i$, so for disjoint $S$ and $T$ the gains of the items of $T$ at
$S$ count each newly covered element at most twice. Hence
$\sum_{j\in T}\rho_j(S)\le2\rho_T(S)$ and $\eta\ge\frac12$. The guarantee
$\frac1{1-\eta}(1-e^{-(1-\eta)\gamma})$ grows with $\eta$, so it would promise at least
$2(1-e^{-1/2})>0.78$, while the run attains $1-(1-\frac1k)^k\le\frac34$.

\textbf{Batch greedy.} The same holds for batches with the guarantee
$\frac1{1-\eta}(1-e^{-(1-\eta)\gamma\eta})$, which replaces $\alpha$ by $1-\eta$ in the bound
$\frac1\alpha(1-e^{-\alpha\gamma\eta})$ of the gap of \citet{bian2017guarantees}. Let $k=6$ and
$q=2$. The elements form six rows of $100$ elements, and each row is split into four regions of
$17$, $14$, $12$ and $57$ elements. Six row items cover one row each. For each of the first three
regions two identical items cover that region in every row. In its three rounds batch greedy
chooses the two items of the first region (gain $102$ each against $100$ for a row), then those of
the second ($84$ against $83$) and then those of the third ($72$ against $69$). It covers $258$
of the $600$ elements that the six row items cover, so it attains $0.43$ of the optimum, and
$\gamma=\alpha=1$. Consider a row whose item is not in $S$, so that $S$ leaves $M\ge57$ of its
elements uncovered. If $T$ has
the row item, the items of $T$ gain at most $M+2(M-57)\le2M$ in this row, while $T$ gains $M$.
Otherwise each newly covered element counts at most twice. Hence $\eta=\frac12$, with equality
for the two copies of a region at $S=\varnothing$, and the replaced guarantee promises
$2(1-e^{-1/4})>0.44$.

No bound in $\gamma$, $\eta$, $k$, $q$ and the number of items alone can match
Theorem~\ref{thm:batch}. The function $G(S)=5|S|+6[S\ne\varnothing]$ on $12$ items has
$\gamma=1$, $\alpha=\frac6{11}$ and $\eta=\frac12$. The initial gain is 11 and every
later gain is 5. At the empty base the joint-to-individual ratio for $m$ items is
$(5m+6)/(11m)$, minimized at $m=12$, and at every nonempty base it is one. The instance above caps such a bound at $0.43$ for these values, while
the exponential form of Theorem~\ref{thm:batch} gives $11(1-e^{-1/22})>0.48$ for $G$
with $k=6$ and $q=2$.

\subsection{Supermodularity on batches}\label{app:batchfloor}

A run that satisfies Definition~\ref{def:run}(c) with $\alpha$ also satisfies (b) with
$\eta_0=1-\alpha+\alpha/q$. Let $Q_i=\{t_1,\dots,t_q\}$ with $t_1$ of largest gain $M$ at
$A_{i-1}$, and let $P$ be the sum of the gains of $Q_i$ at $A_{i-1}$. Then (c) with
$U=A_{i-1}\cup\{t_1,\dots,t_{j-1}\}$ gives
\[
 \rho_{Q_i}(A_{i-1})=\sum_{j=1}^q\rho_{t_j}\bigl(A_{i-1}\cup\{t_1,\dots,t_{j-1}\}\bigr)
 \ge M+(1-\alpha)(P-M)\ge\eta_0P,
\]
because $M\ge P/q$. Every run thus has $\eta_A\ge1-\alpha_A+\alpha_A/q$, and
Theorem~\ref{thm:batch} holds with $\max(\eta,\eta_0)$ in place of $\eta$.

\subsection{One construction for run and global parameters}

\begin{tightprop}[Sharpness for exact global parameters]\label{prop:global}
Let $q\ge2$, $l\ge1$, $k=ql$, $\gamma\in(0,1]$, $\alpha\in[0,1]$ and
$\eta\in[1-\alpha+\alpha/q,\,1]$. Let $a=1-(1-\alpha)/\eta$ and $z=1-a\gamma\eta/l$, and assume
$z^l\ge\eta$. Some monotone $F$ on $2k$ items with $F(\varnothing)=0$ has
best global parameters exactly $\gamma$, $\eta$ and $\alpha$, and some run on it attains
the finite bound of Theorem~\ref{thm:batch}.
\end{tightprop}

\begin{proof}
Let $\lambda=1-\alpha$ and $b=(q\eta-1)/(q-1)$. The condition $\eta\ge1-\alpha+\alpha/q$ is
$\lambda\le b$, and $\eta\le1$ gives $b\le\eta$. The ground set is $O\cup B_1\cup\dots\cup B_l$
with disjoint parts, $|O|=k$ and $|B_j|=q$. Let $w_j=\frac\gamma kz^{j-1}$. For a set $S$ let
$t=|S\cap O|$ and $m_j=|S\cap B_j|$. Let $H=0$ if $t=0$ and
$H=\frac\gamma k+(t-1)\frac{1-\gamma/k}{k-1}$ otherwise, let $d(0)=0$ and $d(m)=1+(m-1)b$ for
$m\ge1$, and let
\[
 L=\sum_jw_jm_j,\qquad B=\sum_jw_jd(m_j),\qquad C=B-\lambda L,\qquad
 F(S)=H+(1-H)B+\lambda HL=B+(1-C)H.
\]
The increments of $H$ do not decrease because $\gamma\le1$, $H=1$ at $t=k$ and $H\le t/k$. The
increments of $d$ are $1$ and then $b$, so $d(m)\le m$ and $d(m)/m\ge d(q)/q=\eta$ for $m\le q$.
Adding an item of $B_j$ raises $C$ by $w_j(v-\lambda)\ge0$, where $v=1$ if $S\cap B_j=\varnothing$
and $v=b$ otherwise. Since $\eta-\lambda=a\eta$, the geometric sum gives the value $1-z^{i-1}$ of
$C$ at $B_1\cup\dots\cup B_{i-1}$, so $C\le1-z^l$.

$F(O)=1$, and for $|S|\le k$ we have $B\le L\le\frac\gamma k(k-t)$ and $F(S)\le H+L\le1$, so $O$
is optimal. An item of $B_j$ gains $w_j[(1-H)v+\lambda H]$, which lies between $\lambda w_j$ and
$w_j$ and equals $w_j$ at $\varnothing$ and $\lambda w_j$ at $O$. An item of $O$ gains $(1-C)$
times an increment of $H$. Both factors are positive, $1-C$ does not increase and stays at least
$z^l\ge\eta\ge\lambda$, and the increment does not decrease. Hence $F$ is monotone and satisfies
Definition~\ref{def:alpha} with curvature exactly $\alpha$.

Let $T$ be disjoint from $S$, let $u$, $v'$ and $w$ be the gains of $H$, $B$ and $L$ from $S$ to
$S\cup T$, and let $P_H$ and $P_B$ be the sums of the gains of the single items of $T$ in $H$ and
in $B$. The shapes of $H$ and $d$ give $\gamma u\le P_H\le u$ and $\eta P_B\le v'\le P_B$. The
items of $T$ gain $P=(1-C)P_H+(1-H)P_B+\lambda Hw$ in total, and
$\rho_T(S)=(1-C')u+(1-H)v'+\lambda Hw$, where $C'$ is the value of $C$ at $S\cup T$. Since
$\eta(1-C)\le z^l\le1-C'\le1-C$, this gives $\gamma\rho_T(S)\le P$ and $\eta P\le\rho_T(S)$. At
$S=\varnothing$ the set $T=O$ gives equality in the first and $T=B_1$ in the second, so the
parameters are exactly $\gamma$ and $\eta$.

Before round $i$ of the run $B_1,\dots,B_{i-1}$ we have $H=0$ and $1-C=z^{i-1}$. Each item of $O$
and each item of $B_i$ gains $w_i$, and the items of later blocks gain at most $w_i$, so batch greedy with
ties broken against it chooses $B_i$. The run ends at
$F=q\eta\sum_jw_j=\frac1a(1-z^l)$ because $1-z=a\gamma\eta/l$ when $a>0$. At $a=0$ the weights are constant and the value is $\gamma\eta$.
\end{proof}

For example $q=2$, $\gamma=1$, $\eta=\frac45$ and $\alpha=\frac25$ satisfy the conditions for
every $l$, since $\lambda=b=\frac35$, $a=\frac14$ and $(1-\frac1{5l})^l\ge\frac45$. The run then
attains $0.76$, $0.748$ and $0.742$ of the optimum for $l=2$, $3$ and $4$. With $\alpha=1$ the
same family attains the finite bound of \ref{k:sakaue} whenever $(1-\gamma\eta/l)^l\ge\eta$.

\paragraph{Proof of tightness for run parameters.}
Drop the restriction $z^l\ge\eta$ in the same construction. We still have $0\le C\le1-z^l\le1$,
so all gains are nonnegative and $O$ remains optimal. The proof of $\gamma\rho_T(S)\le P$
only needs $1-C'\le1-C$ and nonnegativity. Equality at $S=\varnothing$, $T=O$ gives
$\gamma_A=\gamma$. The same block run is available, since the ties depend only on
$1-C=z^{i-1}$ before round $i$. Its first batch has positive singleton sum, and in every
round $P_i=qw_i$ and $R_i=q\eta w_i$. Thus $\eta_A=\eta$, regardless of the global ratio.
For (c) only block items matter. Each has round-start gain $w_i$ and gain at least
$\lambda w_i$ at every permitted extension. For $t\in B_1$, taking $U=O$ in the first round
attains $\lambda w_1$ within the cap, so $\alpha_A=\alpha$. This proves Proposition~\ref{prop:exact}. It makes no claim about the best constant in (e).

\paragraph{Numerical checks.} We minimized $F(A_l)$ with $F(O)=1$ under (a) to (c) in 504 groups with
$4\le k\le16$. We tested all overlap patterns except at $(k,q)=(12,2),(16,4)$, where we
tested disjoint runs only. Each minimum agrees within $5\cdot10^{-13}$ with the finite
formula at $\max(\eta,1-\alpha+\alpha/q)$.

We also tested 275 groups with (d) and (e), imposing (c) and (d) even at intermediate
bases within a batch. The five $(k,q)$ pairs were $(4,2),(6,2),(6,3),(8,2),(8,4)$.
For each we used the grid $\{0.6,0.8,1\}\times\{0,0.2,0.5\}\times\{0.8,1\}
\times\{0.8,0.9,1\}$ in $(\alpha,\beta,\gamma,\eta)$ and the interior example of
Appendix~\ref{app:joint}. With the constraints of Appendix~\ref{app:e3} we tested 223
groups (the same grid and example except for only three choices at $(8,2)$).
The joint bound matches the minimum within $10^{-9}$ in 122 and 96 groups, respectively,
and exceeds no minimum by more than $10^{-9}$. The baseline of Appendix~\ref{app:joint} matches 74 and 48. Full first-batch credit improves 121 and 100 bounds, respectively, by up to $1/8$. At $(1,0,1,0.8)$ with two rounds both
studies give $0.72$, against $0.64$ for each separate bound. In 200 further groups without
a curvature restriction Theorem~\ref{thm:two} matches five minima, all equal to one.

\subsection{Tightness of the joint guarantee}
\label{app:jointtight}

\begin{proof}[Proof of Proposition~\ref{prop:jointtight}]
Let $\lambda=1-\alpha$, $r=\eta$, $z=1-(r-\lambda)\gamma/l$ and $k=ql$. Assume
\[
 r\ge\lambda+(1-\lambda)/q,\qquad \gamma\ge\frac{k(1-\beta)}{k-\beta}.
\]
We prove attainment both for $\beta=0,\gamma=1$ and whenever $z^{l-1}\ge r$.
Set $w_0=1$, $w_{i+1}=\max(r,zw_i)$ and $p_i=\gamma w_i/k$. In the submodular case $w_i=\max(1-a y_i,r)$ by induction, including after $w_i$ reaches $r$. In the other case $w_i=z^i$ for $i<l$ and $w_i\ge r\ge x$, so the curvature line wins. Thus in both cases $y_{i+1}-y_i=qrp_i$.

Use $O$ and $l$ disjoint blocks of $q$ items as above, indexing blocks from zero. For $t$ optimal items and block counts $m_i$, use the same $H(t)$ and $d(m_i)$ as in the proof of Proposition~\ref{prop:global}. Put
\[
 u_i=\frac{w_i-w_{i+1}}{q(r-\lambda)},\qquad
 B=\sum_{i<l}p_i d(m_i),\quad C=\sum_{i<l}u_i[d(m_i)-\lambda m_i],\quad F=B+(1-C)H(t)
\]
with $u_i=0$ if $r=\lambda$. Since $1-z=(r-\lambda)\gamma/l$, we have $0\le u_i\le p_i$. The slope $b=(qr-1)/(q-1)$ of $d$ after the first item is at least $\lambda$, so $C$ increases to $1-w_l\le1-r$. In particular the last discount may vanish. This explains the exponent $l-1$.
Proposition~\ref{prop:global} keeps all $l$ discounts, so there $C$ reaches $1-z^l$ and the
proof needs $z^l\ge\eta$.

A block marginal is $(p_i-u_i H)v+u_i H\lambda$, where $v$ is the next increment of $d$. It is nonincreasing and lies between $\lambda p_i$ and $p_i$. An optimal marginal is $(1-C)\Delta H$. The first factor decreases within $[r,1]$. The second increases by a factor at most $(k-\gamma)/(\gamma(k-1))$, which by the floor on $\gamma$ is at most $1/(1-\beta)$ for $\beta<1$. Thus both curvature inequalities hold.

For disjoint $S,T$, first add the block items in $T$ at fixed $H$. Each block contributes a nonnegative combination of $d(m_i)$ and $m_i$, so the joint gain lies between $r$ times the sum of the starting gains and that sum. Now add the optimal items. Their joint gain is $(1-C')\Delta H$, where $C'$ includes the new blocks. For $H$ alone, $\gamma\Delta H\le P_H\le\Delta H$ by its two slopes. Since $r(1-C)\le1-C'\le1-C$, both ratios follow. The first block and $O$ witness equality in the ratio inequalities.

For $|S|\le k$ we have $F(S)\le t/k+(k-t)\gamma/k\le1=F(O)$. At the start of round $i+1$, $1-C=w_i$. Optimal items tie block $i$ at $p_i$ and later items have no larger gains. Selecting that block adds $qrp_i$, proving every prefix equality.
\end{proof}

\begin{proof}[Proof of Corollary~\ref{cor:subexact}]
If $r=\eta$, apply Theorem~\ref{cor:four} with $\gamma=1,\beta=0$. Starting at $y_0=0$, this gives $y_{i+1}=y_i+(r/l)\max\{1-a_r y_i,r\}$. Up to the switch $1-a_r y_i=z^i$. The subsequent gains are $r^2/l$. If $r>\eta$, only the batch ratio is raised. Here $z=1-\alpha/(ql)$ and $z^{l-1}\ge1-\alpha/q\ge r$ for $q\ge2$. Thus the curvature line suffices throughout, and Theorem~\ref{thm:batch} with batch ratio $r$ gives the same lower bound without changing the empty-base assumption. In both cases Proposition~\ref{prop:jointtight} with global ratio $r$ gives an attaining submodular function in the stated class.
\end{proof}

For $\alpha=1$ and $r=0.8$, the values at $l=2,4,8$ are $0.72,0.68,0.671$. Here $m/l$ tends to $-\log(r)/r$ since $z=1-r/l$. Thus the limit is $1-r+r^2+r\log r\approx0.661485$.

\paragraph{What the parameter floors mean.}
The constants specify inequalities, so the same function may satisfy stronger constants. The batch floor was proved above. For a set of $k$ additions, choose each item in turn as the first and bound all later gains by inverse curvature. Averaging these $k$ inequalities gives $k(1-\beta)\rho_T(S)\le(k-\beta)\sum_{j\in T}\rho_j(S)$. A violation of either floor forces the first gain above $h$ when $F(O)=1$. The induction in Appendix~\ref{app:joint} gives
\[
 E_i\ge (1-x/r_i)E_{i-1}+(1-q/K_i)e_i,\qquad r_i=l-i+1,
\]
so strict excess persists if $x<1$. Thus for a submodular class one obtains the exact minimum even with loose constants by taking $\gamma=1$, $\beta=0$ and raising $\eta$ to the batch floor if necessary.

If one requires best global constants, $O$ and the first batch already witness the ratios. For realizable parameters, $\alpha>0$ requires $\eta<1$ and $\beta>0$ requires $\gamma<1$. For positive $\alpha$, append an independent pair with singleton values $s,\epsilon s$ and joint value $s+(1-\alpha)\epsilon s$. For positive $\beta$, append another with singleton values $s,(1-\beta)\epsilon s$ and joint value $s+\epsilon s$. In each pair the smaller item witnesses the specified curvature and the opposite curvature is zero. Choose $0<\epsilon\le1$ sufficiently small that the two ratios, $(1+(1-\alpha)\epsilon)/(1+\epsilon)$ and $(1+(1-\beta)\epsilon)/(1+\epsilon)$, are at least $\eta$ and $\gamma$, respectively. Take $s$ below the last greedy threshold. The same run remains legal and its value forces optimality of $O$ by Theorem~\ref{cor:four}.

For $\alpha=\gamma=1$, $\beta=0$, $r=\eta$, two rounds and $2/3\le r<1$ the joint guarantee is $r(1+r)/2$.
Its differences from the separate bounds are $r(3r-2)/4$ and $r(1-r)/2$, respectively,
so both improvements are strict for $2/3<r<1$.

\subsection{When is the baseline sharp?}
\label{app:sharp}
We now ask whether the \emph{baseline} $\bar y_l$ of Appendix~\ref{app:joint} can be attained under the four global inequalities. This separates the effect of the first-batch correction from further slack. Assume $q,l\ge2$, $\beta>0$ and the two parameter floors above. If $x=1$ the objective is modular and the minimum is one. In that case the baseline is sharp exactly when $a=0$ under the present assumptions. Suppose $0<x<1$. As before let $z=1-ah$. For two rounds the baseline is sharp exactly when $z\ge\eta$. For arbitrarily many rounds we give an exact feasibility test.

\paragraph{Equality forces a disjoint prefix.}
Suppose $F(A_l)=\bar y_l$ with $F(O)=1$. By strict propagation, $F(A_i)=y_i=\bar y_i$ at every prefix. The curvature line then wins throughout the baseline, since a tie or loss after the initial step would give strict improvement. Hence $1-ay_i=z^i$ and $d_{i+1}=hz^i$. Each $e_i$ vanishes for $i<l$ because $K_i>q$, so all selected gains in those rounds equal $m_i$. In~\eqref{eq:joint2} the curvature estimate strictly overcompensates any previous overlap because $1-ay_{i-1}>(1-a)x$. This would force $E_i>0$. Thus the first $l-1$ batches miss $O$, $K_i=k$ throughout and even $e_l=0$. Equation~\eqref{eq:joint1} and the greedy comparison must be equalities. In particular, for $0\le i<l$,
\[
 F(A_i)=\bar y_i,\qquad F(A_i\cup O)=\bar y_i+z^i,\qquad
 \rho_o(A_i)=p_i=\gamma z^i/k\quad(o\in O).
\]
Applying the empty-base ratio to $Q_1\cup\{o\}$ cancels $F(Q_1)$ and gives $z\ge\eta$. Sufficiency for $l=2$ follows from the construction above. More generally put $D_i=\beta\sum_{j=1}^{i-1} z^j$ for $1\le i<l$. Crediting the first batch in full and the others by $1-\beta$ in the empty-base inequalities for $A_i\cup O$ and $A_i\cup\{o\}$ gives
\[
 z^i\ge x-hD_i,\qquad z^i\ge\eta-q\eta D_i .
\]

\paragraph{The remaining cases.} One linear feasibility problem with $(k+1)(q+1)^{l-1}$ variables,
one for each count vector on $O$ and the first $l-1$ batches, decides them, and infeasibility implies
a strict gap, since restriction to the union of a run and an optimum uses at most $2k$ items. The
problem, two three-round examples, one that attains the baseline outside the geometric condition and
one that is infeasible, and the checker that verifies all $531{,}441$ disjoint pairs of the first,
are\insupp{}. No proof in this paper uses them.

\subsection{The global minimum beyond equality}
\label{app:globalvalue}
For any $k=ql$ the minimum under Definitions~\ref{def:gamma} to~\ref{def:beta} is piecewise rational in the four parameters. Each retained term in the expression below bounds the minimum for its pattern from below.

\paragraph{Count tables.}
For $s\in\{0,\ldots,q\}^l$ split each batch $Q_i$ into its $s_i$ items in $O$ and its $q-s_i$ other items. The final class contains the $k-\sum_i s_i$ items of $O$ never chosen. Omit empty classes. With sizes $n_j$, use one coordinate for each nonzero count vector in $\prod_j\{0,\ldots,n_j\}$. Write $N$ for the dimension, $o$ and $g$ for the counts of $O$ and $A_l$, and $e_c$ for a coordinate vector, taking $e_0=0$. Form rows $R$ of the homogeneous inequalities $R f\ge0$ as follows. Use nonnegative increments and Definitions~\ref{def:gamma} to~\ref{def:beta}, written for count vectors, at every nested pair. At the counts of $A_{i-1}$ require each increment from a class in $Q_i$ to dominate every increment from a class outside $A_i$.

As in Appendix~\ref{app:e3}, restriction to $A_l\cup O$ and averaging within classes gives exactly these inequalities, and a table lifts by taking counts. Normalize only $f(o)=1$. We may omit optimality of $O$ when minimizing over patterns. Every actual optimum yields a normalized table. Conversely, the lifted run divided by its actual optimum has ratio at most $f(g)$. Each pattern has a modular feasible table with $f(g)=1$. On the sublevel $f(g)\le1$ all singletons have value at most one, so all coordinates lie in $[0,2k/\gamma]$ and the minimum exists.

\paragraph{Finite expression.}
For each choice $B$ of $N-1$ rows let $M_B$ have these rows as columns, with coordinate $o$ deleted. Let $D_B=\det M_B$ and $D_{Bi}$ its determinant after replacing column $i$ by $e_g$ with coordinate $o$ deleted. Keep choices with $D_B\ne0$ and $D_{Bi}D_B\ge0$ for all $i$. The exact worst case is
\[
 \min_s\ \max_{B\ {\rm kept}}\left\{\mathbf{1}_{g=o}
       -\sum_{i\in B} R_{io}\frac{D_{Bi}}{D_B}\right\}.
\]
Indeed the nonnegative multipliers $D_{Bi}/D_B$ give the corresponding lower bound by summing the inequalities. Conversely at a minimum, linear programming duality expresses the projected objective as a nonnegative combination of the projected tight rows. Remove dependent terms by subtracting a multiple of a linear dependence until a coefficient vanishes. Extend the remaining independent terms to a basis with zero weights, possible since the monotonicity rows telescope to every coordinate. Cramer's rule now gives a kept term attaining equality.

\paragraph{Eliminating the last batch.}
Write $V_*$ for the global minimum above and $r=\max\{\eta,1-\alpha+\alpha/q\}$. A shorter table uses $O$ and the first $l-1$ batches, with just the corresponding greedy comparisons. Let $\mu_i$ be the mean gain of $O\setminus A_{i-1}$ at $A_{i-1}$. For a prefix pattern $s$ let $P_s$ be the minimum of $F(A_{l-1})+qr\mu_l$ on these tables, normalized by $F(O)=1$.

\begin{tightprop}[Exact prefix formula]\label{prop:prefix}
\lean{Prefix.minimum_iff,Prefix.price_at_minimum,Prefix.fixed_pattern}\leanfile{PrefixMinimum,Bounds,Pattern}\leanok
For every $q,l\ge1$,
\[
 V_*=\min_{s\in\{0,\ldots,q\}^{l-1}} P_s .
\]
At every global minimizing table each earlier selected gain is at least $\mu_l$. The minimum for an individual pattern need not have this property.
\end{tightprop}
\begin{proof}
The top $q$ gains average at least $\mu_l$ since at least $q$ comparator items remain. The batch floor therefore bounds the last gain below by $qr\mu_l$. Restriction and averaging give $\min_s P_s\le V_*$. The compactness argument above also applies here.

Put $a_i=R_i/(qr)$ for $i<l$, $a_l=\mu_l$, $n_i=l-i+1$ and $C_i=\sum_{t=i}^l a_t/n_i$. Let $m_i$ be the smallest selected gain and $K_i=|O\setminus A_{i-1}|$ for $i<l$. Since $qa_i\ge P_i\ge qm_i$ and every unselected item has gain at most $m_i$, the total excess of the remaining comparator items above $m_i$ is at most $q(a_i-m_i)$. In particular,
\[
 \mu_i\le m_i+\frac{q}{K_i}(a_i-m_i)\le m_i+\frac{a_i-m_i}{n_i},
 \qquad K_i\ge qn_i.
\]
This accounts for selected comparator items even when their gains are unequal.

Let $j$ be the first $i<l$ with $m_i<C_{i+1}$, taking $j=l$ if no such $i$ exists. For $i<j$, $a_i\ge m_i\ge C_{i+1}$, so $C_i\ge C_{i+1}$ and $m_i\ge C_j$. If $j<l$ the displayed inequality gives $\mu_j<C_j$. Otherwise $\mu_j=C_j$.

Restrict the function to $A_{j-1}\cup O$ and average over all permutations of $O\setminus A_{j-1}$. These items were all unselected through round $j-1$. The averaging preserves the earlier choices and prefix values and gives every remaining item gain $\mu_j$ at the cut. Append $n_j$ independent blocks of $q$ new items at price $\mu_j$. At count $v\ge1$ each has value $\mu_j[1+(v-1)(qr-1)/(q-1)]$ for $q>1$, or $\mu_j$ for $q=1$, and zero at count zero. The slopes and the batch floor give the four global bounds as in Appendix~\ref{app:jointtight}. Independent sums preserve them. The new items cannot displace earlier choices and tie the remaining comparator items thereafter. The run earns
\[
 qr\left(\sum_{i<j} a_i+n_j\mu_j\right)\le qr\sum_{i=1}^l a_i ,
\]
strictly if $j<l$. The actual optimum is at least one. This proves the reverse inequality and excludes a strict cut at a global minimizer.
\end{proof}
For the fixed-pattern caveat, take $q=1$, $l=2$ and two comparator items with singleton
values $1/3$ and joint value $1$. These satisfy $\alpha=0$, $\beta=1/2$, $\gamma=2/3$
and $\eta=1$. If the first choice belongs to $O$, the prefix objective is always $F(O)=1$.
Here the first gain is $1/3$ and the remaining price is $2/3$.

For a disjoint prefix the table needs only $(k+1)(q+1)^{l-1}$ entries including the empty set. Proposition~\ref{prop:triples} avoids this growth on a parameter region.

\paragraph{Ordinary greedy.}\phantomsection\label{app:q1}
For $q=1$ we solve the $2^{k-1}$ prefix programs of Proposition~\ref{prop:prefix} for submodular
objectives ($\gamma=1$, $\beta=0$) with unrestricted curvature ($\alpha=1$) and a global
supermodularity ratio $\eta$. We use the interior-point method of HiGHS with crossover. At $k=8$
the largest program has $1{,}152$ variables and $492{,}809$ inequalities. Table~\ref{tab:q1} lists
the minima. Each occurs at the prefix that chooses no item of $O$. For $k\le6$ the minimum over
the $2^k$ full patterns agrees with it, and so does a dual simplex solution, to $10^{-6}$. At $k=8$ and
$\eta=0.8$ a dual simplex solution of the minimizing program agrees to $10^{-9}$.
These minima are numerical solutions, not exact rational values.
Every minimum except the one at $k=4$, $\eta=0.7$ lies below $\eta$, the guarantee of one
round of top-$k$ selection. The larger of $B_k$ and Theorem~\ref{cor:four} stays $0.03$ to $0.11$ below the
minimum, so a sharp guarantee for greedy with a global $\eta$ remains open.

\begin{table}[h]
\caption{Exact global minimum of $F(A_k)/F(O)$ for greedy ($q=1$) over submodular objectives with
global supermodularity ratio at least $\eta$, against Theorem~\ref{cor:four} with the same $\eta$,
$B_k=1-(1-1/k)^k$ and Theorem~\ref{thm:two} ($\eta^2$).}
\label{tab:q1}
\vskip 0.1in
\centering\small
\begin{tabular}{@{}ccccccc@{}}
\toprule
$k$ & $\eta$ & minimum & Thm.~\ref{cor:four} & $B_k$ & $\eta^2$\\
\midrule
4 & 0.7 & 0.7149 & 0.5644 & 0.6836 & 0.49\\
4 & 0.8 & 0.7889 & 0.6800 & 0.6836 & 0.64\\
4 & 0.9 & 0.8911 & 0.8325 & 0.6836 & 0.81\\
6 & 0.7 & 0.6975 & 0.5558 & 0.6651 & 0.49\\
6 & 0.8 & 0.7775 & 0.6756 & 0.6651 & 0.64\\
6 & 0.9 & 0.8801 & 0.8250 & 0.6651 & 0.81\\
8 & 0.7 & 0.6897 & 0.5517 & 0.6564 & 0.49\\
8 & 0.8 & 0.7695 & 0.6710 & 0.6564 & 0.64\\
8 & 0.9 & 0.8747 & 0.8213 & 0.6564 & 0.81\\
\bottomrule
\end{tabular}
\end{table}

\paragraph{Examples with $q=2$.}
\supptables{} No proof uses these examples. For the infeasible example of Appendix~\ref{app:sharp}, with three rounds and $(\alpha,\beta,\gamma,\eta)=(3/5,7/20,19/20,17/20)$, the true minimum is $55855229584709/79186586400000\approx0.705362$, compared with $0.697897$ from Theorem~\ref{cor:four}. For the four-round example of Appendix~\ref{app:joint} it is $0.674652$ to six decimals, compared with $0.662821$. These use all increment sizes, unlike the grid of Appendix~\ref{app:e3}.

Overlap can be necessary. Take $l=2$ and $(\alpha,\beta,\gamma,\eta)=(1,1,49/50,47/50)$. The minimum is $59033235149/66512662500$ and occurs with $s=(1,0)$. To see why $s_1=0$ fails, put $p=\gamma/4$, let $S$ be the first batch singleton sum and put $\delta=F(Q_1)-\eta S$. Then $S\ge2p$. Applying the empty-base inequality to $Q_1\cup\{o\}$ and averaging over $o\in O$ gives $m\ge\eta p-\delta$. Applying it to $Q_1\cup O$ and then using $\gamma$ at $Q_1$ gives $m\ge\gamma(\eta p-\delta/4)$. Thus
\[
 F(A_2)\ge 2\eta p+\delta+2\eta\max\{\eta p-\delta,\gamma(\eta p-\delta/4)\}.
\]
The minimum over $\delta\ge0$ is at the crossing and equals $33529377/37750000$, strictly larger than the attained fraction.

\subsection{An exact region from three interacting batches}
\label{app:triples}

Keep the global inequalities and the convention that the four parameters are bounds. Put $\lambda=1-\alpha$. For $k=ql\ge2$ write
\[
 G=\max\left\{\gamma,\frac{k(1-\beta)}{k-\beta}\right\},\qquad
 r=\max\{\eta,\lambda+(1-\lambda)/q\},\qquad
 \delta=r-\lambda,\qquad z=1-G\delta/l .
\]
\begin{tightprop}[Exact global minimum on a uniform region]\label{prop:triples}
\lean{Triples.geometric_lower,Triples.uniform_minimum,Triples.sharp_endpoint}\leanfile{Value,UniformRegion,Endpoint}\leanok
For all $q\ge2$ and $l\ge1$, suppose
\[
 0\le\alpha\le3/5,\qquad 1/3\le\beta\le1,\qquad
 0<\gamma\le4/5,\qquad 0<\eta\le29/35.
\]
Then the minimum is
\begin{equation}\label{eq:triplevalue}
 V_*=\frac{Gr}{l}\sum_{i=0}^{l-1}z^i
 =\begin{cases}r(1-z^l)/\delta & \delta>0,\\ Gr&\delta=0.\end{cases}
\end{equation}
The same formula holds for $q=1$, $k\ge2$ if also $\beta\ge7/20$ or $\eta\le413/500$. The upper endpoint $29/35$ cannot be increased uniformly for $q\ge2$ with the other intervals fixed.
\end{tightprop}

For example, $q=2$, $l=100$ and $(\alpha,\beta,\gamma,\eta)=(3/5,7/20,4/5,29/35)$ give $V_*=0.561978\ldots$. Here $z^{99}<\eta$, outside the geometric condition in Proposition~\ref{prop:jointtight}. We give a computer-assisted proof using fixed rational arrays of at most 27 entries each. Only the proof of attainment needs these arrays.

\paragraph{Lower bound and sharp endpoint.}
The inverse-curvature floor of Appendix~\ref{app:jointtight} gives $G$ for increments of size at most $k$. The batch floor gives $r$ on every selected batch. Applying Theorem~\ref{thm:batch} with these run bounds proves the lower bound. We have $G\le4/5$ since $k\ge2$. One round is immediate by the independent block construction and the comparator function below.

For sharpness fix $q\ge2$, $l=2$, $\alpha=3/5$, $\gamma=4/5$, $\beta=7/20$ and $\eta>29/35$. Now $r=\eta$, $G=\gamma$. Let $x=Gr$, $u=|Q_1\cap O|$, $v=qr m_1$, $e=R_1-v$ and $F(O)=1$. The selected excess bound in Proposition~\ref{prop:prefix} gives $2v+e\ge x$. Crediting the first batch outside $O$ by curvature gives
\[
 F(A_2)\ge e+v+\frac{xq}{2q-u}
 \left[1-e-\left(1-\frac{\lambda}{r}(1-u/q)\right)v\right].
\]
Both coefficients of $e,v$ are positive and twice the former strictly exceeds the latter, since $xq[1+(\lambda/r)(1-u/q)]<2q-u$. Thus the minimum requires $e=0$ and $v=x/2$. After substitution the bound increases strictly with $u$ because $z>G\lambda$. At $u=0$ it equals~\eqref{eq:triplevalue}. Equality therefore requires disjointness and $F(Q_1)=\eta q m_1$. Applying the empty-base ratio to $Q_1\cup\{o\}$ for each $o\in O$ gives $\rho_o(Q_1)\ge\eta\rho_o(\varnothing)$. Their initial average is at least $m_1$, so equality requires $z\ge\eta$, equivalent to $\eta\le29/35$.

\paragraph{Attainment.} The matching construction places at most three ordered blocks of size
$\min(q,2)$ next to $k$ comparator items whose slopes meet the inverse-curvature bound, and repeating
the middle block carries it to any number of rounds. Two rational arrays of at most 27 entries hold
the block values, so the four tests are exact. The construction, the arrays and the checker
are\insupp{}, and the Lean development proves the same statement.

\subsection{Necessary interaction order}
\label{app:orders}

An order-$j$ term uses at most $j$ block counts and any dependence on $t$. At four rounds the prefix has only three batches. At five rounds three-way terms no longer suffice.

\begin{tightprop}[Necessary interaction order]\label{prop:orders}
\lean{Interaction.optimum4,Interaction.minimum4,Interaction.optimum5,Interaction.minimum5}\leanfile{ExactOrders}\leanok
Take $q=1$ and $(\alpha,\beta,\gamma,\eta)=(19/20,1/2,4/5,17/20)$. Every attaining run has a disjoint prefix of length $m=l-1$ for $l=5,6$. Its averaged prefix table cannot be a sum of terms of order at most $m-1$.
\end{tightprop}
\begin{proof}
The bounds below round the rational data in the Lean files \texttt{Order4} and \texttt{Order5}, where the kernel checks them.
\[
\begin{array}{c|ccc}
l& V_* &\text{Lower bound at order }\le l-2 &\text{Lower bound with prefix overlap}\\ \hline
5&0.603779819342&0.603883617699&0.610751102976\\
6&0.594637441540&0.594659181880&0.598516145209
\end{array}
\]
To bound overlapping prefixes, fix the indicators $s_i$ of membership in $O$, taking $s_l=0$ since the last overlap does not affect the calculation. Start with $K=k$ and $L=1$. For payment $a$ in the current round, the residual comparison from Theorem~\ref{thm:batch} gives
\[
 a\ge \gamma L/K,\qquad
 L'=L-[1-(1-\alpha)(1-s_i)]a,\qquad K'=K-s_i .
\]
Here $L$ tracks the value of $O$ plus the curvature credit on selected outsiders, less the cost so far. Taking equality in the payment gives a lower bound on the total cost. Indeed with $b$ rounds remaining the continuation for $L\ge0$ is bounded below by $wL$ for some $0\le w\le b/K$, and the same inequality holds trivially at negative $L$. Induct from $w=0$ for no rounds. If the next coefficient is $w'\le(b-1)/(K-s_i)\le1$, the coefficient of $a$ in $a+w'L'$ is nonnegative. Substituting $\gamma L/K$ gives a new coefficient at most
$1/K+(1-s_i/K)w'\le b/K$.
Enumerating the $2^m-1$ nonzero prefixes gives the last column.

For a disjoint prefix put $D_t=\sum_{x\in\{0,1\}^m}(-1)^{m-\sum_i x_i}F(t,x)$.
Each term omitting a coordinate cancels in pairs. For the first column, the rational data give a feasible prefix, a legal last extension and a matching nonnegative combination of the count rows. For the second column add $D_t\ge0$ and $-D_t\ge0$ for every $t$ and use the supplied second combination. With $F(O)=1$, summing the weighted rows gives the stated lower bound. The two combinations use $85$ and $83$ rows at five rounds, and $202$ and $212$ at six rounds. The Lean kernel checks feasibility, the signs and every coefficient in exact arithmetic (files \texttt{Order4} and \texttt{Order5}). Both restricted lower bounds strictly exceed the attained values.
\end{proof}

A compact formula for the unrestricted value remains open.

\par\ifdim\dimexpr\pagegoal-\pagetotal\relax<0.4\textheight\clearpage\fi
{\small\leanmap}

\section{The Two Curvatures Alone}
\label{app:schedule}

This appendix proves Theorem~\ref{thm:schedule}, compares schedules of batch sizes, shows a limit
for algorithms that see only the gains at their current set and bounds both curvatures before the
run when labels share an error. Lean checks the proof of
Theorem~\ref{thm:schedule} and the best schedule (Table~\ref{tab:leanmap}). The other statements of this
appendix are not part of the formalization.

\subsection{Proof of Theorem~\ref{thm:schedule}}

Let $\lambda=1-\alpha$, $z=1-\alpha\gamma/k$ and
\[
 G=\frac\gamma k\sum_{i=1}^lz^{i-1}(\alpha+\lambda q_i),
\]
and read $0^0=1$. In round $i$ batch greedy adds a set $Q_i$ of $q_i$ items with the largest gains
at $A_{i-1}$ and breaks ties arbitrarily. By monotonicity we may take $|O|=k$.

\renewcommand{\thelemma}{F.\arabic{lemma}}
\renewcommand{\theHlemma}{F.\arabic{lemma}}
\setcounter{lemma}{0}

We first bound $\gamma$. Let $T=\{t_1,\dots,t_K\}$ be disjoint from $S$ with $1\le K\le k$.
Definition~\ref{def:beta} bounds every gain after the first in \eqref{eq:tele}, so
$\rho_T(S)\le\rho_{t_1}(S)+\frac1{1-\beta}\sum_{j\ge2}\rho_{t_j}(S)$. Averaging over the choice of
the first item gives
\[
 \rho_T(S)\le\frac{K-\beta}{K(1-\beta)}\sum_{t\in T}\rho_t(S).
\]
Since $K(1-\beta)/(K-\beta)$ does not increase in $K$, we get
$\gamma\rho_T(S)\le\sum_{t\in T}\rho_t(S)$ whenever $|T|\le k$. Also $0<\gamma\le1$.

Next we bound the gain of one batch. Let $P_i$ and $R_i$ be as in Section~\ref{sec:setting} and let $M_i$ be the
largest gain in $Q_i$ at $A_{i-1}$. Adding this item first and the others one by one gives
$R_i\ge M_i+\lambda(P_i-M_i)=\alpha M_i+\lambda P_i$.

A run may choose items of $O$. Let $s_i=|Q_i\cap O|$, $K_i=|O\setminus A_{i-1}|$ and
$n_i=\sum_{r\ge i}q_r$ with $n_{l+1}=0$. Then $K_i\ge k-\sum_{r<i}q_r=n_i$. Split $P_i=\Pin_i+\Pout_i$
into the round-start gains of $Q_i\cap O$ and of $Q_i\setminus O$, and let
\[
 D_i=F(O)+\lambda\sum_{j<i}\Pout_j-F(A_{i-1}),\qquad D_1=F(O),\qquad
 D_{i+1}=D_i-R_i+\lambda\Pout_i .
\]
Add the items of $A_{i-1}\setminus O$ to $O$ round by round. An item $t\in Q_j\setminus O$ is added to
a set that contains $O\cup A_{j-1}$ but not $t$, so its gain is at least $\lambda\rho_t(A_{j-1})$.
Hence $F(A_{i-1}\cup O)\ge F(O)+\lambda\sum_{j<i}\Pout_j$ and
$D_i\le\rho_{O\setminus A_{i-1}}(A_{i-1})$. Let $m_i=\min_{t\in Q_i}\rho_t(A_{i-1})$. An item outside
$Q_i$ gains at most $m_i$, so
\begin{equation}
\label{eq:schedgap}
 \gamma D_i\le\Pin_i+(K_i-s_i)m_i\quad\text{if }K_i\ge1,\qquad D_i\le0\quad\text{if }K_i=0.
\end{equation}

The induction uses the following coefficients. Let $g_{l+1}(K)=0$ for $K\ge0$. For $i\le l$ and integers $K\ge n_i$ let
\[
 g_i(K)=\frac\gamma K\sum_{r=i}^l\Bigl(1-\frac{\alpha\gamma}K\Bigr)^{r-i}(\alpha+\lambda q_r)
 =\frac\gamma K(\alpha+\lambda q_i)+\Bigl(1-\frac{\alpha\gamma}K\Bigr)g_{i+1}(K).
\]
Then $g_1(k)=G$. Every $q_r\ge1$, so
\begin{equation}
\label{eq:schedrange}
 0\le g_i(K)\le\frac\gamma K\bigl(\alpha(l-i+1)+\lambda n_i\bigr)\le\frac{\gamma n_i}K\le1 .
\end{equation}

\begin{lemma}
\label{lem:schedscalar}
For $x\in[0,1]$, integers $L\ge1$ and $s\ge1$, and $0\le j\le L-1$,
\[
 \Bigl[1+\frac{x(s-1)}L\Bigr]\Bigl(1-\frac xL\Bigr)^j\ge\Bigl(1-\frac x{L+s}\Bigr)^{j+1}.
\]
\end{lemma}

\begin{proof}
For $x=L=1$ we have $j=0$ and the left side is $s\ge1$. Otherwise both sides are positive, and
their quotient does not increase in $j$ because $1-\frac xL\le1-\frac x{L+s}$. So take $j=L-1$.
Treat $s\ge1$ as real. The logarithmic derivatives in $s$ of the two sides are
$\frac x{L+x(s-1)}$ and $\frac{Lx}{(L+s)(L+s-x)}$, and
\[
 (L+s)(L+s-x)-L\bigl(L+x(s-1)\bigr)=Ls(2-x)+s(s-x)\ge0 .
\]
So the quotient does not decrease in $s$, and it suffices to take $s=1$, which is
$(1-\frac xL)^{L-1}\ge(1-\frac x{L+1})^L$. Let $u(y)=y\ln(1-\frac x{y+1})$ for real $y\ge0$, with
$x<1$ if $y=0$, and let $\vartheta=\frac x{y+1}$. For $x>0$ we have
$\frac y{y+1}=1-\frac\vartheta x\le1-\vartheta$, so
$u'(y)=\ln(1-\vartheta)+\frac y{y+1}\cdot\frac\vartheta{1-\vartheta}\le\ln(1-\vartheta)+\vartheta\le0$.
Hence $u(L)\le u(L-1)$. The case $x=0$ is trivial.
\end{proof}

\begin{lemma}
\label{lem:schedstep}
Let $i\le l$, $K\ge n_i$ and $0\le s\le q_i$. Then
$\bigl(\frac K\gamma-\alpha-\lambda s\bigr)g_{i+1}(K-s)\ge\bigl(\frac K\gamma-\alpha\bigr)g_{i+1}(K)$.
\end{lemma}

\begin{proof}
For $s=0$ or $i=l$ both sides agree. Let $s\ge1$, $i<l$, $L=K-s\ge n_{i+1}\ge1$ and $x=\alpha\gamma$. Both
sums have the weights $v_j=\alpha+\lambda q_{i+1+j}\ge0$ for $0\le j\le l-i-1\le n_{i+1}-1\le L-1$. We have
\[
 \frac\gamma L\Bigl(\frac K\gamma-\alpha-\lambda s\Bigr)=1+\frac{s(1-\gamma)+\alpha\gamma(s-1)}L
 \ge1+\frac{x(s-1)}L,\qquad
 \frac\gamma K\Bigl(\frac K\gamma-\alpha\Bigr)=1-\frac x{L+s}.
\]
So the coefficient of $v_j$ is at least $[1+\frac{x(s-1)}L](1-\frac xL)^j$ on the left and equals
$(1-\frac x{L+s})^{j+1}$ on the right. Apply Lemma~\ref{lem:schedscalar}.
\end{proof}

\begin{proof}[Proof of the lower bound]
We show $\sum_{r=i}^lR_r\ge\max(0,D_i)\,g_i(K_i)$ by backward induction on $i$. For $i=l+1$ both sides
are zero, and for $D_i\le0$ the claim is monotonicity. Let $i\le l$ and $D_i>0$, so $K_i\ge1$, and
drop the index $i$. Let $g=g_i(K)$ and $g'=g_{i+1}(K-s)$, which is defined since
$K-s\ge n_i-q_i=n_{i+1}$. By \eqref{eq:schedrange} we have $0\le g'\le1$. The claim for $i+1$ and the
bound on one batch give
\[
 \sum_{r\ge i}R_r\ge R+g'(D-R+\lambda\Pout)\ge g'D+(1-g')(\alpha M+\lambda\Pin)+\lambda\Pout .
\]
If $g\le g'$ this is at least $gD$. Let $g>g'$ and $h=\Pin-sm\ge0$. Then $\Pout\ge(q-s)m$, $M\ge m$, and
$M\ge m+h/s$ if $s\ge1$, because $M$ is at least the average gain in $Q\cap O$. By \eqref{eq:schedgap}
$D\le(Km+h)/\gamma$. We insert this in $(g-g')D$ and compare the coefficients of $m$ and of $h$. It
suffices that
\begin{align}
 (1-g')(\alpha+\lambda s)+\lambda(q-s)&\ge\frac K\gamma(g-g'),\label{eq:schedm}\\
 (1-g')(\alpha+\lambda s)&\ge\frac s\gamma(g-g')\quad\text{if }s\ge1.\label{eq:schedh}
\end{align}
Since $\frac K\gamma g=\alpha+\lambda q+(\frac K\gamma-\alpha)g_{i+1}(K)$, \eqref{eq:schedm} is
Lemma~\ref{lem:schedstep}. By \eqref{eq:schedm}, \eqref{eq:schedh} follows from
$(K-s)(1-g')(\alpha+\lambda s)\ge\lambda s(q-s)$. If $K=s$ then $s=q$ and both sides are zero.
Otherwise \eqref{eq:schedrange} gives $(K-s)g'\le n_{i+1}$, so
$(K-s)(1-g')\ge K-s-n_{i+1}\ge q-s$, and $\alpha+\lambda s\ge\lambda s$.

At $i=1$ we have $K_1=k$ and $D_1=F(O)$, so $F(A_l)\ge G\,F(O)$.
\end{proof}

The proof uses the two curvatures only at sets $U$ with at most $2k-1$ items. Any
$\gamma_0\in[\gamma,1]$ that satisfies Definition~\ref{def:gamma} at the sets $A_{i-1}$ for
$|T|\le k$ can replace $\gamma$ in $z$ and $G$.

\begin{proof}[Proof that the bound is attained]
Let $w_j=\frac\gamma kz^{j-1}$. The ground set is the disjoint union of $O$ with $|O|=k$ and blocks
$B_1,\dots,B_l$ with $|B_j|=q_j$. For a set $S$ let $t=|S\cap O|$ and $e_j=|S\cap B_j|$. As in
Proposition~\ref{prop:global} let $H(0)=0$ and $H(t)=\frac\gamma k+(t-1)\frac{1-\gamma/k}{k-1}$ for
$t\ge1$, where $\gamma=1$ and $H(1)=1$ if $k=1$. Let $d(0)=0$, $d(e)=1+(e-1)\lambda$ for $e\ge1$ and
\[
 E(S)=\sum_jw_jd(e_j),\qquad C(S)=\alpha\sum_{j:\,e_j\ge1}w_j,\qquad F=E+(1-C)H(t).
\]
The increments of $H$ are $\frac\gamma k$ and then $\frac{1-\gamma/k}{k-1}\ge\frac\gamma k$, so
$H(k)=1$ and $H(t)\le t/k$. Also
$0\le C\le\alpha\sum_jw_j=1-z^l\le\alpha\gamma l/k\le\alpha$. An item of $O$ gains $1-C$ times an increment
of $H$. The first item of $B_j$ gains $w_j(1-\alpha H)$ and a later one gains $\lambda w_j$. So $F$ is
monotone.

The gain of an item of $B_j$ does not increase when the set grows and lies in $[\lambda w_j,w_j]$, so
it satisfies Definitions~\ref{def:alpha} and~\ref{def:beta}. For an item of $O$ the increment of $H$
does not decrease and $1-C\in[\lambda,1]$, which gives Definition~\ref{def:alpha}. For $k\ge2$ the
ratio of two increments is at least $\frac{\gamma(k-1)}{k-\gamma}=1-\beta$, because
$k-\gamma=\frac{k(k-1)}{k-\beta}$, and $1-C$ does not increase, which gives Definition~\ref{def:beta}.
For $k\ge2$ no smaller constants are valid. An item of $B_1$ gains $w_1$ at $\varnothing$ and
$\lambda w_1$ at $O$, and an item $o\in O$ gains $\frac\gamma k$ at $\varnothing$ and
$\frac{1-\gamma/k}{k-1}$ at $O\setminus\{o\}$.

We have $F(O)=1$. Let $|S|\le k$ and $W=\sum_jw_je_j\le\frac\gamma k(k-t)$. Then $E\le W$ and
$C=E-\lambda W$, so $F(S)=H+(1-H)E+\lambda HW\le H+W\le1$, and $O$ is optimal. Before round $i$ let
the chosen set be $B_1\cup\dots\cup B_{i-1}$. Then $t=0$ and $1-C=z^{i-1}$. Every item of $O$ and of
$B_i$ gains $w_i$, and the items of later blocks gain at most $w_i$. So batch greedy may choose $B_i$, and the
run ends at $\sum_iw_id(q_i)=\sum_iw_i(\alpha+\lambda q_i)=G$.
\end{proof}

The instance can be small. Take $k=4$, two batches of two, $\beta=0$ and $\alpha=\frac12$,
where the bound is $0.7031$. The ground set is four optimal items worth $\frac14$ each and two
blocks of two items, of weight $0.25$ and $0.21875$. An item of a block is worth its weight, a
second item of the same block adds half of it, and taking a block of weight $w$ scales the gains
of the optimal items by $1-\alpha w$, so batch greedy may take the two blocks and stop at
$0.7031$.

\subsection{Schedules and the number of rounds}
\label{app:rounds}

We first prove Corollary~\ref{cor:split}. Write
$\lambda=1-\alpha$ and $z=1-\frac{\alpha\gamma}k$, so that the guarantee of
Theorem~\ref{thm:schedule} is $B(q_1,\dots,q_l)=\frac\gamma k\sum_iz^{i-1}(\alpha+\lambda q_i)$.
Replace $q_i$ by $q'$ and $q''$ with $q'+q''=q_i$ and $q',q''\ge1$, and let
$T=\frac\gamma k\sum_{r>i}z^{r-i-1}(\alpha+\lambda q_r)$ be the weight the later rounds carry,
seen from their own start. Every $q_r\ge1$ gives $\alpha+\lambda q_r\le q_r$, so with $z\le1$ and
$\gamma\le1$,
\[
 T\le\frac\gamma k\sum_{r>i}q_r\le\gamma\Bigl(1-\frac{q_i}k\Bigr)\le1-\frac{\gamma q_i}k .
\]
Subtracting the two sums and using $1-z=\frac{\alpha\gamma}k$,
\[
 B(\text{split})-B=z^{i-1}\frac{\alpha\gamma}k\Bigl[z(1-T)-\lambda\frac\gamma kq''\Bigr].
\]
Since $\gamma\le k$ we have $z\ge\lambda$, so
$z(1-T)\ge\lambda\frac{\gamma q_i}k\ge\lambda\frac\gamma kq''$, and the bracket is
nonnegative. Hence splitting a batch never lowers the guarantee, and the guarantee of any
schedule is at least that of any schedule it refines. The earlier bounds have no such property.
We enumerated every composition of $k$, every way of splitting one of its batches in two and
every $\alpha$ from $0.02$ to $0.98$ in steps of $0.02$, at $\beta=0$. At $k=6$ this gives 3{,}920
splits, of which the product bound with the batch floor falls on 1{,}154 and the direct extension
on 33, and at $k=10$ it gives 112{,}896 splits, of which they fall on 24{,}150 and 705. The
largest drop is $0.240$ for the product bound at both sizes, and $0.005$ and $0.015$ for the
direct extension. Theorem~\ref{thm:schedule} falls on none of them. The direct extension
therefore fails rarely at small $k$, and its clear failures are at larger ones: at $k=50$ and
$\alpha=0.3$ it runs $0.706$, $0.674$, $0.669$, $0.687$, $0.754$ and $0.866$ for
$l=1,2,5,10,25,50$ equal rounds, and splitting the single round of $50$ into two rounds of $25$
already drops it from $0.706$ to $0.674$.

For equal batches the guarantee is $\frac{q(1-\alpha)+\alpha}\alpha\bigl[1-(1-\frac{\alpha\gamma}k)^l\bigr]$,
where $\alpha=0$ means the limit $\gamma$, also in \eqref{eq:front}. For $q\ge2$ this value also follows from
earlier results with $\eta=1-\alpha+\alpha/q$. Theorem~\ref{thm:batch} uses $\eta$ only on batches, where
this value is valid (Appendix~\ref{app:batchfloor}), and gives the guarantee since $a\eta=\alpha/q$. For
equality let $z=1-\frac{\alpha\gamma}k$. Then $z^{l-1}\ge1-\frac{(l-1)\alpha}k\ge\eta\ge\gamma\eta$. In
Theorem~\ref{cor:four} we have $1-ay_i=z^i$ as long as the first term of the maximum is the larger one, and
$z^i\ge\gamma\eta$ keeps it the larger one in every round $i<l$. So $y_l$ is the bound of
Theorem~\ref{thm:batch}, and Proposition~\ref{prop:jointtight} attains it. Theorem~\ref{thm:schedule} adds
unequal batches and greedy with $\beta>0$.

The guarantee is linear in the batch sizes, and the weight $z^{i-1}$ of $q_i$ does not increase in
$i$. Moving an item from a later round to the first one therefore never lowers it. So among all
schedules with $l$ rounds the largest guarantee belongs to one batch of $k-l+1$ items followed by
$l-1$ single items. It is
\begin{equation}
\label{eq:front}
 \gamma(1-\alpha)\Bigl(1-\frac lk\Bigr)+\frac1\alpha\Bigl[1-\Bigl(1-\frac{\alpha\gamma}k\Bigr)^l\Bigr].
\end{equation}

Table~\ref{tab:rounds} shows when fewer than $k$ rounds reach a fixed target. One round reaches $0.7$ for
$c\le0.306$ and greedy for $c\le0.773$. In between more rounds are needed. Equal batches of two or more
items then suffice only for $c\le0.445$, and front-loaded schedules with fewer than 50 rounds only for
$c\le0.758$. The 12 active learning settings of Appendix~\ref{app:apriori} have $\sigma^2\le10$ and
$c\ge0.794$. In further runs on the same four datasets with eight noise variances from $0.3$ to
$1{,}000$, equal batches reach $0.7$ in fewer than 50 rounds in 9 of 32 settings, all with
$\sigma^2\ge100$, and the front-loaded schedule in the same 9. At a target of $0.8$ the counts are 5
and 6, so the schedule matters more as the target rises. The effect of the batch size on the guarantee is largest at high curvature. At
$c=0.9$ the guarantee is $0.118$ for one round and $0.663$ for greedy, and at $c=0.3$ it is $0.706$ and
$0.866$.

\begin{table}[h]
\caption{The largest total curvature $c$ for which the exact worst case reaches a target at $k=50$ and
$\beta=0$. The front-loaded schedule has one batch of $51-l$ items and then single items.}
\label{tab:rounds}
\vskip 0.1in
\centering\small
\begin{tabular}{@{}llcccccc@{}}
\toprule
 & & \multicolumn{6}{c}{rounds $l$}\\
target & schedule & 1 & 2 & 5 & 10 & 25 & 50\\
\midrule
$0.7$ & equal batches & 0.306 & 0.310 & 0.323 & 0.347 & 0.445 & 0.773\\
$0.7$ & front-loaded & 0.306 & 0.312 & 0.332 & 0.367 & 0.491 & 0.773\\
$0.8$ & equal batches & 0.204 & 0.207 & 0.215 & 0.229 & 0.287 & 0.472\\
$0.8$ & front-loaded & 0.204 & 0.208 & 0.221 & 0.245 & 0.326 & 0.472\\
\bottomrule
\end{tabular}
\end{table}

The front-loaded schedule improves the guarantee and usually not the result. It spends most of the
budget before it has seen any gain beyond the first round. We ran both schedules at $k=50$ with 25, 10, 5 and 2 rounds. Over all 660 pairs of runs the front-loaded
schedule was better in 58 and worse in 518. In A-optimal design it was worse in every pair, by up to
$0.189$ of the value of greedy, and on five synthetic instances with correlated noise by up to $0.409$. In
active learning with independent labels or a shared error of $1\%$ or $10\%$
(Appendix~\ref{app:groups}) it was better by at most $0.0099$ and worse by up to $0.066$. With a shared
error of $50\%$ the difference ranged from $0.101$ worse to $0.079$ better.

Parallel greedy over agents prescribes even rounds, the opposite of the front-loaded schedule, and
curvature is not the reason.
\citet{sun2020distributed} place $n$ agents, each choosing from its own set, into $q$ rounds of
simultaneous decisions. Their ratio is $1/(r+1)$ with $r=\lceil n/q\rceil$, and $1/r$ when
$n\equiv1\bmod q$, where one agent decides alone at the end. Their Theorem~3 adds total curvature
$\lambda$ and puts the ratio between $\frac{r-(r-1)\lambda}{r+\lambda}$ and
$\frac{r-(r-1)\lambda}r$, so only the largest round enters either result and a roughly even
assignment is optimal there, nearly optimal with curvature since those two bounds do not meet.
At $\alpha=1$ our bound depends on the number of rounds alone, so the difference is the model and
not curvature: their agents deciding together may pick the same item, as their own example does,
while a batch takes the $q$ best distinct items and loses only the credit $1-\alpha$ on all but
the largest.

\subsection{A limit for algorithms that see only current gains}
\label{app:limit}

Is there a better algorithm with the same information? An \emph{$l$-round gain algorithm} starts at
$A_0=\varnothing$. In round $i$ it observes $F(A_{i-1})$ and the gains of all items at $A_{i-1}$. From
everything observed so far and its random bits it chooses a set $Q_i\subseteq V\setminus A_{i-1}$ of
any size and sets $A_i=A_{i-1}\cup Q_i$. The output $A_l$ has at most $k$ items. The algorithm is defined
for every finite $V$.

\begin{theorem}[Limit for current gains]
\label{thm:limit}
Let $1\le l\le k$, $c\in[0,1]$ and $\varepsilon>0$. For every $l$-round gain algorithm there is a
monotone submodular $F$ with $F(\varnothing)=0$ and total curvature at most $c$ such that
\[
 \mathbb E\,F(A_l)\le\Bigl[1-c\Bigl(1-\frac1k\Bigr)^l+\varepsilon\Bigr]\max_{|S|\le k}F(S).
\]
\end{theorem}

\begin{proof}
Let $N\ge2$ be an integer. Divide $V$ into $C_1,\dots,C_l$ and $O$ with $|C_j|=N^{l+1-j}$ and $|O|=k$.
Let $t(S)=|S\cap O|$, let $u(S)$ be the number of $j$ with $S\cap C_j\ne\varnothing$ and let
\[
 F(S)=\frac{1-c}k|S|+c\Bigl[1-\Bigl(1-\frac1k\Bigr)^{u(S)}\Bigl(1-\frac{t(S)}k\Bigr)\Bigr].
\]
The gain of $j\in C_i$ at $S$ is $\frac{1-c}k$ if $S$ meets $C_i$, and
$\frac{1-c}k+\frac ck(1-\frac1k)^{u(S)}(1-\frac{t(S)}k)$ otherwise. The gain of an item of $O$ is
$\frac{1-c}k+\frac ck(1-\frac1k)^{u(S)}$. These gains are nonnegative and do not increase when $S$
grows, so $F$ is monotone and submodular. Every single item has value $\frac1k$ and every gain is at
least $\frac{1-c}k$, so the total curvature is at most $c$. Also $F(O)=1$. For $|S|\le k$ we have
$(1-\frac1k)^u(1-\frac tk)\ge1-\frac{u+t}k\ge1-\frac{|S|}k$, so $F(S)\le\frac{|S|}k\le1$ and the optimum
is one.

Assign the elements of $V$ to the places of $C_1,\dots,C_l,O$ by a uniformly random permutation and fix
the random bits. Call $C_j$ touched at round $i$ if $A_{i-1}$ meets it, and let $W_i$ hold the items
outside the touched classes. While $A_{i-1}\cap O=\varnothing$, the unchosen items of touched classes gain
$\frac{1-c}k$, all items of $W_i$ have the same gain, and $F(A_{i-1})$ depends only on $|A_{i-1}|$ and the
number of touched classes. So all observations up to round $i$ are determined by the touched classes and
their contents. By induction over the rounds, two assignments that agree on the touched classes and their
contents lead to the same choices. Hence, given the touched classes, their contents and
$A_{i-1}\cap O=\varnothing$, the set $Q_i$ is fixed and the assignment of $W_i$ to the untouched classes and
$O$ is uniformly random.

Call round $i$ good if all earlier rounds are good and all items of $Q_i\cap W_i$ lie in the untouched
class with the smallest index $j_i$. If the earlier rounds are good, the touched classes are
$C_1,\dots,C_{j_i-1}$ with $j_i\le i\le l$, and an item of $Q_i\cap W_i$ lies outside $C_{j_i}$ with
probability
\[
 \frac{|O|+\sum_{j>j_i}|C_j|}{|W_i|}\le\frac{k+\sum_{r=1}^{l-j_i}N^r}{N^{l+1-j_i}}\le\frac kN+\frac1{N-1}.
\]
The algorithm chooses at most $k$ items, so all rounds are good with probability at least $1-p$, where
$p=k(\frac kN+\frac1{N-1})$. Then $t(A_l)=0$ and $u(A_l)\le l$, so $F(A_l)\le1-c(1-\frac1k)^l$. In every
case $F(A_l)\le1$. So the expectation over the permutation and the random bits is at most
$1-c(1-\frac1k)^l+p$. Some fixed permutation has at most this expectation, and $p\le\varepsilon$ for large
$N$.
\end{proof}

For $\beta=0$ and $\alpha=c$ the front-loaded guarantee \eqref{eq:front} equals this limit for $l\le2$ and for $c=1$. Over
all $l\le k\le1{,}000$ and $c$ in steps of $0.01$ it stays within $0.030$ of the limit, and within $0.0044$
for $l\le k/2$. Equal batches stay within $0.034$. So on this grid the exact worst case of batch greedy with
these two schedules is close to the best possible one for submodular objectives and this information.

The limit has a narrow scope. It covers submodular objectives and algorithms that never query another
set. The values $F(V)$ and $F(V\setminus\{j\})$, which total curvature needs anyway, already reveal $O$ in
the example above, since for $c>0$ and $k\ge2$ an item of $O$ loses $\frac ck(1-\frac1k)^l$ more than the
others when it leaves $V$.

Algorithms that query polynomially many arbitrary sets in every round form a larger class. With
$\frac{\log n}{12\log\log n}$ rounds they cannot beat
$1-c+O(1/\log n)$~\citep[Thm.~4]{balkanski2018approximation}, and one round of top-$k$ selection already
guarantees $1-c$. With $O(\log n)$ rounds they do much better at high curvature, since
$1-1/e-\epsilon$ is then possible for every
$c$~\citep{fahrbach2019submodular,ene2019submodular}. At $c=1$ and for $l\le\frac13\log_2n$ rounds their
limit is $1-1/e-\Omega(1/l)$~\citep{li2020polynomial}. Choosing the best joint batch also guarantees
more~\citep{liu2018performance}.

\subsection{Curvature before the run when labels share an error}
\label{app:groups}

Labels from one rater or one plate often share an error. The information in a set of labels is then not
submodular in general, and by Proposition~\ref{prop:oracle} value queries alone can be too expensive to
estimate a curvature. The covariance of the noise is extra information that suffices. \citet{bai2018greed} bound greedy
for a known split into a submodular and a supermodular part by the curvatures of the two parts, and
Proposition~\ref{prop:corrnoise} is an item-wise version of this idea for one such split.
For the same objective \citet[Prop.~11]{jagalur2021batch} bound $\gamma$ and $\eta$ by the generalized
eigenvalues of $\operatorname{Cov}(Y)$ and $\operatorname{Cov}(Y\mid\theta)$. This bound is zero when there are more
labels than parameters, as in our experiments.

Let $\theta$ and $Y=(Y_j)_{j\in V}$ be jointly Gaussian, let $\Sigma=\operatorname{Cov}(Y)$ and
$N=\operatorname{Cov}(Y\mid\theta)$ be positive definite and let $F(S)=I(\theta;Y_S)$. Write
$v_j(U)=\operatorname{Var}(Y_j\mid Y_U)$ and $\nu_j(U)=\operatorname{Var}(Y_j\mid Y_U,\theta)$, so
$\rho_j(U)=\frac12\log\frac{v_j(U)}{\nu_j(U)}$. Fix $m\ge0$.

\begin{queryprop}[Correlated noise]
\label{prop:corrnoise}
Let $\underline v_j\le v_j(U)$ and $0<\underline\nu_j\le\nu_j(U)$ for all $j\notin U$ with $|U|\le m$, and let
$\underline v_j>N_{jj}$ for every $j$. Then Definitions~\ref{def:alpha} and~\ref{def:beta} hold for
$|U|\le m$ with
\[
 \hat\alpha=\max_j\frac{\log(\Sigma_{jj}/\underline v_j)}{\log(\Sigma_{jj}/N_{jj})},\qquad
 \hat\beta=\max_j\frac{\log(N_{jj}/\underline\nu_j)}{\log(\underline v_j/\underline\nu_j)} .
\]
\end{queryprop}

\begin{proof}
Let $S\subseteq U$, $|U|\le m$ and $j\notin U$. Observing more Gaussian variables never increases a
conditional variance, so $v_j$ and $\nu_j$ do not increase. Let $A=\frac12\log(\underline v_j/N_{jj})>0$ and
$H=\frac12\log(\Sigma_{jj}/N_{jj})\ge A$. With $x=\frac12\log(N_{jj}/\nu_j(S))\ge0$ we have
$\rho_j(U)\ge A+x$ and $\rho_j(S)\le H+x$, so $\rho_j(U)/\rho_j(S)\ge A/H\ge1-\hat\alpha$. With
$y=\frac12\log(v_j(U)/N_{jj})\ge A$ and $B=\frac12\log(N_{jj}/\underline\nu_j)$ we have $\rho_j(S)\ge y$ and
$\rho_j(U)\le y+B$, so $\rho_j(S)/\rho_j(U)\ge A/(A+B)\ge1-\hat\beta$.
\end{proof}

When the shared error is not small, the condition $\underline v_j>N_{jj}$ fails. The next bound uses the
groups. Let $Y_j=x_j^\top\theta+b_{g(j)}+e_j$ with $\theta\sim\mathcal N(0,I)$, an error
$b_g\sim\mathcal N(0,t)$ shared by the group $g$ and $e_j\sim\mathcal N(0,s)$, all independent, with $s>0$.
Let $\mathcal G_j$ be the other items of the group of $j$. For $W\subseteq \mathcal G_j$ let
\[
 w_{j,W}=x_j-\frac t{s+|W|t}\sum_{i\in W}x_i,\qquad \nu_W=s+\frac{st}{s+|W|t},\qquad u_j(W)=\rho_j(W).
\]
For a nonzero vector $y$, which may depend on $j$ and $W$, let $\tau_j(y)$ be the sum of the $m$ largest
values of $(x_i^\top y)^2$ over $i\ne j$, and let
\[
 \ell_j(W)=\frac12\log\Bigl(1+\frac1{\nu_W}\cdot\frac{(w_{j,W}^\top y)^2}{\|y\|^2+\tau_j(y)/s}\Bigr).
\]

\begin{queryprop}[Shared errors]
\label{prop:groups}
Let $u_j(W)>0$ for all $j$ and $W\subseteq \mathcal G_j$. Then $\ell_j(W)\le\rho_j(U)\le u_j(W)$ whenever $|U|\le m$,
$j\notin U$ and $U\cap \mathcal G_j=W$, and Definitions~\ref{def:alpha} and~\ref{def:beta} hold for $|U|\le m$ with
\[
 \hat\alpha=1-\min_j\min_{W\subseteq W'\subseteq \mathcal G_j}\frac{\ell_j(W')}{u_j(W)},\qquad
 \hat\beta=1-\min_j\min_{W\subseteq W'\subseteq \mathcal G_j}\frac{\ell_j(W)}{u_j(W')} .
\]
With groups of at most $r$ items there are at most $n2^{r-1}$ pairs $(j,W)$, so the cost is polynomial in $n$
for bounded $r$.
\end{queryprop}

\begin{proof}
Given $\theta$, only the labels of $W$ carry information on $b_{g(j)}$. Its conditional variance is
$\frac{st}{s+|W|t}$ and its conditional mean is $\frac t{s+|W|t}\sum_{i\in W}(Y_i-x_i^\top\theta)$. So
$\operatorname{Var}(Y_j\mid Y_U,\theta)=\nu_W$, and the law of total variance gives
\[
 \rho_j(U)=\frac12\log\Bigl(1+\frac1{\nu_W}w_{j,W}^\top\operatorname{Cov}(\theta\mid Y_U)\,w_{j,W}\Bigr).
\]
Since $W\subseteq U$, $\operatorname{Cov}(\theta\mid Y_U)\preceq\operatorname{Cov}(\theta\mid Y_W)$, which gives
$\rho_j(U)\le u_j(W)$. The noise covariance of $Y_U$ is at least $sI$, so
$\operatorname{Cov}(\theta\mid Y_U)\succeq P^{-1}$ with $P=I+\frac1s\sum_{i\in U}x_ix_i^\top$. By the Cauchy-Schwarz inequality
$w^\top P^{-1}w\ge(w^\top y)^2/(y^\top Py)$, for $w=w_{j,W}$, and $y^\top Py\le\|y\|^2+\tau_j(y)/s$ because $|U|\le m$. This
gives $\ell_j(W)\le\rho_j(U)$. For $S\subseteq U$ let $W=S\cap \mathcal G_j$ and $W'=U\cap \mathcal G_j$. Then
$\rho_j(U)\ge\ell_j(W')\ge(1-\hat\alpha)u_j(W)\ge(1-\hat\alpha)\rho_j(S)$ and
$\rho_j(S)\ge\ell_j(W)\ge(1-\hat\beta)u_j(W')\ge(1-\hat\beta)\rho_j(U)$.
\end{proof}

We evaluate both propositions at $k=50$. Theorem~\ref{thm:schedule} needs both curvatures only for $|U|\le99$, so we take
$m=99$. We use the four full datasets, eight noise variances $\sigma^2=s+t$ from $0.3$ to $1{,}000$, random
groups of at most ten items and a shared part $t/\sigma^2$ of $1\%$, $10\%$ or $50\%$. In
Proposition~\ref{prop:corrnoise} we take for $\underline\nu_j$ the exact minimum, which conditions on the whole group,
and for $\underline v_j$ a lower bound by weak duality as in Appendix~\ref{app:scale}. If its condition fails, we use the trivial
bound one. For Proposition~\ref{prop:groups} we try up to eight vectors $y=(I+\frac\kappa s\sum_{i\in V}x_ix_i^\top)^{-1}w_{j,W}$ with
$\kappa\in[0,1]$ and keep the largest bound. For each curvature we take the smaller value of the two
propositions. On 200 small instances with exact curvatures by enumeration neither value of
Proposition~\ref{prop:groups} was ever too small.

The guarantee in Table~\ref{tab:groups} is not monotone in the noise, because each curvature is
the smaller of the two bounds above and they are good in different ranges. On breast cancer with
a shared part of $1\%$, Proposition~\ref{prop:corrnoise} gives $\beta\le0.41$, $0.76$ and $1$ at
$\sigma^2=10$, $30$ and $100$, the last because its condition fails, while
Proposition~\ref{prop:groups} gives $0.90$, $0.79$ and $0.58$. The smaller of the two therefore
rises from $0.41$ to $0.76$ and falls again to $0.58$, and the guarantee of greedy follows at
$0.462$, $0.222$ and $0.375$. The dip is in the bounds and not in the objective: on a sample of
single gains the lower bound of Proposition~\ref{prop:groups} is $0.78$ of the realized gain at
the median at $\sigma^2=30$ and $0.91$ at $\sigma^2=100$.

Table~\ref{tab:groups} lists all 96 settings. With a shared part of $1\%$ the guarantee of greedy exceeds the
mean random set in 21 of 32 settings, that of $q=2$ in 13 and that of one round in 10. With $10\%$ these
counts are 4, 3 and 3, and with $50\%$ the guarantee never exceeds the mean and is at most $0.101$. With
independent labels, where the objective is submodular, the counts are 26, 18 and 12. The runs lose much less than
the guarantees allow, since $q=2$ stays within $3.3\%$ of the value of greedy in all 96 settings. On five synthetic instances
whose neighbors have strongly correlated noise the condition $\underline v_j>N_{jj}$ of
Proposition~\ref{prop:corrnoise} fails. Only the trivial bound one remains there and the guarantee is zero.

The same idea did not help in A-optimal design. Let $F(S)=d-\operatorname{tr}\Sigma_S$ with
$\Sigma_S=(I+\frac1s\sum_{i\in S}x_ix_i^\top)^{-1}$ and $\|x_i\|=1$, and let $0<\underline a\le x_j^\top\Sigma_Ux_j$
for all $j\notin U$ with $|U|\le m$. With $a=x_j^\top\Sigma_Ux_j\le1$ and the Cauchy-Schwarz inequality,
\[
 \frac{\underline a^2}{s+\underline a}\le\frac{a^2}{s+a}\le\rho_j(U)=\frac{x_j^\top\Sigma_U^2x_j}{s+a}\le\frac a{s+a}\le\frac1{1+s}.
\]
So both curvatures are at most $1-\frac{(1+s)\underline a^2}{s+\underline a}$ for $|U|\le m$. In the same 32
settings of dataset and noise variance at $k=50$ the guarantee of greedy never exceeds the mean random set.

\begin{table}[!htb]
\caption{Guarantees before the run for batch active learning at $k=50$ when groups of at most ten labels share
an error. The shared part is its fraction of the noise variance $\sigma^2$. Each setting lists the guarantee of
greedy, that of $q=2$ and the mean value of 200 random $k$-sets divided by the value of greedy. Guarantees
above this mean are bold.}
\label{tab:groups}
\vskip 0.1in
\centering\footnotesize
\setlength{\tabcolsep}{5pt}
\begin{tabular}{@{}lllcccccccc@{}}
\toprule
 & & & \multicolumn{8}{c}{noise variance $\sigma^2$}\\
shared & dataset & & 0.3 & 1 & 3 & 10 & 30 & 100 & 300 & 1{,}000\\
\midrule
$1\%$ & wine & greedy & 0.625 & 0.629 & 0.636 & 0.653 & \textbf{0.668} & 0.590 & \textbf{0.755} & \textbf{0.833}\\
 &  & $q=2$ & 0.393 & 0.402 & 0.420 & 0.466 & 0.526 & 0.513 & \textbf{0.707} & \textbf{0.795}\\
 &  & random & 0.812 & 0.767 & 0.726 & 0.687 & 0.661 & 0.642 & 0.633 & 0.629\\
 & diabetes & greedy & 0.595 & 0.595 & 0.594 & 0.591 & \textbf{0.579} & 0.426 & \textbf{0.631} & \textbf{0.767}\\
 &  & $q=2$ & 0.366 & 0.368 & 0.373 & 0.385 & 0.406 & 0.333 & \textbf{0.564} & \textbf{0.727}\\
 &  & random & 0.782 & 0.729 & 0.672 & 0.607 & 0.549 & 0.497 & 0.469 & 0.456\\
 & breast cancer & greedy & \textbf{0.596} & \textbf{0.578} & \textbf{0.546} & \textbf{0.462} & 0.222 & \textbf{0.375} & \textbf{0.560} & \textbf{0.681}\\
 &  & $q=2$ & 0.367 & 0.355 & 0.336 & 0.286 & 0.139 & 0.278 & \textbf{0.480} & \textbf{0.628}\\
 &  & random & 0.535 & 0.486 & 0.436 & 0.378 & 0.326 & 0.280 & 0.256 & 0.244\\
 & digits & greedy & \textbf{0.631} & \textbf{0.636} & \textbf{0.643} & \textbf{0.657} & \textbf{0.673} & \textbf{0.621} & \textbf{0.713} & \textbf{0.873}\\
 &  & $q=2$ & 0.399 & \textbf{0.410} & \textbf{0.426} & \textbf{0.459} & \textbf{0.510} & \textbf{0.520} & \textbf{0.660} & \textbf{0.848}\\
 &  & random & 0.485 & 0.401 & 0.318 & 0.233 & 0.180 & 0.149 & 0.136 & 0.132\\
\midrule
$10\%$ & wine & greedy & 0.019 & 0.037 & 0.070 & 0.135 & 0.228 & 0.344 & 0.418 & 0.451\\
 &  & $q=2$ & 0.010 & 0.019 & 0.038 & 0.081 & 0.152 & 0.252 & 0.318 & 0.348\\
 &  & random & 0.811 & 0.766 & 0.726 & 0.687 & 0.659 & 0.638 & 0.629 & 0.625\\
 & diabetes & greedy & 0.007 & 0.016 & 0.035 & 0.076 & 0.136 & 0.225 & 0.294 & 0.338\\
 &  & $q=2$ & 0.003 & 0.008 & 0.018 & 0.041 & 0.080 & 0.149 & 0.207 & 0.246\\
 &  & random & 0.782 & 0.730 & 0.672 & 0.606 & 0.547 & 0.493 & 0.463 & 0.448\\
 & breast cancer & greedy & 0.010 & 0.021 & 0.038 & 0.064 & 0.101 & 0.154 & 0.194 & 0.225\\
 &  & $q=2$ & 0.005 & 0.011 & 0.020 & 0.034 & 0.057 & 0.096 & 0.131 & 0.157\\
 &  & random & 0.536 & 0.486 & 0.436 & 0.379 & 0.327 & 0.281 & 0.257 & 0.246\\
 & digits & greedy & 0.019 & 0.039 & 0.067 & 0.131 & \textbf{0.241} & \textbf{0.388} & \textbf{0.413} & \textbf{0.424}\\
 &  & $q=2$ & 0.010 & 0.020 & 0.036 & 0.077 & 0.160 & \textbf{0.299} & \textbf{0.336} & \textbf{0.353}\\
 &  & random & 0.485 & 0.401 & 0.318 & 0.233 & 0.180 & 0.149 & 0.137 & 0.132\\
\midrule
$50\%$ & wine & greedy & 0.008 & 0.012 & 0.019 & 0.036 & 0.052 & 0.074 & 0.091 & 0.101\\
 &  & $q=2$ & 0.004 & 0.006 & 0.010 & 0.019 & 0.028 & 0.042 & 0.054 & 0.060\\
 &  & random & 0.814 & 0.769 & 0.725 & 0.679 & 0.647 & 0.621 & 0.604 & 0.595\\
 & diabetes & greedy & 0.003 & 0.005 & 0.008 & 0.015 & 0.030 & 0.057 & 0.085 & 0.096\\
 &  & $q=2$ & 0.001 & 0.002 & 0.004 & 0.008 & 0.016 & 0.030 & 0.046 & 0.053\\
 &  & random & 0.763 & 0.706 & 0.656 & 0.571 & 0.514 & 0.454 & 0.413 & 0.388\\
 & breast cancer & greedy & 0.004 & 0.006 & 0.007 & 0.010 & 0.014 & 0.019 & 0.027 & 0.031\\
 &  & $q=2$ & 0.002 & 0.003 & 0.004 & 0.005 & 0.007 & 0.010 & 0.014 & 0.016\\
 &  & random & 0.535 & 0.482 & 0.429 & 0.366 & 0.311 & 0.260 & 0.232 & 0.220\\
 & digits & greedy & 0.008 & 0.013 & 0.020 & 0.027 & 0.035 & 0.036 & 0.036 & 0.036\\
 &  & $q=2$ & 0.004 & 0.007 & 0.011 & 0.015 & 0.019 & 0.020 & 0.020 & 0.020\\
 &  & random & 0.464 & 0.379 & 0.296 & 0.215 & 0.162 & 0.130 & 0.117 & 0.111\\
\bottomrule
\end{tabular}
\end{table}

\end{document}